\documentclass[letterpaper]{article} 
\usepackage[preprint]{aaai2027}
\usepackage[hyphens]{url} 
\usepackage{graphicx} 
\usepackage{natbib} 
\usepackage{caption} 
\usepackage{booktabs}
\usepackage{amsmath}
\usepackage{amssymb}
\usepackage{mathtools}
\usepackage{amsthm}
\usepackage{amsfonts}
\usepackage{float}
\usepackage{multirow}
\usepackage{algorithm}
\usepackage{algorithmic}

\newtheoremstyle{cohpbplain}%
  {3pt}{3pt}{\itshape}{}%
  {\itshape}%
  {.}{.5em}%
  {\itshape\thmname{#1}\thmnumber{ #2}\thmnote{ (#3)}}
\newtheoremstyle{cohpbdefinition}%
  {3pt}{3pt}{\normalfont}{}%
  {\itshape}%
  {.}{.5em}%
  {\itshape\thmname{#1}\thmnumber{ #2}\thmnote{ (#3)}}
\newtheoremstyle{cohpbremark}%
  {3pt}{3pt}{\normalfont}{}%
  {\itshape}%
  {.}{.5em}%
  {\itshape\thmname{#1}\thmnumber{ #2}\thmnote{ (#3)}}

\theoremstyle{cohpbplain}
\newtheorem{theorem}{Theorem}[section]
\newtheorem{proposition}[theorem]{Proposition}

\theoremstyle{cohpbdefinition}
\newtheorem{definition}[theorem]{Definition}

\theoremstyle{cohpbremark}
\newtheorem{remark}[theorem]{Remark}

\title{COHPB: Blocking Hallucination Propagation via Counterfactual-Guided Attention Interventions in Multimodal Large Language Models}
\author{
    Juncong Xiang\textsuperscript{\rm 1},
    Qingmei Tang\textsuperscript{\rm 2},
    Xiulei Wang\textsuperscript{\rm 3},
    Mengmeng Wang\textsuperscript{\rm 4},
    Jiahao Liu\textsuperscript{\rm 5},
    Jiaxuan Lu\textsuperscript{\rm 6}\corresponding
}
\affiliations{
    \textsuperscript{\rm 1}University of Birmingham,
    \textsuperscript{\rm 2}Tencent,
    \textsuperscript{\rm 3}Shandong University,\\
    \textsuperscript{\rm 4}New York University,
    \textsuperscript{\rm 5}Mobi,
    \textsuperscript{\rm 6}Shanghai Artificial Intelligence Laboratory\\
    ljxlujiaxuan@gmail.com
}

\begin{document}

\maketitle

\begin{abstract}
Long-form multimodal generation can drift from visual evidence once an unsupported premise enters the context and later tokens elaborate on it. This propagation is consequential in detailed captions, accessibility descriptions, and agentic pipelines, where generated text becomes evidence for subsequent reasoning. We introduce Counterfactual-Oriented Hallucination Propagation Blocking (COHPB), a decoding framework that targets object-level hallucination before a false premise seeds a longer chain. COHPB has three components. The Variational Counterfactual Approximation Framework (VCAF) amortizes a visual re-grounding query learned from paired factual and visual-substitution rollouts. The Attention-Conditioned Intervention Operator (ACIO) masks selected text edges and substitutes a sharpened visual contribution. Counterfactual-Weighted Min-Form Credit Assignment (C-MFCA) trains a PPO-style intervention gate with a same-state leave-one-out soft-min control variate. At inference, every module is frozen and only gated steps invoke one masked suffix replay that recomputes remaining layers for the current token rather than rewriting emitted text. No hallucination label, policy update, post-hoc rewrite, or rollout search is available online. Against the strongest tested baseline, COHPB lowers object-level CHAIR$_i$ from 24.0 to 21.2 and raises the disappearance-and-new-chain-adjusted Chain Blocking Success Rate (CBSR) from 47.2\% to 62.4\%. Standard CBSR rises from 58.4\% to 73.4\% while caption quality is preserved. VCAF supervises only the visual sub-treatment, and its past-token score is a recoverability heuristic rather than a parent-to-current causal effect. The results support targeted propagation blocking, not causal discovery.
\end{abstract}

\section{Introduction}
Multimodal large language models combine visual perception with language generation \citep{llava2023,qwenvl2024,internvl2024}, aspiring to provide a single interface for image understanding, description, and visual reasoning. They are strong at short factual captions, yet long descriptions often drift from the image and become fluently ungrounded \citep{chair2018,pope2024,decapbench2025}. This is not only a benchmark issue. Rich alt-text, scene summaries for embodied assistants, and intermediate descriptions in agentic pipelines all turn generated text into context that later users or models may trust.

The vulnerability is structural. Autoregressive decoding writes every emitted token into the state used for the next token. A caption may begin with visually faithful mentions, then introduce one unsupported object, attribute, or relation. Once that deviation is available as text, subsequent tokens can elaborate it because linguistic consistency with the prefix is easier to maintain than a fresh visual check. Over a long horizon, small inaccuracies can therefore compound into a coherent but visually false narrative even when the underlying vision encoder has seen the relevant evidence.

\begin{figure}[t]
\centering
\includegraphics[width=\columnwidth]{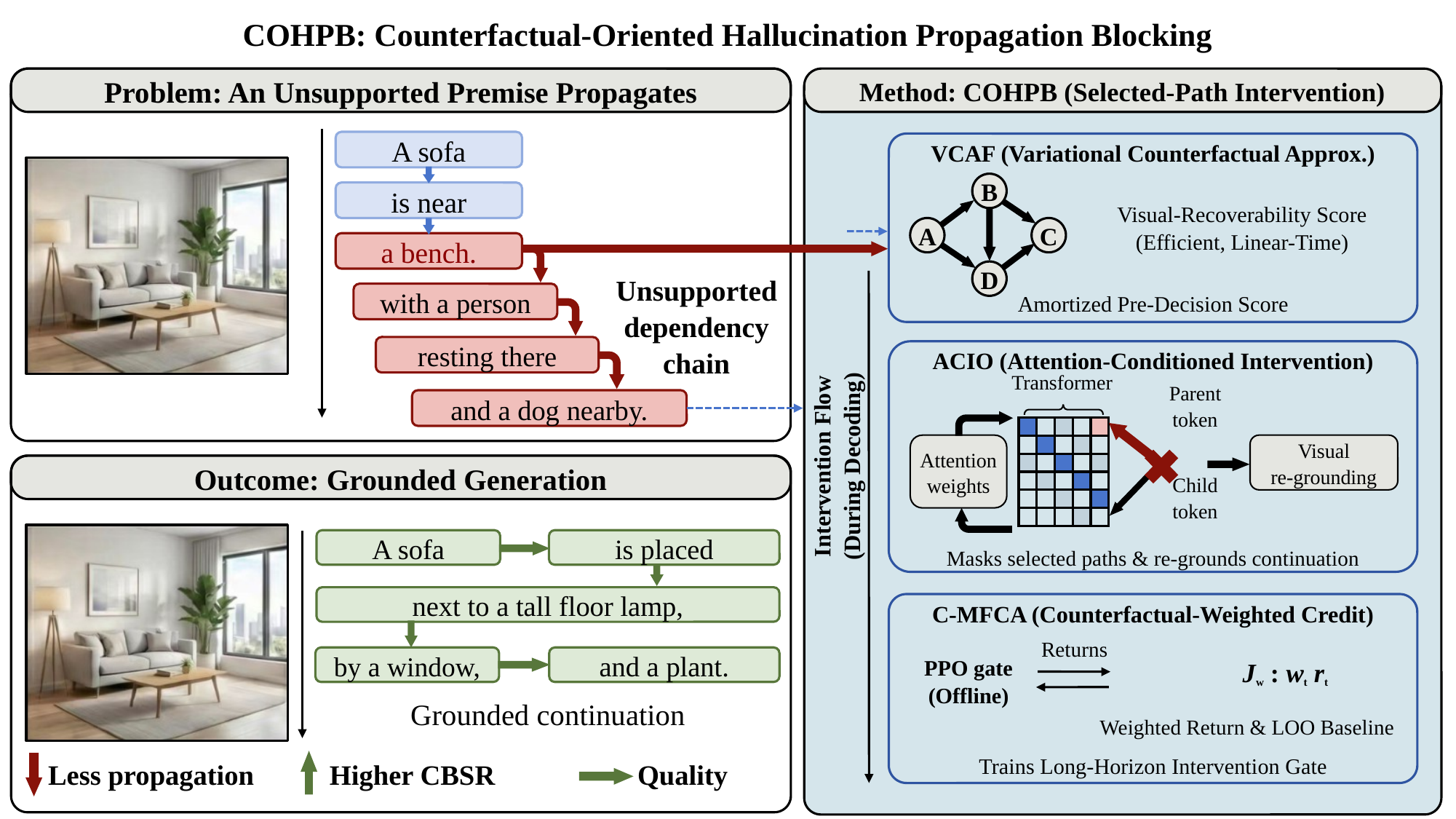}
\caption{Object-level hallucination propagation and blocking. The unsupported ``bench'' becomes a premise for later unsupported mentions. COHPB suppresses its selected attention paths and re-grounds the continuation. $H_t$, CHAIR, and CBSR all use this object-mention scope (Appendix C.19).}
\label{fig:motivation}
\end{figure}

We call this failure hallucination propagation: an unsupported mention becomes a spurious anchor for downstream generation (Figure~\ref{fig:motivation}). The important unit is a process rather than an isolated token. A later hallucinated object may be conditional on an earlier one, so correcting only the later token can leave the false premise intact. Propagation is especially harmful when a generated description is reused as a summary, a retrieval query, or an intermediate state for tool use.

Current mitigation strategies predominantly rely on contrastive decoding, attention heuristics, or other correlational penalties \citep{vcd2024,opera2024,layercd2024,vista2024,cai2024}. Such methods can suppress suspicious tokens on average, but they do not directly ask an interventional question: if a particular precedent were no longer available through the selected route, would the downstream hallucination disappear, or would it reappear through another path? A propagation-oriented method must also decide when intervention is worth its cost, because masking a correct premise can reduce coverage and fluency.

COHPB addresses this question with a counterfactual-guided decoding interface. Attention proposes candidate dependencies, VCAF scores whether a position is locally recoverable under a visual-only treatment, and ACIO intersects the proposal and recoverability signals before editing selected paths. A learned gate decides whether the compound edit should be executed. This is an intervention-inspired operational heuristic, not discovery of ground-truth causal structure: the attention graph is a proposal mechanism, the VCAF score does not identify the full ACIO effect, and residual routes remain after masking.

Across three training seeds, COHPB improves both independently evaluated hallucination metrics and the pipeline-dependent chain metric. The gain persists on a second detailed-caption benchmark, with non-greedy decoding, and across three backbone families. Matched-length, coverage, alternative-graph, and human checks delimit what the improvement means rather than treating CBSR as self-validating.

Our contributions are:

\begin{itemize}
    \item We formalize pre-decision visual re-grounding risk over object mentions and supervise it with paired factual and visual-substitution rollouts. The resulting score is used for ranking and gating without identifying the effect of the full masked-replay action.
    \item We introduce online selective intervention with linear-time, rollout-free VCAF scoring and ACIO path suppression. At a measured $10.1\%$ gate rate, only triggered steps perform one masked suffix replay, while the ordinary backbone path is retained elsewhere.
    \item Experiments show that COHPB lowers CHAIR$_i$ from 24.0 to 21.2 against the strongest tested baseline and raises standard CBSR from 58.4\% to 73.4\%. It retains a 62.4\% versus 47.2\% advantage under the combined conservative chain audit, with consistent gains across two detailed-caption benchmarks, non-greedy decoding, and three backbones.
\end{itemize}

\section{Related Work}
\label{sec:related_work}

\paragraph{Generation and evaluation.}
DeCapBench \citep{decapbench2025}, built on ImageInWords \citep{imageinwords2024}, exposes the brittleness of detailed captions. We therefore pair object-level CHAIR and POPE \citep{chair2018,pope2024} with long-output evaluators CLAIR, ALOHa, and CapMAS \citep{clair2023,aloha2024,capmas2025}.
Long-form captioning is harder than short captioning because visual grounding can weaken as generated text becomes an increasingly strong context. Reference overlap alone is also unreliable for hyper-detailed outputs: it can penalize correct paraphrases and reward fluent overlap that omits unsupported details. Our evaluation therefore separates object hallucination, open-vocabulary factuality, reference-based quality, and supported-content coverage rather than treating any one metric as sufficient.

\paragraph{Mitigation and learning.}
Contrastive decoding and attention interventions suppress unsupported tokens \citep{vcd2024,opera2024,layercd2024,vista2024,cai2024}. \citet{zhong2024snowballing} analyze multimodal hallucination snowballing via residual visual decoding, and \citet{farsight2025} (FarSight) reshape causal masks to counter attention decay; in our protocol, FarSight yields 24.8 CHAIR$_i$ and 54.3\% CBSR versus 21.2 and 73.4\% for COHPB (Appendix C.18). Alignment methods instead optimize from preference or correction signals \citep{rlhfv2024,dpo2023,grpo2024,copo2025}. Recent causal approaches use counterfactual generation or intervene on representations and attention \citep{treblecf2024,causallava2025,mcallava2025}. COHPB differs in combining an explicit propagation target, online masking after recoverability filtering, and a learned long-horizon intervention gate. It targets what happens after an unsupported premise enters the context.
Unlike token-level penalties, COHPB separates two questions: whether a past mention is visually recoverable and whether the current step appears to depend on it. Unlike representation-disentanglement methods, it leaves the backbone frozen and acts during decoding. The claim is consequently operational: selected attention-mediated routes are suppressed and the continuation is re-grounded, without asserting recovery of a causal graph.

\section{Method}
\label{sec:method}

\paragraph{Overview and running example.}
Consider the failure in Figure~\ref{fig:motivation}. The image contains a sofa but no bench, person, or dog. After the model writes ``a bench'', later text introduces ``a person'' resting there and a ``dog'' nearby. The first unsupported object has become a premise for later mentions. Preventing the chain requires more than assigning low confidence to ``person'': the decoder must detect that the continuation leans on ``bench'', decide whether visual re-grounding is likely to help, and suppress the suspect route while the caption is still being written. The example remains inside the object-mention scope used by the training labels and quantitative metrics.

COHPB assigns one role to each module. Attention identifies which earlier tokens the current prediction appears to use by proposing a small candidate set. VCAF predicts whether looking back at the image will improve this state in one amortized pass. A learned gate determines whether the expected benefit justifies an intervention. If it fires, ACIO masks selected text edges, substitutes a sharpened visual contribution, and replays the suffix from the earliest edited sublayer. C-MFCA is used only offline to train that gate from downstream outcomes. Neither attention nor a past-position $\hat r_j^{\mathrm{cf}}$ is a parent-conditioned causal effect. Their intersection is a deployable proposal-and-filtering rule.

\subsection{Problem Formalization}
Given image $I$, prompt $p$, and output $\mathbf y=(y_1,\ldots,y_T)$, the goal is to keep the generated sequence grounded throughout decoding. Offline, we extract canonical object mentions $m$, align each character span to a token span $S(m)$, and define
$H_t=\mathbb{I}[\exists m:t\in S(m)\land o(m)\notin\mathcal O_{I,p}]$,
where $\mathcal O_{I,p}$ is the supported object set for the image and prompt. The frozen vocabulary, matching rule, and tokenizer alignment are specified in Appendix C.19. This is the common object-level unit used by CHAIR, CBSR, and the gate reward. Attributes, counts, and relations of otherwise supported objects remain outside the primary scope, even though a similar propagation process can occur for them. Crucially, $H_t$ is an offline annotation used for training and evaluation. It is unavailable during generation, so COHPB cannot assume that the current token is already known to be wrong.

\begin{figure*}[t]
\centering
\includegraphics[width=\textwidth]{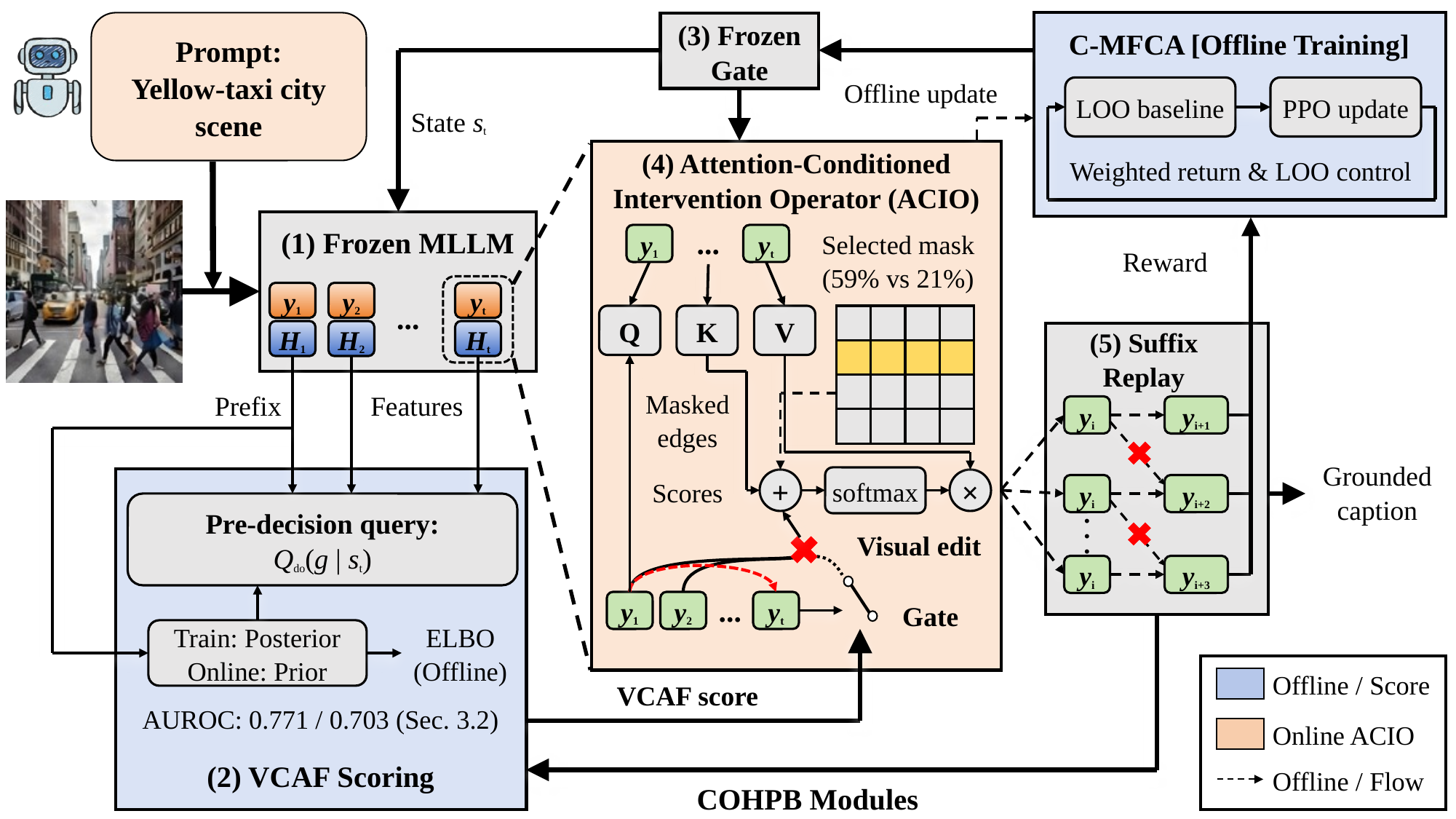}
\caption{COHPB training and inference interfaces. Offline, the label-conditioned posterior trains VCAF and distils the label-free conditional prior, while C-MFCA trains the gate. Online steps (1)--(5) run with every module frozen: (1) the backbone supplies prefix state $s_t$ and attention parent proposals, (2) VCAF outputs the pre-decision score of Equation~\eqref{eq:cf_score}, (3) the frozen gate decides whether to intervene, (4) ACIO masks selected heads in four sublayers and applies the visual edit, and (5) suffix replay recomputes remaining layers to the output logits without labels, updates, or rollouts.}
\label{fig:framework}
\end{figure*}

\paragraph{Training versus inference.}
The split between offline training and online inference is central to reading Figure~\ref{fig:framework}. Offline, factual and visual-substitution trajectories supervise VCAF, and downstream rollout outcomes train the intervention gate with C-MFCA. The backbone remains frozen. The label-conditioned VCAF posterior may see the completed sequence only during fitting. Online, every parameter is frozen. There is no evaluator, hallucination label, backpropagation, PPO update, post-hoc correction pass, or Monte Carlo rollout. An ordinary probe supplies attention and provisional activations. At the measured $10.1\%$ gate rate ($21.2$ triggered positions per $209.6$-token caption), a triggered position performs one masked replay recomputing remaining layers from the earliest edited sublayer through the output head for the current token. Untriggered positions commit the probe result directly (Algorithm~\ref{alg:online_inference}, Appendix~\ref{app:online_algorithm}, Table~\ref{tab:pareto}).

\subsection{\textsc{VCAF}: Variational Counterfactual Approximation Framework}
\label{sec:vcaf}
VCAF begins from a per-step ``what if'' question: if the decoder relied on a sharper image-focused contribution here instead of its current visual readout, would hallucination risk decrease? Directly answering that question would require applying the treatment and sampling continuations for every candidate site. With $K$ continuations at $T$ positions, this requires $O(KT)$ continuations and up to $O(KT^2)$ generated-token steps, which is unsuitable for online decoding. VCAF learns the answer from paired trajectories offline and amortizes the visual-only query into $O(Td)$ operations in small added modules. One shared predictor is reused across positions, so test-time scoring does not launch counterfactual rollouts. Table~\ref{tab:efficiency} reports the checkable workload counts.

Write $G_t$ for the visual grounding state at step $t$: a vector summarizing what the image contributes to the current token, defined in Section~\ref{sec:ground_values}. The visual sub-treatment substitutes a sharper, image-focused version $g'_t$ for that contribution.

\begin{definition}[Pre-Decision Visual Re-Grounding Risk]
\label{def:counterfactual_query}
Let $s_t=(I,p,y_{<t})$ be the state available before $y_t$ is emitted. The interventional hallucination risk at $t$ is
\begin{equation}
\label{eq:cf_query}
Q_{\mathrm{do}}(g \mid s_t) \triangleq \mathbb{P}\big(H_t = 1 \mid s_t,\ \mathrm{do}(G_t = g)\big),
\end{equation}
evaluated at the factual grounding $g=g_t$ and at the sharpened value $g=g'_t$.
\end{definition}

The query is deliberately pre-decision and state-conditional. At step $t$, neither $y_t$ nor its annotation $H_t$ exists, so an individual post-outcome counterfactual conditioned on the completed caption could not be evaluated from the online prefix. Conditioning only on $s_t$ makes training and inference answer the same question while limiting the estimand to the visual sub-treatment rather than full ACIO; the fitting posterior is an inference device for the latent state rather than part of the online query (Appendix A.1). Since $g_t$ is the factual readout at $s_t$, consistency yields the score
\begin{equation}
\label{eq:cf_score}
\hat{r}^{\mathrm{cf}}_t \triangleq \mathbb{P}(H_t{=}1 \mid s_t) - \mathbb{P}(H'_t{=}1 \mid s_t,\mathrm{do}(G_t{=}g'_t)).
\end{equation}
With $p_{ab}=\mathbb{P}(H_t{=}a,H'_t{=}b\mid s_t)$, Equation~\eqref{eq:cf_score} measures net error reduction $p_{10}-p_{01}$ (subtracting harmful $0{\to}1$ transitions), whereas Appendix~\ref{app:vcaf_calibration} (Table~\ref{tab:calibration}) audits existing-error correction $p_{10}$ (counting $0{\to}1$ as no correction), where VCAF reaches 0.771 AUROC for current mentions and 0.703 for later grounding or disappearance. A large $\hat r_t^{\mathrm{cf}}$ predicts benefit from visual re-grounding: at $t$ it is a gate feature and training weight, and at past $j$ it only filters attention-proposed candidates without estimating whether masking $j\!\to\!t$ helps.

\paragraph{Supervision.}
The treated risk cannot be recovered from factual captions alone, so we generate paired supervision explicitly. On each of 8{,}000 training images, we decode a factual trajectory, select 32 candidate sites, apply only the visual-output substitution, and continue decoding from the shared prefix. The factual and treated branches are annotated by the same object-matching pipeline. Of 256{,}000 attempted sites, 232{,}704 have aligned mentions and enter the default ELBO. Outcome-dependent missingness and full-data variants span 21.0--21.6 CHAIR$_i$ and 72.5--73.8 CBSR (Table~\ref{tab:unaligned_training}). These realized pairs directly supervise the visual treatment without identifying the compound masked-replay action. A label-conditioned posterior trains a label-free, prefix-only prior; only the latter runs online (Appendix A.1 and Appendix C.11).

VCAF uses a per-step latent $U_t$:
$q_\phi(\mathbf U\mid\mathbf y,\mathbf h,\mathbf G,\mathbf G')=\prod_t q_\phi(U_t\mid\mathbf y,\mathbf h,g_t,g'_t)$ and
$p_\psi(\mathbf U\mid\mathbf s,\mathbf G,\mathbf G')=\prod_t p_\psi(U_t\mid s_t,g_t,g'_t)$.
The shared decoder predicts $y_t,h_t,h'_t$ and is trained with token, factual, and interventional reconstruction weights $1{:}2{:}2$ and KL weight $\beta{=}0.5$. The completed sequence and labels reach only the training posterior. Online scoring uses the prefix-derived prior, preventing label or future-token leakage. A parameter-matched discriminative MLP and a direct full-action future-gain classifier test whether the variational form or PPO target is essential (Appendix C.11).

\subsection{\textsc{ACIO}: Attention-Conditioned Intervention Operator}
\label{sec:acio}
\textsc{ACIO} is the compound deployed action. It masks selected text-attention edges, substitutes a mass-preserving visual contribution, and replays four edited sublayers through the output head. Candidates come from aggregated self-attention and are filtered by past-position VCAF scores. Alternative proposals and parent-specific patching are evaluated in Appendix C.9 and Appendix C.14.

Two ingredients are required: the earlier positions to suppress and the evidence that should replace their contribution. Aggregated self-attention supplies the first as a cheap proposal mechanism, while the VCAF threshold rejects candidates for which visual re-grounding was not predicted to help. The second comes from the image tokens. ACIO concentrates the existing visual attention mass on its strongest patches rather than inventing a new representation. In the running example, the selected route from ``bench'' is removed inside the edited heads while the current query receives a sharper visual readout. Attention is not treated as an explanation or causal graph. Diffuse or incorrect proposals remain a source of missed and spurious edits.

Let $Q,K,V$ be per-head query, key, and value matrices and $M^{\mathrm{edit}}\in\{0,-\infty\}^{T\times T}$ an additive mask, giving
\begin{equation}
\operatorname{Attn}_{\mathrm{edit}}(Q, K, V) = \operatorname{softmax}\!\left(\frac{QK^\top}{\sqrt{d_k}} + M^{\mathrm{edit}}\right)V,
\end{equation}
with $d_k$ the per-head key dimension. For a target token $t$, ACIO sets $M^{\mathrm{edit}}_{t,j}=-\infty$ for selected candidates $j\in\widetilde{\mathrm{Pa}}(t)$ and $0$ otherwise. Adding $-\infty$ before the softmax sends that head's direct weight to exactly zero. It does not remove other heads, layers, residual routes, or indirect paths.

\paragraph{Execution.}
The probe supplies attention and provisional activations. If the gate fires, computation restarts at the earliest edit, replays the suffix, discards the probe's current-position cache entry, and commits only the replayed entry. Prefix KV entries and earlier blocks are reused (Appendix B.2). Each replacement at a selected layer and head uses the post-mask visual mass and a learned, identity-initialized $W_{\mathrm{vis}}$ included in the 10.06M trainable parameters.

Interventions are selective, not constant. The learned policy outputs $\pi_\theta(a_t{=}1\mid s_t,\hat r_t^{\mathrm{cf}})$ and fires ACIO only when it exceeds $\tau_{\mathrm{gate}}$. An attention-proposed past token must additionally clear the recoverability threshold $\hat r_j^{\mathrm{cf}}>\tau_{\mathrm{parent}}$. Both thresholds matter in practice. Intervening everywhere deletes correct context and raises hallucination, as the sweep in Appendix C.15 shows.

\paragraph{Scope.}
\label{sec:acio_scope}
Masking removes selected edges only inside edited heads. Residual, unmasked, and multi-hop routes remain. Parent-specific activation patching finds that masked edges carry 0.59 (59\%) of measured total influence versus 0.21 (21\%) for random heads (CBSR rises from 61.3\% to 84.6\% across influence groups), leaving 0.24 in unmasked direct routes and 0.17 in multi-hop routes; among direct routes alone, 0.29 survives (Appendix C.14). These operator-specific shares have a different denominator from the chain-level audit and are evidence of partial suppression, not proof that the proposal graph is causal.

\paragraph{Grounded Intervention Values.}
\label{sec:ground_values}
Let $\mathcal V$ index visual tokens, $A_{t,j}$ be the post-mask softmax weight, and $\alpha_t=\sum_{v\in\mathcal V}A_{t,v}$. The visual-conditional readout is
\begin{equation}
g_t \triangleq \frac{1}{\max(\alpha_t,\varepsilon)}\sum_{j \in \mathcal{V}} A_{t,j} V_j,
\end{equation}
and the sharpened value $g'_t$ uses a distribution normalized within the visual tokens:
\begin{equation}
\begin{aligned}
\tilde{A}_{t,j}
&=\frac{\mathbb{I}[j\in\mathrm{Top}\text{-}m(A_{t,\mathcal V})]\exp\!\left(\frac{A_{t,j}}{\eta}\right)}{\sum_{v\in\mathcal V}\mathbb{I}[v\in\mathrm{Top}\text{-}m(A_{t,\mathcal V})]\exp\!\left(\frac{A_{t,v}}{\eta}\right)},\\
g'_t
&\triangleq
\sum_{j \in \mathcal{V}} \tilde{A}_{t,j} V_j.
\end{aligned}
\end{equation}
If $o_t=\sum_jA_{t,j}V_j$ is the pre-substitution head output, ACIO implements
\begin{equation}
o'_t=o_t-\sum_{v\in\mathcal V}A_{t,v}V_v+\alpha_t W_{\mathrm{vis}}g'_t.
\label{eq:visual_output_substitution}
\end{equation}
Preserving $\alpha_t$ avoids unintended scaling. VCAF data use this substitution alone, whereas deployed ACIO also masks text edges and replays the suffix. Therefore, $\hat r_t^{\mathrm{cf}}$ does not estimate the compound action.

\subsection{\textsc{C-MFCA}: Counterfactual-Weighted Min-Form Credit Assignment}
\label{sec:cmfca}
The remaining question is when to intervene. A useful edit may have little immediate effect yet prevent several unsupported mentions much later in the caption. Conversely, an intervention can remove a correct premise and damage coverage. The gate must therefore trade future hallucination reduction against intervention cost rather than classify the next token in isolation. We train it with discounted outcomes and PPO, then compare it directly with a supervised classifier of future cumulative improvement (Table~\ref{tab:supervision_controls}). C-MFCA runs offline only. At test time, the learned policy is a frozen thresholded function of the current state and VCAF score.

The state $s_t$ is the image $I$, prompt $p$, and partial context up to step $t$. The action $a_t$ chooses whether to apply an \textsc{ACIO} intervention, with $a'_t$ the no-intervention action. Equation~\eqref{eq:reward} states the general unweighted expected-return goal penalizing hallucination and unnecessary interventions:
\begin{equation}
\begin{aligned}
r_t &\triangleq -H^{\mathrm{first}}_t - c_{\mathrm{int}} \cdot \mathbb{I}[a_t \neq a'_t],\\
R(\zeta) &\triangleq \sum_{t=1}^{T}\gamma^{t-1} r_t,\qquad
J(\theta) \triangleq \mathbb{E}_{\zeta \sim \pi_\theta}\big[R(\zeta)\big].
\end{aligned}
\label{eq:reward}
\end{equation}
The first-subword indicator charges each hallucinated mention once. The span-wide $H_t$ remains the labeling and graph-edge indicator (Appendix C.19). Thus the reward penalizes unsupported mentions and unnecessary interventions without weighting entities by tokenizer length.

C-MFCA makes two finite-sample optimization choices. First, Equation~\eqref{eq:cmfca} optimizes PPO's state-weighted return $J_w(\theta)=\mathbb{E}_{\zeta\sim\pi_\theta}[\sum_{t=1}^T \gamma^{t-1} w_t r_t]$, weighting per-step rewards by the VCAF score so high-score states contribute more while preserving the local ratio between hallucination and intervention cost (leaving cost unweighted increases firing and worsens matched-rate performance; Table~\ref{tab:optimizer_diagnostics}). Second, it compares each rollout with a leave-one-out soft minimum over $N-1$ rollouts from the same image, prompt, and prefix:
\begin{equation}
\label{eq:cmfca}
\begin{aligned}
w_t &\triangleq \sigma(\lambda \cdot \hat{r}^{\mathrm{cf}}_t),\qquad
\tilde{r}_t \triangleq w_t \cdot r_t,\\
\Psi_t^{(n)} &\triangleq \sum_{t'=t}^{T}\gamma^{t'-t}\tilde{r}_{t'}^{(n)},\qquad
A_t^{\mathrm{loo}} \triangleq \Psi_t^{(n)} - B_t^{(-n)},\\
B_t^{(-n)} &\triangleq -\tau\log\Bigl(\tfrac{1}{N-1}\textstyle\sum_{k\neq n}\exp\!\left(-\tfrac{\Psi_t^{(k)}}{\tau}\right)\Bigr).
\end{aligned}
\end{equation}
Here $w_t$ defines the weighted return $J_w(\theta)$ being optimized, whereas $B_t^{(-n)}$ excludes rollout $n$ and acts as an action-independent control variate preserving the unclipped expected policy gradient of $J_w(\theta)$ rather than turning the objective into CVaR (Tables~\ref{tab:cmfca_controls}--\ref{tab:optimizer_diagnostics}). C-MFCA is a training configuration, not a new policy-gradient objective.

\section{Experiments}
\label{sec:experiments}

\begin{table*}[!t]
\centering
{\small
\setlength{\tabcolsep}{2.5pt}
\begin{tabular*}{\textwidth}{@{\extracolsep{\fill}}lccccccccc@{}}
\toprule
 & \multicolumn{2}{c}{CHAIR$\downarrow$} & \multicolumn{2}{c}{POPE$\uparrow$} & \multicolumn{2}{c}{CBSR (\%)$\uparrow$} & \multicolumn{3}{c}{Quality$\uparrow$} \\
\cmidrule(lr){2-3}\cmidrule(lr){4-5}\cmidrule(lr){6-7}\cmidrule(lr){8-10}
Method & $i$ & $s$ & Acc & F1 & Std & Adj & CIDEr$\uparrow$ & SPICE$\uparrow$ & CLIP$\uparrow$ \\
\midrule
LLaVA-1.5-7B & 32.4 & 45.2 & 76.3 & 74.1 & NA & NA & 112.3 & 21.4 & 0.72 \\
\midrule
\multicolumn{10}{l}{\textit{Contrastive Decoding}} \\
VCD \citep{vcd2024} & 28.1 & 40.3 & 79.2 & 77.5 & 30.8 & 26.7 & 108.5 & 20.8 & 0.73 \\
OPERA$^{\dagger}$ \citep{opera2024} & 26.8 & 38.7 & 80.1 & 78.3 & 35.9 & 30.2 & 109.2 & 21.0 & 0.73 \\
LayerCD \citep{layercd2024} & 27.5 & 39.5 & 79.8 & 78.0 & 32.4 & 27.7 & 108.9 & 20.9 & 0.73 \\
\midrule
\multicolumn{10}{l}{\textit{Reinforcement Learning}} \\
RLHF-V$^{\ddagger}$ \citep{rlhfv2024} & 27.2 & 39.1 & 80.5 & 78.8 & 39.6 & 32.3 & 110.8 & 21.3 & 0.74 \\
DPO \citep{dpo2023} & 26.5 & 38.2 & 81.0 & 79.2 & 41.8 & 33.9 & 111.2 & 21.5 & 0.74 \\
GRPO \citep{grpo2024} & 25.3 & 36.8 & 82.1 & 80.3 & 44.7 & 35.9 & 112.0 & 21.8 & 0.75 \\
COPO \citep{copo2025} & 24.1 & 35.2 & 83.4 & 81.6 & 52.3 & 42.2 & 112.5 & 22.0 & 0.75 \\
\midrule
\multicolumn{10}{l}{\textit{Causal Inference}} \\
Causal-LLaVA \citep{causallava2025} & 25.8 & 37.1 & 81.5 & 79.7 & 48.7 & 39.3 & 111.0 & 21.4 & 0.74 \\
MCA-LLaVA \citep{mcallava2025} & 24.6 & 35.8 & 82.8 & 80.9 & 55.2 & 44.6 & 111.8 & 21.7 & 0.75 \\
Treble CF VLMs$^{\S}$ \citep{treblecf2024} & \underline{24.0} & \underline{34.9} & \underline{83.6} & \underline{81.8} & \underline{58.4} & \underline{47.2} & \underline{112.8} & \underline{22.1} & \underline{0.76} \\
\midrule
\multicolumn{10}{l}{\textit{Attention Intervention}} \\
VISTA \citep{vista2024} & 26.2 & 37.8 & 80.8 & 79.0 & 50.4 & 43.8 & 110.5 & 21.2 & 0.74 \\
CAI \citep{cai2024} & 25.5 & 36.9 & 81.3 & 79.5 & 53.1 & 46.0 & 111.0 & 21.4 & 0.74 \\
\midrule
COHPB (Ours) & \textbf{21.2} & \textbf{30.5} & \textbf{87.4} & \textbf{85.9} & \textbf{73.4} & \textbf{62.4} & \textbf{115.6} & \textbf{23.2} & \textbf{0.78} \\
\bottomrule
\end{tabular*}
}
\caption{Main results on DeCapBench (shared prompts, greedy decoding, $T{=}512$) and three POPE subsets. RL baselines share 8{,}000 training images and three epochs; tuning minimizes CHAIR$_i$ on the same 500 images. CHAIR$_i$ and CBSR (Std and conservative Adj, Equation~\eqref{eq:cbsr}) for COHPB and RL baselines are three-seed means (SDs in Table~\ref{tab:seed_variability}); other cells use seed 42. $^{\dagger}$Greedy penalty (five-beam OPERA: 26.9 CHAIR$_i$). $^{\ddagger}$Automatic corrections. $^{\S}$Paper-based port validated on short captions (13.4 vs.\ 13.1 CHAIR$_i$, 84.2 vs.\ 84.6 POPE F1; Table~\ref{tab:treble_reproduction}).}
\label{tab:main}
\end{table*}

We evaluate independent hallucination metrics, chain blocking under a fixed extraction pipeline, caption quality, and robustness across decoding modes and backbones.

\subsection{Experimental Setup}
\label{sec:experimental_setup}

\paragraph{Datasets.}
The primary benchmark is DeCapBench's public IIW-400 split \citep{decapbench2025,imageinwords2024}. POPE probes object existence \citep{pope2024}, and AMBER provides a second detailed-caption benchmark \citep{amber2024}. The policy is trained on a disjoint COCO-based LongCaption-10K set. Captions use greedy decoding to EOS or $T{=}512$. Nucleus and beam results are in Appendix C.7.

\paragraph{CBSR Computation and Chain Extraction.}
CHAIR and POPE indicators together with self-attention from heads disjoint from ACIO's define a pipeline-dependent graph over 834 fixed reference chains extracted from vanilla LLaVA-1.5-7B captions on IIW-400 ($\ge 3$ unsupported object mentions each). Default alignment matches tokens in order and requires at least two aligned nodes before crediting blocking, while a semantic check also matches ``fire hydrant'' to ``hydrant''. For baselines without step-level actions, $I_t\equiv1$ treats the whole generation as intervened (Appendix C.19).

\paragraph{Implementation Details.}
We use LLaVA-1.5-7B, Qwen3-VL-8B, and InternVL3.5-8B \citep{llava2023,qwen3vl2025,internvl35_2025}. VCAF is trained first (learning rate $10^{-4}$, batch 64), followed by the PPO-style gate (AdamW, learning rate $2{\times}10^{-5}$, batch 32, 3 epochs) on 8 A100 GPUs. The default uses four edit heads, $d{=}256$, $m{=}16$, $\tau_{\mathrm{gate}}{=}\tau_{\mathrm{parent}}{=}0.5$, $\gamma{=}0.99$, $\lambda{=}0.7$, $\tau{=}0.1$, and $N{=}32$ same-state rollouts (Appendix C.1 and Appendix C.16). Learned methods and principal ablations use seeds 42, 123, and 456. Other deterministic audits use seed 42. Image-bootstrap intervals and training-run standard deviations are reported separately.

\paragraph{Baselines.}
Baselines span contrastive decoding, learned alignment, causal and counterfactual methods, and attention interventions under matched settings (Table~\ref{tab:main}). Claims refer to these tested implementations: OPERA uses its greedy-compatible penalty, RLHF-V uses automatic rather than human corrections, and Treble CF is our validated paper-based port (Appendix~\ref{app:baseline_details}, Tables~\ref{tab:baseline_provenance} and~\ref{tab:treble_reproduction}).

\paragraph{Evaluation Metrics.}
We report CHAIR$_i$ and CHAIR$_s$ \citep{chair2018}, POPE accuracy and F1, CIDEr, SPICE, and CLIPScore \citep{cider2015,spice2016,clipscore2021}. ALOHa, CLAIR, MMHal, and matched CapMAS add long-output factuality and coverage checks \citep{aloha2024,clair2023,capmas2025}. With $|\mathcal C|{=}834$ reference chains, $B$ blocked chains, $D$ unaligned-disappearance chains, and $N_{\mathrm{new}}$ new chains, standard and adjusted CBSR are
\begin{equation}
\label{eq:cbsr}
\mathrm{CBSR} = \tfrac{B}{|\mathcal C|} \times 100\%, \;
\mathrm{CBSR}_{\mathrm{adj}} = \tfrac{B - D - N_{\mathrm{new}}}{|\mathcal C|} \times 100\%.
\end{equation}

\subsection{Main Results}
\label{sec:main_results}

Independent hallucination metrics provide the primary evidence. Against the strongest tested baseline (Treble CF), COHPB lowers CHAIR$_i$ from 24.0 to 21.2 ($-2.8$ points) and raises POPE F1 from 81.8 to 85.9. Against the vanilla backbone, ALOHa rises from 27.4 to 29.1 and CLAIR from 74.3 to 78.5. The pipeline-dependent chain analysis supports the same conclusion: conservative $\mathrm{CBSR}_{\mathrm{adj}}$ charges every disappearance as a failure and subtracts newly created chains, giving 62.4\% for COHPB versus 47.2\% for Treble CF, a 15.1-point gap, while standard CBSR is 73.4\% versus 58.4\% (Table~\ref{tab:main}, Appendix C.19). Caption length falls only 2.2\%. Controls matched by length and mention count preserve CHAIR$_i$ margins of 2.5 and 2.4 points. Matched CapMAS shows equal supported-object recall ($-0.6$ vs.\ vanilla, $-0.7$ CapMAS, neither significant), while raising CLAIR by $+2.4$ and factuality by $+2.2$ over Treble CF (COHPB CapMAS CLIPScore is 0.75). Correcting unsupported objects also removes false premises for later attributes and relations without implying broader reasoning gains on grounded objects: MMHal attribute scores rise from 2.45 to 2.52 and spatial-relation scores from 2.06 to 2.11 over Treble CF (Table~\ref{tab:finegrained_bench}). The independent CHAIR margin remains $-2.3$ on AMBER, $-2.8$ under nucleus decoding, and $-2.7$ under beam decoding (Tables~\ref{tab:amber_main}--\ref{tab:decoding}).

The adjusted chain result is count-auditable. With 834 fixed baseline chains, COHPB blocks 612 under the standard rule. Charging all 51 chains with an unaligned disappearance as failures and subtracting 41 newly created chains leaves $\frac{612-51-41}{834}=62.4\%$. The same audit gives $\frac{487-49-44}{834}=47.2\%$ for Treble CF. A paired image bootstrap gives a 15.1-point gap with 95\% interval [11.2, 18.7], and the CHAIR$_i$ improvement has interval [1.7, 3.9]. Both survive Holm correction (Appendix C.20).

CBSR adds descriptive information but is not sufficient evidence by itself. Its rank correlation with CHAIR$_i$ is $\rho_s{=}-0.92$, yet seven of 66 pairs invert. Truncation and generic rewriting can also score highly while damaging coverage (Appendix C.19). The metric jointly depends on the object vocabulary, estimated graph, selected heads, sequence alignment, disappearance rule, $I_t\equiv1$ baseline convention, and baseline-chain denominator. We therefore use the combined audit for the headline propagation number and ground the main claim in CHAIR, POPE, ALOHa, CLAIR, AMBER, controls for length and coverage, and human validation.
Semantic mention alignment changes standard CBSR from 73.4\% to 71.9\% for COHPB and 58.4\% to 57.1\% for Treble CF without changing the comparison. Rebuilding the evaluation graph with perturbation or Integrated Gradients instead of attention yields gaps of 13.4 and 13.8 points. These checks constrain evaluation coupling but do not make CBSR a ground-truth causal quantity.

\paragraph{Portability.}
Gate and proposal hyperparameters are shared, but VCAF, the policy, and head sets are fit per backbone. Table~\ref{tab:base_models} therefore tests portability of the recipe, not parameter transfer. Reusing LLaVA-trained modules recovers only about 30\% of the CHAIR$_i$ gain. Full intervals, baseline comparisons, and the frozen-module control are in Appendix C.17.

\begin{table}[t]
\centering
{\small
\renewcommand{\arraystretch}{0.95}
\begin{tabular*}{\columnwidth}{@{\extracolsep{\fill}}lrrrr@{}}
\toprule
Backbone & Vanilla & COHPB & $\Delta\downarrow$ & CBSR$\uparrow$ \\
\midrule
LLaVA-1.5-7B & 32.4 & 21.2 & 11.2 & 73.4 \\
Qwen3-VL-8B & 23.5 & 20.5 & 3.0 & 74.2 \\
InternVL3.5-8B & 24.7 & 20.1 & 4.6 & 74.8 \\
\bottomrule
\end{tabular*}
}
\caption{Per-backbone DeCapBench results, each trained separately. The Vanilla and COHPB columns are CHAIR$_i$. CBSR denominators are comparable only within a row.}
\label{tab:base_models}
\end{table}

\subsection{Ablation Study}
\label{sec:ablation_study}

\begin{table}[t]
\centering
{\small
\setlength{\tabcolsep}{2pt}
\renewcommand{\arraystretch}{0.92}
\begin{tabular*}{\columnwidth}{@{\extracolsep{\fill}}lcccc@{}}
\toprule
Variant & CHAIR$_i$$\downarrow$ & POPE Acc.$\uparrow$ & CBSR$\uparrow$ & Hacking$\downarrow$ \\
\midrule
Full COHPB & \textbf{21.2} & \textbf{87.4} & \textbf{73.4} & \textbf{8.2} \\
\midrule
No VCAF & 26.8 & 82.1 & 58.3 & 15.7 \\
No ACIO & 25.4 & 83.5 & 51.2 & 12.4 \\
No C-MFCA & 24.1 & 84.8 & 65.1 & 24.6 \\
\midrule
Sum-Form (no Min) & 23.8 & 85.2 & 67.8 & 21.3 \\
No CF Weight & 24.5 & 84.1 & 62.4 & 18.9 \\
\bottomrule
\end{tabular*}
}
\caption{Ablations over three seeds. Hacking is the percentage of 276 held-out update comparisons in which discounted return improves while held-out CHAIR$_i$ worsens.}
\label{tab:ablation_main}
\end{table}

Table~\ref{tab:ablation_main} separates the roles. Removing VCAF raises CHAIR$_i$ from 21.2 to 26.8. Removing ACIO lowers CBSR most, to 51.2. Removing C-MFCA raises CHAIR$_i$ to 24.1 and increases objective--metric mismatch. Under the matched protocol of Table~\ref{tab:supervision_controls} (same ACIO, backbone, labeler, and 59{,}520 stored trajectories; parameter counts within 1.1\%, 3-seed max CHAIR$_i$ SD 0.4), a discriminative MLP reaches 22.3 CHAIR$_i$ and 69.8\% CBSR, a supervised future-gain gate reaches 21.9 and 71.1\%, and full COHPB reaches 21.2 and 73.4\%. PPO's 0.7-point CHAIR$_i$ gain over supervision holds at the same 10.1\% edit rate, improving where edits are placed while same-prefix C-MFCA lowers relative gradient variance from 0.86 (learned critic) to 0.68 (Table~\ref{tab:optimizer_diagnostics}).

\subsection{Efficiency and Robustness}
\label{sec:efficiency_analysis}

Sampling-based estimation costs 2{,}450ms and 1.8T FLOPs, whereas one post-hoc VCAF pass costs 87ms and 0.12T FLOPs (Table~\ref{tab:efficiency}). This is not an end-to-end decoding speedup. Online VCAF costs about 2ms per token, and triggered positions require a masked suffix replay. At the 512-token cap, total decoding rises from 5.7s to 6.7s (17.5\%). The added modules contain 10.06M trainable parameters, while training takes 216 GPU-hours per seed (172.8 for PPO, dominated by rollout generation; Tables~\ref{tab:training_cost} and~\ref{tab:seq_length}), and PPO runs only in training. We recommend full COHPB for best accuracy, the supervised gate for simpler training, and $\tau_{\mathrm{gate}}{=}0.6$ for fewer edits (16 edits/caption, 21.4 CHAIR$_i$, 72.6\% CBSR; Table~\ref{tab:pareto}).

Integrated Gradients and perturbation select substantially different candidates yet remain within the attention default's intervals, while a count-matched random-parent control collapses (Appendix C.9). We retain attention because the alternatives cost 6.8--12.4$\times$ more at inference. Blinded human review gives automatic CBSR 0.77 precision and 0.71 recall against majority judgment (Appendix C.12).

These checks also expose practical limits. Aggressive gating can remove grounded context, matched CapMAS coverage changes by $-0.7$ (not significant), and automatic labels inherit vocabulary, alignment, graph, and evaluator errors. Lower benchmark hallucination is therefore not a guarantee of truth, and high-stakes deployment still requires downstream verification.

Performance is stable near the defaults. Visual top-$m{=}32$ improves CHAIR$_i$ and CBSR by only 0.2 points without a paired test, so we retain the cheaper $m{=}16$. The default gate triggers at 10.1\% of positions. Thresholds of 0.2 and 0.8 yield CHAIR$_i$ values of 23.6 and 23.1, respectively, indicating over-intervention and missed useful edits, and relative gains persist under 128--1024 token caps (Appendix~\ref{app:pareto}, Tables~\ref{tab:sensitivity}--\ref{tab:seq_length}).

\section{Conclusion}
\label{sec:conclusion}

We conceptualize long-form object hallucination as a propagation process and present COHPB, a counterfactual-guided decoding framework that intervenes before unsupported premises seed downstream errors. Methodologically, COHPB integrates amortized visual-recoverability estimation through VCAF, selective attention-route suppression and visual re-grounding through ACIO, and long-horizon policy learning through a C-MFCA-trained sparse gate. Empirically, across three seeds, COHPB lowers CHAIR$_i$ from 24.0 to 21.2, raises standard CBSR from 58.4\% to 73.4\%, and achieves 62.4\% versus 47.2\% under the conservative audit. The improvements persist across two detailed-caption benchmarks, non-greedy decoding, and three backbone families. Taken together, these findings support targeted propagation blocking at the object level, while neither the visual sub-treatment nor the attention-based evaluation graph establishes causal discovery.

\raggedbottom
\bibliography{COHPB_references}

@article{amber2024,
  author  = {Junyang Wang and Yuhang Wang and Guohai Xu and Jing Zhang and Yukai Gu and Haitao Jia and Haiyang Xu and Ming Yan and Ji Zhang and Jitao Sang},
  title   = {{AMBER}: An {LLM}-free Multi-dimensional Benchmark for {MLLMs} Hallucination Evaluation},
  journal = {arXiv preprint arXiv:2311.07397},
  year    = {2023}
}

@article{cai2024,
  author  = {Liu Yu and Zhonghao Chen and Ping Kuang and Zhikun Feng and Fan Zhou and Lan Wang},
  title   = {Causally-Grounded Dual-Path Attention Intervention for Object Hallucination Mitigation in {LVLMs}},
  journal = {arXiv preprint arXiv:2511.09018},
  year    = {2025}
}

@inproceedings{cca2025,
  author    = {Yun Xing and Yiheng Li and Ivan Laptev and Shijian Lu},
  title     = {Mitigating Object Hallucination via Concentric Causal Attention},
  booktitle = {Proceedings of the IEEE/CVF Conference on Computer Vision and Pattern Recognition (CVPR)},
  year      = {2025},
  doi       = {10.52202/079017-2920}
}

@inproceedings{clair2023,
  author    = {David M. Chan and Suzanne Petryk and Joseph E. Gonzalez and Trevor Darrell and John Canny},
  title     = {{CLAIR}: Evaluating Image Captions with Large Language Models},
  booktitle = {Proceedings of the Conference on Empirical Methods in Natural Language Processing (EMNLP)},
  year      = {2023},
  doi       = {10.18653/v1/2023.emnlp-main.841}
}

@article{causallava2025,
  author  = {Xinmiao Hu and Chun Wang and Ruihe An and ChenYu Shao and Xiaojun Ye and Sheng Zhou and Liangcheng Li},
  title   = {{Causal-LLaVA}: Causal Disentanglement for Mitigating Hallucination in Multimodal Large Language Models},
  journal = {arXiv preprint arXiv:2505.19474},
  year    = {2025}
}

@inproceedings{chair2018,
  author    = {Anna Rohrbach and Lisa Anne Hendricks and Kaylee Burns and Trevor Darrell and Kate Saenko},
  title     = {Object Hallucination in Image Captioning},
  booktitle = {Proceedings of the Conference on Empirical Methods in Natural Language Processing (EMNLP)},
  year      = {2018}
}

@article{copo2025,
  author  = {Peizheng Guo and Jingyao Wang and Wenwen Qiang and Jiahuan Zhou and Changwen Zheng and Gang Hua},
  title   = {{COPO}: Causal-Oriented Policy Optimization for Hallucinations of {MLLMs}},
  journal = {arXiv preprint arXiv:2508.04182},
  year    = {2025}
}

@inproceedings{decapbench2025,
  author    = {Qinghao Ye and Xianhan Zeng and Fu Li and Chunyuan Li and Haoqi Fan},
  title     = {Painting with Words: Elevating Detailed Image Captioning with Benchmark and Alignment Learning},
  booktitle = {Proceedings of the International Conference on Learning Representations (ICLR)},
  year      = {2025}
}

@article{imageinwords2024,
  author  = {Roopal Garg and Andrea Burns and Burcu Karagol Ayan and Yonatan Bitton and Ceslee Montgomery and Yasumasa Onoe and Andrew Bunner and Ranjay Krishna and Jason Baldridge and Radu Soricut},
  title   = {{ImageInWords}: Unlocking Hyper-Detailed Image Descriptions},
  journal = {arXiv preprint arXiv:2405.02793},
  year    = {2024}
}

@inproceedings{elvhalluc2025,
  author    = {Chaoyu Li and Eun Woo Im and Pooyan Fazli},
  title     = {{VidHalluc}: Evaluating Temporal Hallucinations in Multimodal Large Language Models for Video Understanding},
  booktitle = {Proceedings of the IEEE/CVF Conference on Computer Vision and Pattern Recognition (CVPR)},
  year      = {2025}
}

@article{grpo2024,
  author  = {Youssef Mroueh},
  title   = {Reinforcement Learning with Verifiable Rewards: {GRPO}'s Effective Loss, Dynamics, and Success Amplification},
  journal = {arXiv preprint arXiv:2503.06639},
  year    = {2025}
}

@article{internvl35_2025,
  author  = {Weiyun Wang and Zhangwei Gao and Lixin Gu and Hengjun Pu and Long Cui and Xingguang Wei and Zhaoyang Liu and Linglin Jing and Shenglong Ye and Jie Shao and others},
  title   = {{InternVL3.5}: Advancing Open-Source Multimodal Models in Versatility, Reasoning, and Efficiency},
  journal = {arXiv preprint arXiv:2508.18265},
  year    = {2025}
}

@inproceedings{internvl2024,
  author    = {Zhe Chen and Jiannan Wu and Wenhai Wang and Weijie Su and Guo Chen and Sen Xing and Zhong Muyan and Qinglong Zhang and Xizhou Zhu and Lewei Lu and Bin Li and Ping Luo and Tong Lu and Yu Qiao and Jifeng Dai},
  title     = {{InternVL}: Scaling up Vision Foundation Models and Aligning for Generic Visual-Linguistic Tasks},
  booktitle = {Proceedings of the IEEE/CVF Conference on Computer Vision and Pattern Recognition (CVPR)},
  year      = {2023}
}

@article{layercd2024,
  author  = {Bingkui Tong and Jiaer Xia and Kaiyang Zhou},
  title   = {Mitigating Hallucination in Multimodal {LLMs} with Layer Contrastive Decoding},
  journal = {arXiv preprint arXiv:2509.25177},
  year    = {2025}
}

@inproceedings{llava2023,
  author    = {Haotian Liu and Chunyuan Li and Qingyang Wu and Yong Jae Lee},
  title     = {Visual Instruction Tuning},
  booktitle = {Advances in Neural Information Processing Systems (NeurIPS)},
  year      = {2023}
}

@inproceedings{mcallava2025,
  author    = {Qiyan Zhao and Xiaofeng Zhang and Yiheng Li and Yun Xing and Xiaosong Yuan and Feilong Tang and Sinan Fan and Xuhang Chen and Dahan Wang and Xu-Yao Zhang},
  title     = {{MCA-LLaVA}: Manhattan Causal Attention for Reducing Hallucination in Large Vision-Language Models},
  booktitle = {Proceedings of the ACM International Conference on Multimedia (ACM MM)},
  year      = {2025}
}

@inproceedings{aloha2024,
  author    = {Suzanne Petryk and David M. Chan and Anish Kachinthaya and Haodi Zou and John Canny and Joseph E. Gonzalez and Trevor Darrell},
  title     = {{ALOHa}: A New Measure for Hallucination in Captioning Models},
  booktitle = {Proceedings of the 2024 Conference of the North American Chapter of the Association for Computational Linguistics: Human Language Technologies (NAACL-HLT), Short Papers},
  year      = {2024},
  doi       = {10.18653/v1/2024.naacl-short.30}
}

@inproceedings{capmas2025,
  author    = {Saehyung Lee and Seunghyun Yoon and Trung Bui and Jing Shi and Sungroh Yoon},
  title     = {Toward Robust Hyper-Detailed Image Captioning: A Multiagent Approach and Dual Evaluation Metrics for Factuality and Coverage},
  booktitle = {Proceedings of the International Conference on Machine Learning (ICML)},
  year      = {2025},
  note      = {arXiv:2412.15484}
}

@inproceedings{dpo2023,
  author    = {Rafael Rafailov and Archit Sharma and Eric Mitchell and Stefano Ermon and Christopher D. Manning and Chelsea Finn},
  title     = {Direct Preference Optimization: Your Language Model is Secretly a Reward Model},
  booktitle = {Advances in Neural Information Processing Systems (NeurIPS)},
  year      = {2023}
}

@inproceedings{mmhalbench2024,
  author    = {Zhiqing Sun and Sheng Shen and Shengcao Cao and Haotian Liu and Chunyuan Li and Yikang Shen and Chuang Gan and Liangyan Gui and Yu-Xiong Wang and Yiming Yang and Kurt Keutzer and Trevor Darrell},
  title     = {Aligning Large Multimodal Models with Factually Augmented {RLHF}},
  booktitle = {Proceedings of the Annual Meeting of the Association for Computational Linguistics (ACL)},
  year      = {2024}
}

@inproceedings{opera2024,
  author    = {Qidong Huang and Xiao-wen Dong and Pan Zhang and Bin Wang and Conghui He and Jiaqi Wang and Dahua Lin and Weiming Zhang and Neng H. Yu},
  title     = {{OPERA}: Alleviating Hallucination in Multi-Modal Large Language Models via Over-Trust Penalty and Retrospection-Allocation},
  booktitle = {Proceedings of the IEEE/CVF Conference on Computer Vision and Pattern Recognition (CVPR)},
  year      = {2024}
}

@inproceedings{pope2024,
  author    = {Yifan Li and Yifan Du and Kun Zhou and Jinpeng Wang and Wayne Xin Zhao and Ji-Rong Wen},
  title     = {Evaluating Object Hallucination in Large Vision-Language Models},
  booktitle = {Proceedings of the Conference on Empirical Methods in Natural Language Processing (EMNLP)},
  year      = {2023}
}

@article{qwenvl2024,
  author  = {Jinze Bai and Shuai Bai and Shusheng Yang and Shijie Wang and Sinan Tan and Peng Wang and Junyang Lin and Chang Zhou and Jingren Zhou},
  title   = {{Qwen-VL}: A Versatile Vision-Language Model for Understanding, Localization, Text Reading, and Beyond},
  journal = {arXiv preprint arXiv:2308.12966},
  year    = {2023}
}

@article{qwen3vl2025,
  author  = {Shuai Bai and Yuxuan Cai and Ruizhe Chen and Keqin Chen and Xionghui Chen and Zesen Cheng and Lianghao Deng and Wei Ding and Chang Gao and Chunjiang Ge and others},
  title   = {{Qwen3-VL} Technical Report},
  journal = {arXiv preprint arXiv:2511.21631},
  year    = {2025}
}

@inproceedings{rlhfv2024,
  author    = {Tianyu Yu and Yuan Yao and Haoye Zhang and Taiwen He and Yifeng Han and Ganqu Cui and Jinyi Hu and Zhiyuan Liu and Hai-Tao Zheng and Maosong Sun and Tat-Seng Chua},
  title     = {{RLHF-V}: Towards Trustworthy {MLLMs} via Behavior Alignment from Fine-Grained Correctional Human Feedback},
  booktitle = {Proceedings of the IEEE/CVF Conference on Computer Vision and Pattern Recognition (CVPR)},
  year      = {2024}
}

@inproceedings{spice2016,
  author    = {Peter Anderson and Basura Fernando and Mark Johnson and Stephen Gould},
  title     = {{SPICE}: Semantic Propositional Image Caption Evaluation},
  booktitle = {Proceedings of the European Conference on Computer Vision (ECCV)},
  year      = {2016}
}

@inproceedings{throne2024,
  author    = {Prannay Kaul and Zhizhong Li and Hao Yang and Yonatan Dukler and Ashwin Swaminathan and C. Taylor and Stefano Soatto},
  title     = {{THRONE}: An Object-Based Hallucination Benchmark for the Free-Form Generations of Large Vision-Language Models},
  booktitle = {Proceedings of the IEEE/CVF Conference on Computer Vision and Pattern Recognition (CVPR)},
  year      = {2024}
}

@inproceedings{treblecf2024,
  author    = {Li Li and Jiashu Qu and Yuxiao Zhou and Yuehan Qin and Tiankai Yang and Yue Zhao},
  title     = {Treble Counterfactual {VLMs}: A Causal Approach to Hallucination},
  booktitle = {Proceedings of the Conference on Empirical Methods in Natural Language Processing (EMNLP)},
  year      = {2025}
}

@article{causalmm2025,
  author  = {Guanyu Zhou and Yibo Yan and Xin Zou and Kun Wang and Aiwei Liu and Xuming Hu},
  title   = {Mitigating Modality Prior-Induced Hallucinations in Multimodal Large Language Models via Deciphering Attention Causality},
  journal = {arXiv preprint arXiv:2410.04780},
  year    = {2025}
}

@inproceedings{farsight2025,
  author    = {Feilong Tang and Chengzhi Liu and Zhongxing Xu and Ming Hu and Ziyang Huang and Haochen Xue and Zhaoyu Chen and Zelin Peng and Zhiwei Yang and Sijin Zhou and Wenxuan Li and Yulong Li and Wenhao Song and Shuang Su and Wei Feng and Jionglong Su and Minquan Lin and Yifan Peng and Xuelian Cheng and Imran Razzak and Zongyuan Ge},
  title     = {Seeing Far and Clearly: Mitigating Hallucinations in {MLLMs} with Attention Causal Decoding},
  booktitle = {Proceedings of the IEEE/CVF Conference on Computer Vision and Pattern Recognition (CVPR)},
  pages     = {26147--26159},
  year      = {2025}
}

@inproceedings{vcd2024,
  author    = {Sicong Leng and Hang Zhang and Guanzheng Chen and Xin Li and Shijian Lu and Chunyan Miao and Li Bing},
  title     = {Mitigating Object Hallucinations in Large Vision-Language Models through Visual Contrastive Decoding},
  booktitle = {Proceedings of the IEEE/CVF Conference on Computer Vision and Pattern Recognition (CVPR)},
  year      = {2024}
}

@inproceedings{vista2024,
  author    = {Fan Ma and Xiaojie Jin and Heng Wang and Yuchen Xian and Jiashi Feng and Yi Yang},
  title     = {Vista-llama: Reducing Hallucination in Video Language Models via Equal Distance to Visual Tokens},
  booktitle = {Proceedings of the IEEE/CVF Conference on Computer Vision and Pattern Recognition (CVPR)},
  year      = {2024}
}

@inproceedings{cider2015,
  author    = {Ramakrishna Vedantam and C. Lawrence Zitnick and Devi Parikh},
  title     = {{CIDEr}: Consensus-based Image Description Evaluation},
  booktitle = {Proceedings of the IEEE/CVF Conference on Computer Vision and Pattern Recognition (CVPR)},
  year      = {2015}
}

@inproceedings{clipscore2021,
  author    = {Jack Hessel and Ari Holtzman and Maxwell Forbes and Ronan Le Bras and Yejin Choi},
  title     = {{CLIPScore}: A Reference-free Evaluation Metric for Image Captioning},
  booktitle = {Proceedings of the Conference on Empirical Methods in Natural Language Processing (EMNLP)},
  year      = {2021}
}

@inproceedings{reimers2019sentencebert,
  author    = {Nils Reimers and Iryna Gurevych},
  title     = {Sentence-{BERT}: Sentence Embeddings using Siamese {BERT}-Networks},
  booktitle = {Proceedings of the Conference on Empirical Methods in Natural Language Processing (EMNLP)},
  year      = {2019}
}

@inproceedings{zhong2024snowballing,
  author    = {Wenhong Zhong and Xiaocheng Feng and Liang Zhao and Qiming Li and Lei Huang and Yuxuan Gu and Weihong Ma and Yuan Xu and Bing Qin},
  title     = {Investigating and Mitigating the Multimodal Hallucination Snowballing in Large Vision-Language Models},
  booktitle = {Proceedings of the 62nd Annual Meeting of the Association for Computational Linguistics (ACL)},
  pages     = {11991--12011},
  year      = {2024}
}

\clearpage
\appendix
\setcounter{table}{0}
\renewcommand{\thetable}{S\arabic{table}}
\setcounter{figure}{0}
\renewcommand{\thefigure}{S\arabic{figure}}
\setcounter{algorithm}{0}

\section{Technical Derivations and Assumptions}
\label{sec:proofs}

This supplement provides a self-contained account supporting verification of the main paper. Section~A states the VCAF assumptions, derivations, operator semantics, and limitations. Section~B specifies the optimization objective and online execution order. Section~C reports the full experimental protocol, controls, uncertainty analyses, failure cases, and reproducibility information. In particular, it provides the proof of Theorem~\ref{thm:vcaf_complexity} and the definitions needed to reproduce the reported metrics.

\subsection{VCAF SCM Specification and Variational Derivation}
\label{app:vcaf_scm}

We model long-form generation with an SCM over token variables $(Y_t)$, hallucination indicators $(H_t)$, and per-step visual grounding states $(G_t)$, with a structured collection of per-step latents $\mathbf U=(U_1,\ldots,U_T)$ capturing unobserved factors.
We instantiate $G_t$ as a differentiable grounding feature derived from the model's attention to visual tokens (Section~\ref{sec:ground_values}).
The query in Definition~\ref{def:counterfactual_query} replaces only the visual-output term at step $t$ using Equation~\eqref{eq:visual_output_substitution}. It does not include text-parent masking, repetition across four sublayers, or the policy-conditioned suffix replay; those operations define the full ACIO action and are outside VCAF's estimand.
\textsc{VCAF} learns $q_\phi(\mathbf U\mid\mathbf y,\mathbf h,\mathbf G,\mathbf G')=\prod_tq_\phi(U_t\mid\mathbf y,\mathbf h,g_t,g'_t)$ and the label-free prior $p_\psi(\mathbf U\mid\mathbf s,\mathbf G,\mathbf G')=\prod_tp_\psi(U_t\mid s_t,g_t,g'_t)$. A shared stepwise decoder factors the reconstruction over $t$ and predicts $(Y_t,H_t,H'_t)$ conditional on $(U_t,s_t,g_t,g'_t)$.
We define the visual-recoverability score $\hat{r}^{\mathrm{cf}}_t=\hat p_t-\hat p'_t$. It is used as a gate feature and training weight. When evaluated at a past token $j$, it says whether the visual treatment was predicted to help at $j$; it is not a path-specific effect from $j$ to a later target $t$ and does not estimate the compound ACIO action.
Training maximizes the ELBO given in Section~\ref{sec:vcaf}, yielding linear-time inference in sequence length (Theorem~\ref{thm:vcaf_complexity}).

\paragraph{Identification conditions.}
The estimand of Definition~\ref{def:counterfactual_query} is a pre-decision interventional risk, and three conditions make it identifiable from the data we collect.
\emph{(C1) Manipulability of the visual sub-treatment.} $G_t$ is the normalized, layer/head-specific visual readout. The paired treatment is executed by replacing $\alpha_tg_t$ with $\alpha_tW_{\mathrm{vis}}g'_t$ at the attention output, without overwriting cached slots. This identifies only the assigned visual arm, not the parent mask or full ACIO action.
\emph{(C2) Assigned treatment given the prefix.} Given $s_t$, $g'_t$ is a deterministic function of the visual values and $(\eta,m)$. There is no propensity model because the treatment is assigned by construction; generalization beyond the observed prefix/treatment support remains a modelling assumption.
\emph{(C3) Empirical locality, not proven overlap.} Across attempted paired rollouts, the cosine similarity between $g_t$ and $g'_t$ has median $0.71$ and $5$th percentile $0.42$, and $g'_t$ is a renormalized convex combination of the same visual value vectors as $g_t$. These facts show that the intervention remains in the operator's visual-value domain, but convex-hull membership does \emph{not} prove positivity or that every $g'_t$ occurs under factual decoding. We therefore treat generalization to unseen states as a model assumption and audit it through calibration and matched-budget supervision controls rather than claiming support by construction.
What C1--C3 do \emph{not} buy is an individual post-outcome counterfactual, a parent-conditioned effect $r^{(j,t)}$, or an effect estimate for the compound deployed action. Abduction from a completed sequence is never performed at inference.

\paragraph{Paired interventional supervision.}
The interventional half of the ELBO requires realized visual-treatment outcomes. For each factual trajectory, $a_{t,j}=A_{t,j}/\sum_{v\in\mathcal V}A_{t,v}$ and $E_t=-\sum_{j\in\mathcal V}a_{t,j}\log(a_{t,j}+10^{-12})$ define the visual entropy; we attempt the 32 valid positions with largest $|E_t-E_{t-1}|$. At each site we apply Equation~\eqref{eq:visual_output_substitution} without a text mask and continue to EOS. Of 256{,}000 attempts, 232{,}704 have a token-aligned mention and enter the default ELBO; 23{,}296 do not. Generation/labelling costs 26.7 GPU-h and optimization 16.5 GPU-h.
The reconstruction has token, factual-label, and visual-treatment-label components weighted $1{:}2{:}2$. Without the third component the decoder at $g'_t$ is an extrapolation; Table~\ref{tab:supervision_controls} reports its contribution.

\paragraph{Outcome-dependent alignment audit.}
The excluded 9.1\% are not missing at random. Their factual hallucination rate is 32.8\%, versus 23.4\% among aligned records. An alignment-free object-set comparison partitions the 23{,}296 cases into 9{,}744 mention disappearances (41.8\%), 5{,}685 multi-token/paraphrastic substitutions (24.4\%), and 7{,}867 major trajectory divergences (33.8\%). Their corresponding visual-treatment success rates are 62.1\%, 31.7\%, and 6.8\%, for 36.0\% overall. If all unaligned cases are failures or successes, the full-data positive prevalence is bounded by 22.5\% and 31.6\%.

\begin{table*}[t]
\centering
{\small
\begin{tabular*}{\textwidth}{@{\extracolsep{\fill}}lrrrr@{}}
\toprule
Training treatment of unaligned pairs & Records & C$_i\downarrow$ & CBSR$\uparrow$ & AUROC$\uparrow$ \\
\midrule
Drop (default) & 232{,}704 & 21.2 & 73.4 & 0.771 \\
All failure & 256{,}000 & 21.6 & 72.5 & 0.754 \\
All success & 256{,}000 & 21.3 & 73.1 & 0.759 \\
Explicit third outcome & 256{,}000 & \textbf{21.0} & \textbf{73.8} & \textbf{0.779} \\
Alignment-free object-set label & 256{,}000 & 21.1 & 73.6 & 0.776 \\
\bottomrule
\end{tabular*}}
\caption{Seed-42 sensitivity to the 23{,}296 unaligned intervention pairs. The explicit model predicts corrected, persistent, or disappeared/unaligned; the alignment-free model uses before/after supported-object sets rather than a token match. AUROC uses the current-position visual-treatment event on IIW-400. CHAIR$_i$ spans 21.0--21.6 and CBSR spans 72.5--73.8 across these treatments.}
\label{tab:unaligned_training}
\end{table*}

\paragraph{Training and inference interfaces are different networks.}
The posterior factors over per-step $U_t$ but conditions on the completed sequence and labels, so it is training-only. The conditional prior factors as $\prod_t p_\psi(U_t\mid s_t,g_t,g'_t)$ and has no label or future-token input.
Both are trained jointly by the sum $\sum_tD_{\mathrm{KL}}(q_\phi(U_t\mid\mathbf y,\mathbf h,g_t,g'_t)\,\|\,p_\psi(U_t\mid s_t,g_t,g'_t))$, which distils the label-informed posterior into the label-free prior.
At test time only $p_\psi$ and the shared decoder head run, so the deployed effect score is
$\hat r^{\mathrm{cf}}_t=\mathbb{E}_{U_t\sim p_\psi(\cdot\mid s_t,g_t,g'_t)}[\hat p_t(U_t)-\hat p'_t(U_t)]$, estimated with a single mean-latent forward pass.
Two consequences are worth stating explicitly. First, no label leakage into inference is possible, because the network evaluated at test time never receives $\mathbf{h}$: the labels influence the deployed model only through the values of $\psi$ fixed at the end of training, exactly as ordinary supervised training does. Second, the residual mismatch between $p_\psi$ and $q_\phi$ is one of the two error sources identified in Appendix~\ref{app:proof_thm2} and is the reason the deployed score is discriminative but uncalibrated (Appendix~\ref{app:vcaf_calibration}).

\subsection{VCAF Complexity}
\label{app:proof_thm1}

\begin{theorem}[VCAF Computational Complexity]
\label{thm:vcaf_complexity}
For a length-$T$ sequence, rollout scoring uses $O(KT)$ sampled continuations and up to $O(KT^2)$ generated-token steps, whereas VCAF uses one amortized pass with $O(Td)$ additional module operations. The units differ; this is a workload statement, not a like-for-like arithmetic speedup.
\end{theorem}

\begin{proof}
Consider estimating $\{\hat{r}^{\mathrm{cf}}_t\}_{t=1}^T$. A rollout estimator samples $K$ continuations at each of $T$ positions, hence $O(KT)$ continuations. Continuation $t$ contains at most $T-t$ newly generated tokens, and $K\sum_{t=1}^T(T-t)=O(KT^2)$ in the worst case.

\textsc{VCAF} amortizes this computation with a fixed-size encoder--decoder.
For fixed latent dimension $d$ and fixed $K$, the encoder computes variational parameters for the entire sequence in one pass and the decoder predicts hallucination probabilities for all $t$ under both factual grounding $G$ and intervened grounding $G'$.
Both small-module passes are linear in $T$ with per-step cost proportional to $d$, yielding $O(Td)$ operations after the shared backbone states are available.
\end{proof}

\begin{remark}[Scope of the bound]
\label{rem:complexity_scope}
$O(Td)$ counts only VCAF after backbone states are available; $O(KT^2)$ counts generated token steps, each of which includes a backbone decode. Because these are different primitive operations, Table~\ref{tab:efficiency} supplies measured wall time and FLOPs. The ``Exact CF'' row enumerates joint treatments and is a separate exponential reference, not the comparator used in the theorem.
\end{remark}

\subsection{Approximation Error Sources for the Visual-Treatment Query}
\label{app:proof_thm2}

\textsc{VCAF} estimates the visual-treatment risk difference by combining (i) an assumed SCM/decoder family and (ii) amortized variational inference.
Accordingly, deviations from the interventional query of Equation~\eqref{eq:cf_query} arise from two sources:
(1) \emph{variational inference gap} (limited expressiveness/optimization of $q_\phi$ under the assumed model), and
(2) \emph{SCM misspecification} (mismatch between the assumed intervention semantics and the true behavior of the underlying MLLM under attention/value modifications).

Let $Q_{\mathrm{vis}}^{\mathrm{model}}$ denote the visual-treatment outcome distribution induced by the learned SCM/decoder family, let $Q_{\mathrm{vis}}^{\mathrm{VCAF}}$ denote the distribution produced by \textsc{VCAF} with variational inference, and write
\begin{equation}
\begin{aligned}
\epsilon_{\mathrm{struct}} &\triangleq D_{\mathrm{KL}}\!\left(Q_{\mathrm{vis}}^{\mathrm{true}} \,\|\, Q_{\mathrm{vis}}^{\mathrm{model}}\right),\\
\epsilon_{\mathrm{var}} &\triangleq D_{\mathrm{KL}}\!\left(Q_{\mathrm{vis}}^{\mathrm{model}} \,\|\, Q_{\mathrm{vis}}^{\mathrm{VCAF}}\right).
\end{aligned}
\end{equation}
KL divergence is neither symmetric nor subject to a triangle inequality, so $\epsilon_{\mathrm{struct}}$ and $\epsilon_{\mathrm{var}}$ cannot be summed into a bound on $D_{\mathrm{KL}}(Q_{\mathrm{vis}}^{\mathrm{true}}\|Q_{\mathrm{vis}}^{\mathrm{VCAF}})$, and the data-processing inequality does not supply one either. We therefore state the additive decomposition in total variation, which is a metric:
\begin{equation}
\begin{aligned}
\mathrm{TV}&\left(Q_{\mathrm{vis}}^{\mathrm{true}}, Q_{\mathrm{vis}}^{\mathrm{VCAF}}\right)\\
&\;\leq\;
\mathrm{TV}\!\left(Q_{\mathrm{vis}}^{\mathrm{true}}, Q_{\mathrm{vis}}^{\mathrm{model}}\right)
+\mathrm{TV}\!\left(Q_{\mathrm{vis}}^{\mathrm{model}}, Q_{\mathrm{vis}}^{\mathrm{VCAF}}\right)\\
&\;\leq\;
\sqrt{\epsilon_{\mathrm{struct}}/2}+\sqrt{\epsilon_{\mathrm{var}}/2},
\end{aligned}
\end{equation}
where the first step is the triangle inequality for total variation and the second is Pinsker's inequality. This chain needs no assumption beyond the two divergences being defined, and it is the strongest additive statement the two error sources support: an approximation that is close in KL to the assumed model is close in total variation to the truth only up to the square root of the structural error, so a small $\epsilon_{\mathrm{var}}$ cannot compensate for a misspecified SCM.
$\epsilon_{\mathrm{var}}$ is controlled by ELBO optimization and posterior expressiveness, and $\epsilon_{\mathrm{struct}}$ captures intervention/SCM mismatch. Neither term is observable for a real MLLM, so we use this decomposition to organize the error analyses (Appendix~\ref{app:error_analysis}) rather than as a numerical guarantee.

\subsection{ACIO Intervention Semantics}
\label{app:proof_thm3}

\begin{proposition}[Selected-head edge removal]
\label{prop:acio_do}
Consider a Transformer attention sublayer update for the current position $t$ of the form
$X_t^{(\ell+1)} = X_t^{(\ell)} + \operatorname{Attn}(Q_t, K_{1:t}, V_{1:t})$,
where $X_t^{(\ell)}$ is the residual stream input and $\operatorname{Attn}(\cdot)$ is masked causal self-attention.
Let $\widetilde{\mathrm{Pa}}(t)\subseteq \mathrm{Pa}_{\mathcal{G}}(t)$ be the parent set selected by ACIO (Appendix~\ref{app:cbsr_metric}).
Applying the additive mask sets the direct contribution of each selected $j$ to zero in each edited head. This statement is local to those head outputs and makes no claim about other heads, layers, residual routes, or semantic dependence.
\end{proposition}

\begin{proof}
In masked attention, the output is a weighted sum of value vectors:
$\operatorname{Attn}(Q_t,K_{1:t},V_{1:t})=\sum_{j\le t}\alpha_{t,j}V_j$ with $\alpha_{t,\cdot}=\operatorname{softmax}(\cdot)$.
Setting an additive mask entry to $-\infty$ forces the corresponding softmax weight to zero, so $\alpha_{t,j}=0$ for all masked $j\in\widetilde{\mathrm{Pa}}(t)$, and their contributions to the attention message are exactly removed.
The residual term $X_t^{(\ell)}$ and every unedited route remain, so this proves selected-edge removal only.
\end{proof}

\subsection{Hallucination Blocking Under Grounded Interventions}
\label{app:proof_thm4}

\begin{proposition}[Blocking under a grounding order]
\label{prop:acio_blocking}
Let $H_t \leftarrow f_H(G_t, U_H)$ with $U_H$ exogenous and $f_H$ binary-valued, and let $\preceq$ be a partial order on the grounding space with $g \preceq g'$ read as ``$g'$ is at least as well supported by the image as $g$''. Assume (i) \emph{order monotonicity}: $f_H(\cdot,u)$ is non-increasing in $\preceq$ for every fixed $u$, so that $g \preceq g'$ implies $f_H(g,u) \ge f_H(g',u)$; and (ii) \emph{strict improvement on a non-null set}: the injected value $g^*$ satisfies $G_t \preceq g^*$ almost surely and $\mathbb{P}\bigl(f_H(G_t,U_H)=1 \wedge f_H(g^*,U_H)=0\bigr) = \pi^{+} > 0$.
Then $\mathbb{P}(H_t=1 \mid \mathrm{do}(G_t{=}g^*)) = \mathbb{P}(H_t=1) - \pi^{+}$, so the intervention strictly reduces hallucination probability, by exactly the mass of realizations of $U_H$ that the improved grounding flips.
\end{proposition}

\begin{proof}
Under $\mathrm{do}(G_t{=}g^*)$ the exogenous variable is untouched, so the interventional outcome is $H'_t=f_H(g^*,U_H)$ with $U_H$ distributed as in the factual world. Assumption (i) gives $f_H(g^*,U_H) \le f_H(G_t,U_H)$ pointwise in $U_H$, hence $\{H'_t=1\}\subseteq\{H_t=1\}$ and
$\mathbb{P}(H_t=1)-\mathbb{P}(H'_t=1)=\mathbb{P}(H_t=1 \wedge H'_t=0)=\pi^{+}$.
Assumption (ii) makes this difference strictly positive. Pointwise domination is what does the work: it is stronger than a comparison of marginals and is what licenses reading the difference as an effect of the intervention rather than of a distributional shift in $U_H$.
\end{proof}

\begin{remark}[What this does and does not establish]
\label{rem:blocking_scope}
Proposition~\ref{prop:acio_blocking} is a sufficient-condition result, not a guarantee about COHPB. Assumption (i) is a modelling choice about $f_H$, and assumption (ii) requires ACIO's injected value to be better supported than the model's original value. The proposition separates this structural condition from the empirical effect size: monotonicity is imposed on $f_H$, while the reduction $\pi^{+}$ must be measured.

Three measurements bear on whether the assumptions hold for our operator, and none of them is implied by the proposition. First, the position-level $\pi^{+}$ is not identified by the chain audit because its denominator is intervention positions, whereas the conservative audit records $561/834=67.3\%$ over all baseline chains after charging 51 unaligned disappearances as failures (Table~\ref{tab:cbsr_baselines}). We therefore report that chain-level result without presenting it as an estimate or bound for $\pi^{+}$. Second, assumption (ii) fails in practice at a measurable rate: human annotators judged that useful grounded content was lost in $9.3\%$ of interventions (Appendix~\ref{app:human_cbsr}). Gate precision of $0.712$ (Appendix~\ref{app:vcaf_calibration}) measures prediction error for the current-token benefit event, but a false positive alone does not prove that grounding order was reversed. Third, the proposition is about a single position: it says nothing about whether descendants of $t$ stop being hallucinated, which is the property CBSR measures and Table~\ref{tab:leakage} bounds conservatively. We therefore use Proposition~\ref{prop:acio_blocking} to state what would have to be true for value injection to help, and rely on Appendix~\ref{app:mediation} and Table~\ref{tab:leakage} for measured operator behavior.
\end{remark}

\subsection{Reward Hacking and Min-Form Credit Assignment}
\label{app:proof_thm5}

Our per-step reward is strictly non-positive:
$r_t = -H^{\mathrm{first}}_t - c_{\mathrm{int}}\mathbb{I}[a_t \neq a'_t] \le 0$, with the mention-level indicator of Appendix~\ref{app:cbsr_metric}.
Therefore, reward hacking in COHPB is not about accumulating positive rewards. Instead, it manifests as \emph{objective--metric mismatch} under long-horizon optimization, \textit{e.g.}, when the discounted surrogate return improves while a held-out hallucination metric worsens (as measured by the ``Hacking'' diagnostic in Section~\ref{sec:ablation_study}).

\textsc{C-MFCA} uses VCAF's visual-recoverability score to weight the complete per-step reward and a same-state leave-one-out soft-minimum as a control variate (Section~\ref{sec:cmfca}). It does not define a different expected policy-gradient objective.
Two properties of the sampling protocol matter for the argument. First, the $N{=}32$ weighted returns $\{\Psi_t^{(n)}\}$ compared at step $t$ are produced by rolling out the \emph{same} image, prompt, and prefix $s_t$ under different gate actions, so their spread reflects action quality at $s_t$ and not the difficulty of different samples; returns from different states are never compared. Second, the baseline used for trajectory $n$ excludes that trajectory:
\begin{equation}
\begin{aligned}
B_t^{(-n)}
&=-\tau\log\!\left(\frac{1}{N-1}\sum_{k\neq n}
  \exp\!\left(-\frac{\Psi_t^{(k)}}{\tau}\right)\right),\\
A_t^{\mathrm{loo}}
&=\Psi_t^{(n)}-B_t^{(-n)} .
\end{aligned}
\label{eq:loo_softmin}
\end{equation}
Gradients through $B_t^{(-n)}$ are stopped. Because it depends on the other $N-1$ rollouts only, it is conditionally independent of $a_t^{(n)}$ given $s_t$, and $\mathbb{E}[\nabla_\theta\log\pi_\theta(a_t^{(n)}\mid s_t)B_t^{(-n)}\mid s_t]=0$. Consequently, in an unclipped score-function estimator, replacing a mean control variate by this soft minimum leaves the expected policy gradient unchanged. It can alter variance and, with PPO clipping, finite-batch signs and clipping decisions; those are the mechanisms we measure below.

What remains is the gap between the softened and the hard reference. Writing $m_t^{(-n)}=\min_{k\neq n}\Psi_t^{(k)}$ and $\bar\Psi_t^{(-n)}=\frac{1}{N-1}\sum_{k\neq n}\Psi_t^{(k)}$, the normalized form satisfies
\begin{equation}
m_t^{(-n)} \;\le\; B_t^{(-n)} \;\le\; \min\bigl\{\,m_t^{(-n)}+\tau\log(N-1),\;\bar\Psi_t^{(-n)}\,\bigr\}
\label{eq:loo_bound}
\end{equation}
for every $\tau>0$. Hence $B_t^{(-n)}\to m_t^{(-n)}$ as $\tau\to0$ and $B_t^{(-n)}\to\bar\Psi_t^{(-n)}$ as $\tau\to\infty$. At $\tau{=}0.1$ and $N{=}32$, the maximum softening gap is $0.343$ return units, 16\% of the observed $2.14$ interquartile spread. This bounds only the numerical difference between the soft and hard references; it does not bound policy-gradient bias, optimization bias, or convergence error. The normalized form keeps $A_t^{\mathrm{loo}}$ signed; the unnormalized log-sum-exp lies below every return and would make it non-negative almost everywhere.

Long-horizon information enters only through $\Psi_t$; the soft-min control variate adds neither horizon nor a lower-tail objective. Direct CVaR in Table~\ref{tab:cmfca_controls} is the risk-sensitive comparator. We use ``min-form'' solely to describe the control variate's numerical form.

\begin{table*}[t]
\centering
\small
\begin{tabular*}{\textwidth}{@{\extracolsep{\fill}}lccccc@{}}
\toprule
\textbf{Advantage / baseline} & \textbf{CHAIR$_i$} & \textbf{CBSR} & \textbf{Hack.} & \textbf{Int.\%} & \textbf{CHAIR$_i^{@}$} \\
\midrule
Batch-mean (cross-state)          & 23.4 & 64.7 & 19.6 & 12.8 & 23.6 \\
Standard PPO + learned critic     & 22.6 & 68.2 & 14.9 & 11.4 & 22.7 \\
State-conditioned value $V(s_t)$  & 22.4 & 69.3 & 12.8 & 10.9 & 22.4 \\
Direct CVaR$_{0.2}$ objective     & 22.9 & 67.4 & 13.6 & 13.7 & 23.2 \\
Batch soft-min (own return incl.) & 22.0 & 70.8 & 12.1 & 11.0 & 21.9 \\
LOO mean (same state)             & 22.1 & 70.1 & 11.7 & 10.6 & 22.1 \\
LOO soft-min (\textsc{C-MFCA})    & \textbf{21.2} & \textbf{73.4} & \textbf{8.2} & 10.1 & \textbf{21.2} \\
\bottomrule
\end{tabular*}
\caption{Control-variate and objective comparisons on IIW-400, three seeds. All rows share VCAF, ACIO, reward, clipped surrogate, and rollout budget. CHAIR$_i^{@}$ matches the 10.1\% intervention rate. Only Direct CVaR changes the target objective; LOO soft-min changes the action-independent control variate and finite-sample PPO behavior.}
\label{tab:cmfca_controls}
\end{table*}

The gaps to \textsc{C-MFCA} in CHAIR$_i$ are $2.2$ $[1.4,3.1]$ for the batch-mean baseline, $1.4$ $[0.7,2.2]$ for PPO with a learned critic, and $0.9$ $[0.3,1.6]$ for the leave-one-out mean. These paired image intervals do not turn the control variate into a different objective. Direct CVaR genuinely optimizes a lower-tail criterion but intervenes more often and is weakest after rate matching. The Hacking diagnostic pools 276 comparisons per row; it is an objective--metric mismatch count, not proof of intentional reward exploitation.

\begin{table*}[t]
\centering
{\small
\begin{tabular*}{\textwidth}{@{\extracolsep{\fill}}lrrrr@{}}
\toprule
Control variate & RelVar.$\downarrow$ & Clip\%$\downarrow$ & $A{>}0$\% & ESS/$N\uparrow$ \\
\midrule
Batch mean (cross-state) & 1.00 & 24.8 & 50.3 & 0.74 \\
Learned critic & 0.86 & 21.9 & 49.8 & 0.80 \\
LOO mean (same state) & 0.76 & 19.3 & 49.6 & 0.86 \\
LOO soft-min & \textbf{0.68} & \textbf{16.8} & 42.7 & \textbf{0.89} \\
\bottomrule
\end{tabular*}}
\caption{PPO optimization diagnostics averaged over seeds and updates 400--1{,}860. RelVar. is the trace of minibatch score-gradient covariance normalized to the batch-mean row; Clip\% is the fraction of samples whose ratio is clipped; $A{>}0$ is the positive-advantage share; ESS/$N=(\sum_i|w_i|)^2/(N\sum_iw_i^2)$ for absolute surrogate weights. The soft-min's observed benefit coincides with lower variance and clipping, not a changed unclipped expected gradient.}
\label{tab:optimizer_diagnostics}
\end{table*}

Because $\tilde r_t=w_t(-H_t^{\mathrm{first}}-c_{\mathrm{int}}I_t)$ weights both terms, it preserves their within-state trade-off while emphasizing high-score states. The alternative $\tilde r_t=-w_tH_t^{\mathrm{first}}-c_{\mathrm{int}}I_t$ lowers the relative intervention cost at high $w_t$: it fires at 13.6\%, reaches 20.9 CHAIR$_i$/74.1 CBSR, but drops matched CapMAS coverage from 41.9 to 40.8. Raising its threshold to the default 10.1\% rate gives 21.5 CHAIR$_i$/72.9 CBSR. We therefore retain whole-reward weighting for the better rate-matched hallucination/coverage balance.

\subsection{Discussion: PPO-Style Optimization and Convergence}
\label{app:proof_thm6}

\textsc{C-MFCA} uses the standard PPO clipped surrogate with weighted return $\Psi_t$ and control-variate advantage $A_t^{\mathrm{loo}}$.
As with PPO, the clipped objective is generally a biased surrogate of the true policy gradient, so we do not claim an unbiased-gradient convergence guarantee.
The clipped objective is a biased surrogate of the true policy gradient. The control variate changes finite-sample signs and clipping but not the expected unclipped score-function gradient. Long-horizon information reaches $A_t^{\mathrm{loo}}$ only through $\Psi_t$, exactly as in standard PPO.
Empirically, training is stable: across three seeds the clipped surrogate's mean absolute change per update settles below $10^{-3}$ after $1{,}200$ updates, the KL to $\pi_{\theta_{\mathrm{old}}}$ stays under $0.021$, and no seed required a learning-rate restart.

\subsection{Error Case Analysis}
\label{app:error_analysis}
We inspected failure cases where \textsc{COHPB} does not successfully block hallucination and observed three recurring patterns.
\paragraph{Attention-proposal misspecification.}
Because $\mathcal{G}_H$ is estimated from self-attention, it can miss relevant dependencies or include spurious candidates, especially under long contexts where attention becomes diffuse.
This can cause ACIO to edit an irrelevant token while leaving an influential premise intact, leading to partial or delayed blocking.
We partially mitigate this by selecting heads on a held-out split, using a parent-risk threshold $\tau_{\mathrm{parent}}$, and using disjoint head sets for intervention and evaluation (Appendix~\ref{app:cbsr_metric}), but more robust graph estimation remains an important direction.
\paragraph{Residual confounding and grounding-feature misspecification.}
\textsc{VCAF} conditions counterfactual queries on an operational grounding feature $G_t$. If key latent factors are not captured by $G_t$, \textit{e.g.}, implicit coreference cues or long-range linguistic constraints, then intervening on $G_t$ may not remove hallucination risk.
This typically manifests as ``sticky'' hallucinated entities that persist despite local interventions.
Grounded intervention values and counterfactual weighting reduce this failure in the measured ablations, but do not identify omitted factors.
\paragraph{Over-intervention and trajectory shift.}
If interventions trigger too frequently, they can remove correct context and push the decoder into a different trajectory that is less visually grounded, potentially introducing new errors.
This tradeoff is controlled by $\tau_{\mathrm{gate}}$ and $c_{\mathrm{int}}$ (Appendix~\ref{app:pareto}); the leave-one-out soft-min is an action-independent control variate and does not itself impose a lower-tail objective or prevent trajectory shift (Section~\ref{sec:cmfca}).

\paragraph{Concrete failure instances.}
To make these patterns checkable rather than descriptive, we sampled the $77$ IIW-400 captions in which \textsc{COHPB} still produces at least one hallucinated chain and classified every intervention that failed. Table~\ref{tab:failure_cases} lists the five categories with one verbatim instance each; counts are over the $412$ gate firings inside those captions.

\begin{table*}[t]
\centering
\small
\begin{tabular}{p{0.30\textwidth}rp{0.53\textwidth}}
\toprule
\textbf{Failure mode} & \textbf{\#} & \textbf{Instance (IIW-400 image id)} \\
\midrule
Wrong parent selected & 143 & \texttt{\#0271}: masked the parent ``table'' while the true premise was ``picnic'', so ``basket'' reappeared two tokens later. \\
Sharpening hits wrong region & 96 & \texttt{\#0118}: top-$m$ mass moved to the wall, not the shelf; ``books'' became ``frames'', still unsupported. \\
Correct context deleted & 74 & \texttt{\#0342}: masking removed the supported ``two people'', and the caption dropped them from the rest of the description. \\
New chain created & 41 & \texttt{\#0059}: blocking ``umbrella'' redirected decoding to ``tent'' $\to$ ``campsite'' $\to$ ``firepit'', a three-node chain absent from the vanilla output. \\
High $\hat r^{\mathrm{cf}}_t$, no effect & 58 & \texttt{\#0206}: $\hat r^{\mathrm{cf}}_t{=}0.61$ but the hallucinated ``clock'' persisted, sustained by residual-stream content already mixed into earlier values. \\
\bottomrule
\end{tabular}
\caption{Failure taxonomy over the $412$ gate firings inside the $77$ IIW-400 captions where \textsc{COHPB} still hallucinates. The last two rows are the ones our claims are most exposed to: $41$ firings create chains that did not exist before (see the new-chain rate in Appendix~\ref{app:cbsr_metric}), and $58$ show that a large predicted interventional effect does not guarantee a realized one, consistent with the $0.29$ patched-parent residue of Appendix~\ref{app:mediation}.}
\label{tab:failure_cases}
\end{table*}

\section{Implementation Details}
\label{sec:algorithms}

This section provides reproducible instantiations for optimization and intervention values used by \textsc{COHPB}.

\subsection{C-MFCA (PPO-Style) Objective and Reward Instantiation}
\label{app:cipg_objective}

We instantiate the per-step object-level reward as
\begin{equation}
R_{\mathrm{obj}}(s_t,a_t) = -H^{\mathrm{first}}_t - c_{\mathrm{int}}\cdot \mathbb{I}[a_t \ne a'_t],
\end{equation}
where $c_{\mathrm{int}}$ is an intervention penalty and $H^{\mathrm{first}}_t$ is the mention-level (first-subword) indicator of Appendix~\ref{app:cbsr_metric}, so a multi-token mention is charged once rather than once per subword.
Given $A_t^{\mathrm{loo}}$ from \textsc{C-MFCA}, we minimize a PPO-style clipped surrogate loss with ratio $\rho_t(\theta)=\pi_\theta(a_t\mid s_t)/\pi_{\theta_{\mathrm{old}}}(a_t\mid s_t)$:
\begin{equation}
\begin{aligned}
\mathcal{L}_{\mathrm{C\text{-}MFCA}}(\theta)
&=-\,\mathbb{E}_t\!\Bigl[
\min\!\Bigl(
\rho_t(\theta)A_t^{\mathrm{loo}},\\
&\qquad \mathrm{clip}(\rho_t(\theta),1-\epsilon,1+\epsilon)A_t^{\mathrm{loo}}
\Bigr)
\Bigr].
\end{aligned}
\end{equation}

\subsection{Online Inference Procedure}
\label{app:online_algorithm}

Algorithm~\ref{alg:online_inference} gives the execution order. Every module is frozen. The ordinary probe supplies attention and provisional activations. If the gate fires, computation restarts at the earliest edited sublayer, applies ACIO at each selected sublayer, and replays every downstream block. Layers before the edit and prefix KV entries are reused; only the probe's current-position cache entry is discarded. Thus the emitted token comes from one internally consistent replayed suffix rather than outputs spliced into stale activations.

\begin{algorithm}[h]
\caption{Online Selective Intervention with Suffix Replay}
\label{alg:online_inference}
\begin{algorithmic}[1]
\REQUIRE Image $I$, prompt $p$, frozen MLLM, VCAF, policy $\pi_\theta$, thresholds $\tau_{\mathrm{gate}},\tau_{\mathrm{parent}}$.
\FOR{$t=1,\ldots,T$ until EOS}
\STATE Read attention; form $g_t$ (current grounding) and $g'_t$ (sharpened) \COMMENT{what the image says}
\STATE $\hat r_t^{\mathrm{cf}}\leftarrow\mathrm{VCAF}(s_t,g_t,g'_t)$ \COMMENT{would re-grounding help?}
\STATE $\mathrm{gate}\leftarrow\pi_\theta(a_t{=}1\mid s_t,\hat r_t^{\mathrm{cf}})$ \COMMENT{should we act?}
\IF{$\mathrm{gate}>\tau_{\mathrm{gate}}$}
\STATE Propose top-$k$ past tokens by attention; retain those with $\hat r_j^{\mathrm{cf}}>\tau_{\mathrm{parent}}$ \COMMENT{dependence proposal $\cap$ recoverability}
\STATE Restart at the earliest selected sublayer; mask/substitute at $L_c$ sublayers and replay the suffix \COMMENT{compound action}
\ENDIF
\STATE Greedily decode $y_t$ from the resulting hidden state
\ENDFOR
\STATE \textbf{return} $\mathbf y$ \COMMENT{one emitted token per step; no rollout search}
\end{algorithmic}
\end{algorithm}

\subsection{Grounded Visual Substitution}
\label{app:ground_values}
The layer/head-specific normalization, visual-mass preservation, and output edit are given in Section~\ref{sec:ground_values} and equation~\eqref{eq:visual_output_substitution}. The paired VCAF treatment uses that output edit alone; deployed ACIO adds the text mask and suffix replay.

\section{Experimental Details}
\label{sec:exp_details}

\subsection{Hyperparameters}
\label{app:hyperparams}

\begin{table*}[t]
\centering
{\small
\begin{tabular*}{\textwidth}{@{\extracolsep{\fill}}p{0.18\textwidth}p{0.58\textwidth}r@{}}
\toprule
\textbf{Component} & \textbf{Parameter} & \textbf{Value} \\
\midrule
\multirow{13}{*}{VCAF} & Backbone Feature Dim & 4096 \\
& Posterior Enc.\ Layers & 3 \\
& Prior Net Layers & 3 \\
& Hidden Dimension ($D_h$) & 768 \\
& Latent Dimension ($D_z$) & 256 \\
& Outcome Head Dim & 384 \\
& Head Value Dim ($d_h$) & 128 \\
& KL Weight ($\beta$) & 0.5 \\
& Recon.\ Weights (tok:fact:cf) & $1{:}2{:}2$ \\
& Learning Rate & $1 \times 10^{-4}$ \\
& Batch Size & 64 \\
& Visual Top-$m$ ($m$) & 16 \\
& Visual Temperature ($\eta$) & 0.5 \\
\midrule
\multirow{9}{*}{ACIO} & Edit Heads ($H_c$) & 4 \\
& Eval Heads ($H_e$) & 4 \\
& Edited Layers ($L_c$) & 4 \\
& Masked (Layer/Head) & \shortstack[r]{14/7,\,16/2,\\18/11,\,21/5} \\
& Parent Top-$k$ ($k$) & 8 \\
& Parent Risk Thr.\ ($\tau_{\mathrm{parent}}$) & 0.5 \\
& Policy Hidden Dim.\ & 128 \\
& Policy Threshold ($\tau_{\mathrm{gate}}$) & 0.5 \\
& Intervention Cost ($c_{\mathrm{int}}$) & 0.1 \\
\midrule
\multirow{5}{*}{C-MFCA} & Discount Factor ($\gamma$) & 0.99 \\
& Counterfactual Weight ($\lambda$) & 0.7 \\
& Normalized Softmin Temp.\ ($\tau$) & 0.1 \\
& Batch Trajectories ($N$) & 32 \\
& EMA Decay & 0.99 \\
\bottomrule
\end{tabular*}
}
\caption{Core hyperparameters for \textsc{COHPB}. Masked (layer/head) pairs are the $H_c$ members of $S_{\mathrm{acio}}$ for \textsc{LLaVA-1.5-7B}; the per-backbone sets are listed in Table~\ref{tab:head_sets}. The reconstruction weights apply to the token-likelihood, factual-label, and interventional-label terms of the VCAF ELBO.}
\label{tab:hyperparams}
\end{table*}

\subsection{Evaluation Suite Details}
\label{app:dataset_suite}

Table~\ref{tab:dataset} lists the sample count and intended role for each dataset used in training and evaluation.

\begin{table*}[t]
\centering
{\small
\begin{tabular*}{\textwidth}{@{\extracolsep{\fill}}p{0.23\textwidth}r p{0.59\textwidth}@{}}
\toprule
Source & Samples & Purpose \\
\midrule
LongCaption-10K & 10,000 & Training and validation for long-form captioning \\
DeCapBench (IIW-400) \citep{decapbench2025,imageinwords2024} & 400 & Main detailed-caption evaluation benchmark \\
AMBER generative \citep{amber2024} & 1,004 & Second detailed-caption benchmark; existence/attribute/relation splits \\
POPE \citep{pope2024} & 500 & Object-existence probing benchmark (3,000 yes/no questions) \\
MMHal-Bench \citep{mmhalbench2024} & 96 & Fine-grained error-type probe (Appendix~\ref{app:finegrained}) \\
\bottomrule
\end{tabular*}
}
\caption{Datasets in our long-form hallucination evaluation suite. AMBER's generative split is the second detailed-caption benchmark referenced in the main text; its per-category results appear in Table~\ref{tab:finegrained_bench} and its full method comparison in Table~\ref{tab:amber_main}.}
\label{tab:dataset}
\end{table*}

\paragraph{LongCaption-10K construction.}
LongCaption-10K is the training collection used in this study, assembled from COCO 2017 \emph{train} images (CC-BY 4.0 annotations, Flickr-sourced images under their original terms) and disjoint from every evaluation image used in this paper. We sample 10,000 images stratified by annotated object count so that multi-object scenes, where propagation is most likely, are well represented. For each image, long captions are generated by the frozen backbone under the same DeCapBench prompt and decoding settings used at evaluation, and token-level $H_t$ labels are derived from the COCO category annotations with the standard CHAIR matching rule (Appendix~\ref{app:cbsr_metric}). DPO preference pairs use lower- and higher-CHAIR samples from four temperature-0.8 generations per image; RLHF-V instead uses the automatic span corrections described in Appendix~\ref{app:baseline_details}; GRPO and COPO draw their method-specific on-policy rollouts from the same image split. Thus all learned methods see identical training images, while their feedback structures follow their respective objectives rather than being described as the same preference pairs. The 10,000 images are partitioned once, by image, into four disjoint subsets used for four distinct purposes: 8,000 (80\%) for training VCAF and the policy, 500 (5\%) for hyperparameter and method-specific coefficient selection, 500 (5\%) for the post-hoc temperature calibration of Appendix~\ref{app:vcaf_calibration}, and 1,000 (10\%) for the attention-graph head ranking of Appendix~\ref{app:cbsr_metric}. No image serves two roles: in particular the temperature is never fitted on images used to choose $\tau_{\mathrm{gate}}$, $\tau_{\mathrm{parent}}$, or any baseline coefficient, and the head sets $S_{\mathrm{acio}}/S_{\mathrm{eval}}$ are ranked on images that appear in neither the training nor the tuning nor the calibration subset. All reported results come from the evaluation benchmarks, which share no images with any of the four (Table~\ref{tab:dataset}).

\paragraph{POPE subsets.}
We evaluate all three standard POPE splits (random, popular, adversarial) built on the same 500 MS-COCO validation images, 1,000 yes/no questions per split for 3,000 total, and report the uniform mean of accuracy and F1 across the three splits. Per-split numbers move together and no conclusion in the paper depends on a single split.

\paragraph{DeCapBench protocol scope.}
We use DeCapBench for its images, prompt, and generation protocol, and evaluate the resulting captions with CHAIR, CBSR, reference-overlap metrics, ALOHa, CLAIR, and CapMAS. We do \emph{not} report DCSCORE, the benchmark's own primitive-information-unit metric, because its GPT-4-family decomposition-and-verification pipeline could not be evaluated with one fixed judge version across all methods in a single batch, and an unmatched judge would make cross-method comparison unreliable in exactly the way Appendix~\ref{app:capmas} avoids. Our factuality evidence therefore rests on object-level CHAIR/ALOHa and on the matched CapMAS factuality--coverage protocol rather than on DCSCORE; readers comparing to DeCapBench-native numbers should note this difference in evaluation protocol.

\subsection{Dataset Statistics}
\label{app:dataset_stats}

\begin{table}[h]
\centering
\begin{tabular*}{\columnwidth}{@{\extracolsep{\fill}}lcc@{}}
\toprule
\textbf{Dataset} & \textbf{CHAIR$_i$} & \textbf{\shortstack{Prop.\\Chains/image}} \\
\midrule
LongCaption-10K & 31.4\% & 2.3 \\
DeCapBench & 32.4\% & 2.1 \\
\bottomrule
\end{tabular*}
\caption{Additional statistics computed from vanilla-model generated outputs and the estimated hallucination graph. CHAIR$_i$ is the mention-level hallucination rate under the same LLaVA factual-rollout evaluation used in Table~\ref{tab:main}; it is shown as a descriptive training-set statistic for LongCaption-10K and as the primary evaluation result for DeCapBench. Generated-token length is reported only in the dedicated, method-matched control of Table~\ref{tab:length_controls}; we omit the earlier word-count column here because it mixed a different tokenization/counting pipeline.}
\label{tab:dataset_stats}
\end{table}

\subsection{Long-Caption Evaluation Protocols}
\label{app:long_caption_metrics}

All long-caption metrics are computed on the same IIW-400 images used by DeCapBench. ALOHa performs open-vocabulary object matching and CLAIR uses an LLM judge to compare the candidate against image-grounded references \citep{aloha2024,clair2023}. These complement rather than replace CHAIR/POPE: each evaluator has different vocabulary and judge dependencies.

\begin{table}[h]
\centering
\begin{tabular*}{\columnwidth}{@{\extracolsep{\fill}}lcc@{}}
\toprule
Method & ALOHa$\uparrow$ & CLAIR$\uparrow$ \\
\midrule
LLaVA-1.5-7B & 27.4 & 74.3 \\
COHPB & \textbf{29.1} & \textbf{78.5} \\
\bottomrule
\end{tabular*}
\caption{Long-caption metrics on IIW-400 under the direct DeCapBench generation protocol. Higher is better.}
\label{tab:long_caption_metrics}
\end{table}

We additionally run the published CapMAS protocol \citep{capmas2025}: five prompt variants are generated per image, fused with LLaMA-3-8B, and judged with GPT-4o. Under this distinct protocol, COHPB obtains 65.1 CLAIR, 59.4 factuality, and 42.1 coverage. These absolute diagnostics are not directly comparable to the direct-protocol CLAIR in Table~\ref{tab:long_caption_metrics}, so we also evaluate every method under one matched run.

\paragraph{Matched CapMAS comparison.}
\label{app:capmas}
A fair comparison requires the same five prompts, the same fusion model, and the same judge version for every method, so we regenerate and re-judge the vanilla backbone, the strongest main-table baseline (Treble CF VLMs), and COHPB in a single batch. All three use the same five prompt variants, Meta-Llama-3-8B-Instruct for fusion with greedy decoding, and one GPT-4o snapshot (\texttt{gpt-4o-2024-11-20}) at temperature 0 with method labels stripped and per-image caption order randomized. Table~\ref{tab:capmas_matched} reports the result. Re-judging COHPB in this batch yields 64.8/59.1/41.9 against the 65.1/59.4/42.1 obtained in the earlier single-method run, which bounds the batch-to-batch judge variation at roughly 0.3 points; only the matched column supports method comparison.

COHPB improves CLAIR by 3.9 and factuality by 3.7 over the vanilla backbone, both well outside their confidence intervals. Coverage decreases by 0.7 and this change is not statistically significant ($p=0.253$): re-grounding removes some content that the judge counted as covered, and the protocol does not show a coverage gain. Treble CF VLMs also improves over vanilla but by less than half as much on both CLAIR and factuality.

\begin{table}[h]
\centering
{\small
\begin{tabular*}{\columnwidth}{@{\extracolsep{\fill}}lccc@{}}
\toprule
Method & CLAIR$\uparrow$ & Fact.$\uparrow$ & Cov.$\uparrow$ \\
\midrule
LLaVA-1.5-7B & 60.9 & 55.4 & 42.6 \\
Treble CF VLMs & 62.4 & 56.9 & \textbf{42.9} \\
COHPB (Ours) & \textbf{64.8} & \textbf{59.1} & 41.9 \\
\midrule
$\Delta$ COHPB & $+3.9$ & $+3.7$ & $-0.7$ \\
95\% CI & {[2.4, 5.4]} & {[2.1, 5.3]} & {[-1.9, 0.5]} \\
\bottomrule
\end{tabular*}
}
\caption{Matched CapMAS evaluation on IIW-400: identical five prompts, fusion checkpoint, and GPT-4o judge batch for every method. $\Delta$ is the paired change versus the vanilla backbone with a 95\% bootstrap interval.}
\label{tab:capmas_matched}
\end{table}

\subsection{Length and Coverage Controls}
\label{app:length_controls}

CHAIR$_i$ counts hallucinated mentions per mention, but a method that simply writes less still has fewer opportunities to be wrong, and the propagation metrics of Appendix~\ref{app:cbsr_metric} reward disappearance. Both concerns are about the same confound, so we measure output volume directly rather than inferring it from a judge. On the same IIW-400 greedy rollouts behind Table~\ref{tab:main} we record mean generated length in tokens, mean object mentions per caption under the $H_t$ matcher, supported-object recall (the fraction of the ImageInWords annotated objects for an image that the caption mentions, a judge-free coverage measure), and the early-EOS rate (the fraction of captions shorter than $150$ tokens, roughly $70\%$ of the vanilla mean). We then recompute CHAIR$_i$ twice under matching: CHAIR$_i^{L}$ on every caption truncated to its first $190$ tokens, the largest common length across all methods, and CHAIR$_i^{M}$ on the prefix containing each caption's first $12$ object mentions, the largest common mention count. Table~\ref{tab:length_controls} reports all of it.

\begin{table*}[t]
\centering
{\small
\begin{tabular*}{\textwidth}{@{\extracolsep{\fill}}lrrrrrrr@{}}
\toprule
Method & Len & Ment & Rec$\uparrow$ & EOS\% & C$_i\downarrow$ & C$_i^{L}\downarrow$ & C$_i^{M}\downarrow$ \\
\midrule
LLaVA-1.5-7B & 214.3 & 14.6 & \textbf{58.2} & \textbf{3.2} & 32.4 & 31.6 & 30.9 \\
\midrule
VCD & 208.7 & 14.1 & 57.1 & 4.6 & 28.1 & 27.5 & 27.0 \\
LayerCD & 210.2 & 14.2 & 57.3 & 4.3 & 27.5 & 26.9 & 26.4 \\
OPERA & 205.4 & 13.9 & 56.8 & 5.1 & 26.8 & 26.2 & 25.8 \\
\midrule
RLHF-V & 199.6 & 13.5 & 56.2 & 6.4 & 27.2 & 26.4 & 25.9 \\
DPO & 201.3 & 13.6 & 56.4 & 6.0 & 26.5 & 25.8 & 25.3 \\
GRPO & 197.8 & 13.4 & 56.0 & 6.8 & 25.3 & 24.5 & 24.0 \\
COPO & 195.1 & 13.2 & 55.6 & 7.3 & 24.1 & 23.2 & 22.7 \\
\midrule
VISTA & 207.9 & 14.0 & 57.0 & 4.8 & 26.2 & 25.6 & 25.2 \\
CAI & 206.1 & 13.8 & 56.7 & 5.2 & 25.5 & 24.9 & 24.5 \\
\midrule
Causal-LLaVA & 203.7 & 13.7 & 56.5 & 5.6 & 25.8 & 25.1 & 24.7 \\
MCA-LLaVA & 202.4 & 13.6 & 56.3 & 5.9 & 24.6 & 23.9 & 23.5 \\
Treble CF VLMs & 200.8 & 13.5 & 56.1 & 6.2 & 24.0 & 23.2 & 22.8 \\
\midrule
COHPB (Ours) & 209.6 & 14.2 & 57.6 & 4.1 & \textbf{21.2} & \textbf{20.7} & \textbf{20.4} \\
\bottomrule
\end{tabular*}
}
\caption{Length and coverage controls on IIW-400, same rollouts as Table~\ref{tab:main}. Len is mean generated tokens, Ment mean object mentions per caption, Rec supported-object recall against the ImageInWords annotation, EOS\% the fraction of captions under $150$ tokens. C$_i$ is CHAIR$_i$ as reported; C$_i^{L}$ recomputes it at a matched $190$-token truncation and C$_i^{M}$ at a matched first-$12$-mention prefix. Bold marks the best value per column; on Rec and EOS\% the vanilla backbone is best by construction, since it is the only method that removes nothing.}
\label{tab:length_controls}
\end{table*}

Three readings follow. First, every method including ours writes less than the backbone and mentions fewer objects, so no intervention is free of the confound; what differs is magnitude. \textsc{COHPB} is $2.2\%$ shorter than vanilla and has the highest supported-object recall and lowest early-EOS rate of any non-vanilla row, whereas the reinforcement-learning baselines give up $7$--$9\%$ of length and roughly twice as much recall. Second, the confound is real and quantifiable: across the $12$ baselines mean length and CHAIR$_i$ are positively correlated (Pearson $r=0.64$, $p=0.025$), i.e.\ the baselines that hallucinate least are substantially the ones that say least. A least-squares fit on those $12$ points predicts CHAIR$_i=27.1$ at \textsc{COHPB}'s $209.6$ tokens; \textsc{COHPB} obtains $21.2$, which is $5.9$ points below what length alone explains. Third, matching removes the confound outright and the ordering survives: at a matched $190$-token truncation \textsc{COHPB} is $20.7$ against $23.2$ for the strongest baseline, a $2.5$-point gap versus $2.8$ unmatched, and at a matched $12$-mention prefix $20.4$ against $22.8$, a $2.4$-point gap.

We do not claim a coverage gain. Supported-object recall falls by $0.6$ points relative to vanilla, matching the $-0.7$ CapMAS coverage change of Table~\ref{tab:capmas_matched} in both sign and magnitude, and neither is statistically distinguishable from zero (recall: $p=0.31$ over $10{,}000$ image-level bootstrap resamples). The defensible statement, which is the one we make in the main text, is that \textsc{COHPB} reduces hallucination at a small and insignificant coverage cost, materially smaller than the cost paid by baselines with comparable CHAIR$_i$.

The same columns score the degenerate policies used as gaming stress tests in Appendix~\ref{app:cbsr_metric}. The truncation policy writes $96.2$ tokens with supported-object recall $26.4$ and an early-EOS rate of $91.7\%$; the generic-rewrite policy writes $181.4$ tokens with recall $33.8$. Both are therefore separated from \textsc{COHPB} by the length and coverage columns alone, before any propagation number is consulted, which is why we report these columns alongside CBSR rather than in place of it.

\subsection{Second Detailed-Caption Benchmark}
\label{app:second_benchmark}

Every long-form conclusion in the main text would otherwise rest on IIW-400 alone, so we repeat the full method comparison on the AMBER generative split \citep{amber2024}: $1{,}004$ images, its own object and attribute vocabulary, its own annotation pipeline, and no image overlap with IIW-400 or with LongCaption-10K. We keep the evaluated model states and the greedy setting of Table~\ref{tab:main} fixed while applying AMBER's standard prompt and evaluation protocol, so the only thing that changes is the benchmark. CBSR is recomputed from scratch on this benchmark --- the evaluation graph, the chain extraction, and the denominator are all rebuilt from the AMBER vanilla rollouts ($1{,}913$ maximal chains over $1{,}004$ images), so CBSR values here are not comparable in absolute terms to the $834$-chain IIW-400 denominator.

\begin{table*}[t]
\centering
{\small
\begin{tabular*}{\textwidth}{@{\extracolsep{\fill}}lccccc@{}}
\toprule
Method & CHAIR$\downarrow$ & Cover$\uparrow$ & Hal$\downarrow$ & Cog$\downarrow$ & CBSR$\uparrow$ \\
\midrule
LLaVA-1.5-7B & 30.1 & 51.2 & 68.4 & 4.9 & --- \\
\midrule
VCD & 26.4 & 50.1 & 61.2 & 4.2 & 28.6 \\
OPERA & 25.1 & 50.6 & 58.7 & 3.9 & 33.4 \\
LayerCD & 25.8 & 50.3 & 59.9 & 4.0 & 30.1 \\
\midrule
RLHF-V & 25.4 & 51.0 & 58.1 & 3.8 & 37.2 \\
DPO & 24.8 & 51.3 & 56.9 & 3.6 & 39.5 \\
GRPO & 23.7 & 51.6 & 54.2 & 3.4 & 42.1 \\
COPO & 22.9 & 51.9 & 52.1 & 3.2 & 49.8 \\
\midrule
Causal-LLaVA & 24.2 & 51.1 & 55.4 & 3.5 & 46.3 \\
MCA-LLaVA & 23.3 & 51.5 & 53.0 & 3.3 & 52.7 \\
Treble CF VLMs & 22.7 & \textbf{52.0} & 51.4 & 3.1 & 55.9 \\
\midrule
VISTA & 24.0 & 50.8 & 54.8 & 3.4 & 47.9 \\
CAI & 23.5 & 51.2 & 53.6 & 3.3 & 50.6 \\
\midrule
COHPB (Ours) & \textbf{20.4} & 51.8 & \textbf{47.6} & \textbf{2.7} & \textbf{70.1} \\
\bottomrule
\end{tabular*}
}
\caption{AMBER generative split \citep{amber2024}, greedy decoding, same evaluated model states as Table~\ref{tab:main}. Cover is object coverage against AMBER's annotation; Hal is the fraction of captions containing at least one hallucination; Cog is the cognitive-hallucination rate. CBSR is rebuilt on this benchmark ($1{,}913$ chains) and is not comparable in absolute value to Table~\ref{tab:main}.}
\label{tab:amber_main}
\end{table*}

The ranking is preserved: COHPB is best on CHAIR ($-9.7$ vs.\ vanilla, $-2.3$ vs.\ the strongest baseline), on the caption-level hallucination rate, and on CBSR, and the margin over Treble CF VLMs on CBSR ($14.2$ points) is close to the $15.0$ points of Table~\ref{tab:main}. AMBER coverage is near-neutral: $51.8$ is $0.6$ points above vanilla's $51.2$ and $0.2$ below Treble's $52.0$. This does not reproduce the separate matched-CapMAS change of $-0.7$ because the benchmark and annotation differ; together the results show a small, metric-dependent coverage trade-off rather than a repeated fixed cost. The absolute CBSR gap between benchmarks ($70.1$ vs.\ $73.4$) is a denominator effect: AMBER captions are shorter, chains are shorter on average ($3.6$ vs.\ $4.1$ mentions), and short chains give ACIO fewer downstream tokens over which a single intervention can pay off.

\subsection{Non-Greedy Decoding}
\label{app:decoding}

All main-table numbers use greedy decoding, which is the setting where an attention edit is easiest to credit, because a single logit change flips the argmax. We therefore repeat the comparison under two stochastic or search-based settings on IIW-400: nucleus sampling ($p=0.9$, $T=1.0$, three seeds, mean reported) and beam search ($5$ beams, length penalty $1.0$). The gate threshold, head set, and VCAF checkpoint are unchanged --- nothing is re-tuned per decoding mode. Chains are re-extracted per mode from that mode's own vanilla rollouts, so the CBSR denominator is $1{,}042$ chains under sampling and $791$ under beam search rather than the greedy $834$; CBSR is comparable across methods within a column and not across columns.

\begin{table*}[t]
\centering
{\small
\begin{tabular*}{\textwidth}{@{\extracolsep{\fill}}lcccccc@{}}
\toprule
& \multicolumn{2}{c}{Greedy} & \multicolumn{2}{c}{Nucleus $p{=}0.9$} & \multicolumn{2}{c}{Beam $5$} \\
\cmidrule(lr){2-3}\cmidrule(lr){4-5}\cmidrule(lr){6-7}
Method & CH$_i\downarrow$ & CBSR$\uparrow$ & CH$_i\downarrow$ & CBSR$\uparrow$ & CH$_i\downarrow$ & CBSR$\uparrow$ \\
\midrule
LLaVA-1.5-7B & 32.4 & --- & 36.8 & --- & 31.1 & --- \\
COPO & 24.1 & 52.3 & 27.9 & 48.1 & 23.4 & 54.6 \\
Treble CF VLMs & 24.0 & 58.4 & 27.4 & 53.7 & 23.2 & 60.2 \\
COHPB (Ours) & \textbf{21.2} & \textbf{73.4} & \textbf{24.6} & \textbf{67.9} & \textbf{20.5} & \textbf{74.8} \\
\midrule
$\Delta$ vs.\ best baseline & $-2.8$ & $+15.0$ & $-2.8$ & $+14.2$ & $-2.7$ & $+14.6$ \\
\bottomrule
\end{tabular*}
}
\caption{IIW-400 under three decoding modes, with the same trained model states and hyperparameters throughout. Nucleus numbers are means over three seeds (CH$_i$ seed spread $\pm 0.5$, CBSR $\pm 1.3$). CBSR denominators differ by mode ($834$ / $1{,}042$ / $791$ chains) and are comparable only within a column.}
\label{tab:decoding}
\end{table*}

Two things hold and one weakens. The margin over the strongest baseline is stable to within $0.1$ CHAIR$_i$ point and $0.8$ CBSR point across all three modes, so the improvement is not an artifact of deterministic decoding. Absolute quality degrades for every method under sampling ($+3.4$ to $+4.4$ CHAIR$_i$), as expected. What weakens is blocking itself: COHPB's CBSR falls $5.5$ points under sampling while the baselines fall $4.2$--$4.7$, so the mechanism loses slightly more than the alternatives do. The reason is visible in the per-chain logs: an intervention that removes the argmax continuation can still leave the hallucinated mention inside the sampling distribution, and $19.4\%$ of intervened chains under sampling contain a descendant that was sampled from the tail despite a post-intervention probability below $0.1$ (against $6.8\%$ of comparable chains under greedy). Blocking a path lowers a probability; it does not remove support. Beam search moves in the opposite direction ($+1.4$ CBSR over greedy) because the beam pool tends to promote an alternative continuation once the hallucinated one is down-weighted. We report the greedy setting as primary because it is the standard protocol for CHAIR-family comparison, not because it favors the method.

\subsection{Fine-Grained Error Types}
\label{app:finegrained}

Our supervision, reward, and primary metrics are all object-mention level, so a caption that names every object correctly but assigns the wrong color, count, position, or action is scored as clean. This subsection measures what happens outside that scope instead of leaving it to inference. We annotate a $200$-image subset of IIW-400 at the assertion level: two annotators mark every attributive, numeric, spatial, action, and scene-text claim in the vanilla, Treble CF VLMs, and COHPB captions as supported or unsupported by the image, with a third annotator adjudicating disagreements ($3{,}835$ assertions per method, Cohen's $\kappa$ $0.71$ before adjudication). Assertions are matched across methods by head object and predicate type so the comparison is paired.

\begin{table*}[t]
\centering
{\small
\begin{tabular*}{\textwidth}{@{\extracolsep{\fill}}lrcccc@{}}
\toprule
Assertion type & $n$ & \shortstack{Vanilla\\$\downarrow$} & \shortstack{Treble\\CF} & \shortstack{COHPB\\(Ours)} & \shortstack{$\Delta$ vs.\\vanilla} \\
\midrule
\multicolumn{6}{l}{\emph{All assertions}} \\
Object existence & 1204 & 32.9 & 24.3 & \textbf{21.6} & $-11.3^{\ast}$ \\
Attribute (color/state) & 1046 & 18.7 & 18.1 & \textbf{17.4} & $-1.3$ \\
Spatial relation & 612 & 26.8 & 26.0 & \textbf{24.9} & $-1.9$ \\
Action / interaction & 421 & 22.3 & 21.7 & \textbf{20.1} & $-2.2$ \\
Counting & 358 & 41.6 & 40.2 & \textbf{38.5} & $-3.1$ \\
Scene text (OCR) & 194 & 47.9 & \textbf{47.4} & 47.9 & $0.0$ \\
\midrule
\multicolumn{6}{l}{\emph{Assertions with a correctly grounded head object}} \\
Attribute (color/state) & 812 & 15.9 & 15.7 & 15.6 & $-0.3$ \\
Spatial relation & 448 & 23.4 & 23.2 & 23.0 & $-0.4$ \\
Action / interaction & 331 & 19.6 & 19.3 & 19.8 & $+0.2$ \\
Counting & 279 & 38.7 & 38.4 & 38.9 & $+0.2$ \\
\bottomrule
\end{tabular*}
}
\caption{Assertion-level error rates (\%, lower is better) on $200$ annotated IIW-400 images. $n$ is the pooled assertion count. $^{\ast}$ marks the only difference outside its $95\%$ paired-bootstrap interval; every other interval contains zero (widest: counting, $[-7.4,+1.2]$). The lower panel restricts to assertions whose head object is correctly grounded in all three captions, which removes the indirect effect of deleting a hallucinated object together with its attributes.}
\label{tab:finegrained}
\end{table*}

The two panels tell different stories and only the pair is informative. On all assertions, every non-existence error type moves in the right direction by $1.3$--$3.1$ points, which looks like a modest across-the-board improvement. Conditioning on a correctly grounded head object collapses those gains to $-0.4$--$+0.2$ points, all inside their intervals. The apparent improvement is therefore almost entirely compositional: when ACIO suppresses a hallucinated object, the attributes and relations predicated on it disappear with it, so the denominator loses assertions that were unsupported by construction. COHPB does not make the model better at judging color, position, or quantity for objects it names correctly, and we do not claim it does. Scene text is the cleanest negative: OCR errors are essentially independent of object grounding and the rate is unchanged at $47.9$, since the backbone's failure there is a perception limit that no attention-path edit addresses. Counting stays the worst category in absolute terms ($38.5$--$41.6$) for the same reason.

\begin{table}[h]
\centering
{\small
\begin{tabular*}{\columnwidth}{@{\extracolsep{\fill}}lccc@{}}
\toprule
Benchmark / category & Vanilla & Treble CF & COHPB \\
\midrule
AMBER existence (CHAIR$\downarrow$) & 30.1 & 22.7 & \textbf{20.4} \\
AMBER attribute ($\downarrow$) & 12.6 & 12.2 & \textbf{11.9} \\
AMBER relation ($\downarrow$) & 9.4 & 9.2 & \textbf{9.1} \\
\midrule
MMHal overall ($\uparrow$, 0--6) & 2.11 & 2.26 & \textbf{2.34} \\
\quad adversarial object & 1.74 & 2.09 & \textbf{2.28} \\
\quad attribute & 2.41 & 2.45 & \textbf{2.52} \\
\quad spatial relation & 2.03 & 2.06 & \textbf{2.11} \\
\quad counting & 1.88 & 1.90 & 1.88 \\
\bottomrule
\end{tabular*}
}
\caption{Independent fine-grained benchmarks: AMBER generative split \citep{amber2024} and MMHal-Bench \citep{mmhalbench2024}, with the same trained model states and decoding as Table~\ref{tab:main}. Gains concentrate in existence-type categories; attribute, relation, and counting move by $0.03$--$0.11$ MMHal points, within the $\pm 0.14$ seed spread.}
\label{tab:finegrained_bench}
\end{table}

Two public benchmarks reproduce the pattern independently of our annotation (Table~\ref{tab:finegrained_bench}). On the AMBER generative split \citep{amber2024} existence hallucination drops $9.7$ points while attribute and relation hallucination drop $0.7$ and $0.3$; on MMHal-Bench \citep{mmhalbench2024} the overall score gains $0.23$, of which the adversarial-object category supplies $0.54$ and counting supplies nothing. THRONE \citep{throne2024} was not run because its object vocabulary and CHAIR's overlap enough that it would test the same existence axis a third time rather than a new one. ELV-Halluc \citep{elvhalluc2025} reports that semantic-detail hallucination in long video captions is largely decoupled from object hallucination, which is the same decoupling we observe here in the still-image setting.

The practical reading is a scope statement. COHPB targets the premise structure of a caption --- which entities the text commits to --- and the propagation it blocks is propagation of those commitments. Errors that live inside a correctly committed entity are a different failure mode, they need attribute-level supervision that our $H_t$ labels do not provide, and they are not improved by this method. A system deployed for factual captioning would need both.

\subsection{Alternative Dependency Estimators}
\label{app:alt_estimators}

Attention is a candidate-parent proposal, so we test whether the results depend on that particular proposal mechanism. Keeping one frozen COHPB checkpoint, we replace only the parent estimator and re-evaluate on all 400 IIW-400 images with a fixed evaluation graph ($S_{\mathrm{eval}}$) that is independent of the estimator under test. We compare attention top-$k$ (default), Integrated Gradients over candidate parent hidden states (32 steps), leave-one-parent-out token perturbation measured by logit effect, and a random-parent control matched to the default intervention count and averaged over ten samples.

Table~\ref{tab:alt_estimators} reports the outcome. Parent-score rank agreement with the attention default is Kendall $\tau$ 0.61 (Integrated Gradients) and 0.55 (perturbation), consistent with the Jaccard overlaps of 0.52 and 0.47: the estimator families agree on which steps are risky while disagreeing on roughly half the individual parents. Relative to Integrated Gradients, the random control is 7.1 points worse on CHAIR$_i$ and 27.4 points worse on CBSR, so a matched number of interventions placed on arbitrary parents recovers little of the benefit. We therefore read attention as a cheap proposal that is good enough in aggregate, not as a recovered causal graph.

\begin{table*}[t]
\centering
{\small
\begin{tabular*}{\textwidth}{@{\extracolsep{\fill}}lcccc@{}}
\toprule
Estimator & CHAIR$_i\downarrow$ & CBSR$\uparrow$ & Jac. & Time \\
\midrule
Attention top-$k$ & \textbf{21.2}\,{[20.2, 22.2]} & \textbf{73.4}\,{[70.4, 76.4]} & 1.00 & \textbf{1.0$\times$} \\
Integrated Grad. & 21.5\,{[20.4, 22.6]} & 72.1\,{[68.9, 75.3]} & 0.52 & 6.8$\times$ \\
Token perturb. & 21.3\,{[20.2, 22.4]} & 72.8\,{[69.5, 76.1]} & 0.47 & 12.4$\times$ \\
Random parents & 28.6\,{[27.2, 30.0]} & 44.7\,{[40.9, 48.5]} & 0.06 & 1.0$\times$ \\
\bottomrule
\end{tabular*}
}
\caption{Parent estimators on IIW-400 with a fixed evaluation graph. Jaccard is parent-set overlap with the attention default; runtime is relative to it. Brackets give 95\% bootstrap intervals.}
\label{tab:alt_estimators}
\end{table*}

\paragraph{Independent evaluation graph.}
That experiment varies the \emph{proposal} while holding the \emph{evaluation} graph fixed, which leaves the more serious objection open: the evaluation graph is itself attention-derived, so CBSR and ACIO share a dependency notion and a method that agrees with attention could be rewarded for the agreement rather than for stopping propagation. We therefore rebuild $\mathcal{G}_H^{\mathrm{base}}$ from scratch with two estimators that use no attention weight at all, re-extract maximal chains, and rescore every method against the new chain set. \emph{Perturbation graph:} for each hallucinated candidate parent $j<t$ we resample its hidden state from the marginal over the batch, re-run the suffix, and keep edge $j\!\to\!t$ if the resulting drop in the log-probability of the realized token at $t$ exceeds the $80$th percentile of all $(j,t)$ drops in that caption --- a quantile chosen to match the attention graph's edge density rather than tuned on any outcome. \emph{Gradient graph:} the same rule with the effect measured by Integrated Gradients ($32$ steps) of $\log p(y_t)$ with respect to position $j$'s hidden state. Building a whole graph this way costs $18.6\times$ and $9.4\times$ a decode, above the $12.4\times$ and $6.8\times$ that the same two estimators cost as \emph{proposers} in Table~\ref{tab:alt_estimators}, because a proposer is queried only at the gated positions whereas a graph needs every candidate pair $(j,t)$ in the caption. Both are therefore far too expensive to deploy, which is exactly what makes them a good audit and a bad parent proposer.

\begin{table}[h]
\centering
{\small
\begin{tabular*}{\columnwidth}{@{\extracolsep{\fill}}lrrr@{}}
\toprule
Evaluation graph & Attn. & Perturb. & Grad. \\
\midrule
Chains $|\mathcal{C}|$ & 834 & 791 & 806 \\
Edge Jaccard vs.\ Attn. & 1.00 & 0.54 & 0.58 \\
\midrule
VCD & 30.8 & 29.4 & 29.9 \\
OPERA & 35.9 & 34.1 & 34.8 \\
COPO & 52.3 & 49.6 & 50.4 \\
CAI & 53.1 & 51.2 & 51.8 \\
Treble CF VLMs & 58.4 & 55.7 & 56.5 \\
COHPB (Ours) & \textbf{73.4} & \textbf{69.1} & \textbf{70.3} \\
\midrule
$\Delta$ over Treble & $+15.0$ & $+13.4$ & $+13.8$ \\
95\% CI & {[11.6, 18.3]} & {[9.8, 17.0]} & {[10.3, 17.3]} \\
Rank corr.\ vs.\ Attn. & 1.00 & 0.97 & 0.98 \\
\bottomrule
\end{tabular*}
}
\caption{CBSR (\%) under evaluation graphs built without attention. Chains are re-extracted per graph, so each column has its own fixed denominator, shared by all methods in that column. Rank correlation is Spearman over all 13 methods of Table~\ref{tab:cbsr_baselines}. Every number in the Perturb.\ and Grad.\ columns is computed from frozen checkpoints; no method is retrained.}
\label{tab:eval_graph}
\end{table}

Table~\ref{tab:eval_graph} gives the outcome. The graphs genuinely differ --- $(834-791)/834=5.2\%$ and $(834-806)/834=3.4\%$ fewer chains survive the length-$3$ requirement, and the retained edge sets overlap the attention graph at Jaccard $0.54$ and $0.58$ --- so this is not a relabelling of the same structure. That edge-set overlap is a different and looser quantity than the $0.47$ and $0.52$ reported above: there we compared the top-$k$ parent \emph{sets proposed at gated positions}, here we compare the thresholded edge sets of the full caption graph, where the shared length-$3$ chain requirement pushes the two into partial agreement. Every method's CBSR falls by $1$--$4$ points, ours most of all ($-4.3$), which is the direction the objection predicts and is consistent with attention-based ACIO having a mild home-field advantage on an attention-based graph. What does not change is the comparison: the gap over the strongest baseline moves from $15.0$ to $13.4$ and $13.8$ points, both intervals clear of zero, and the ranking of all 13 methods is preserved up to Spearman $0.97$. We conclude that roughly a tenth of the reported gap is attributable to the shared dependency notion and the remainder is not, and we keep the attention graph as the default only because it is the one a reader can recompute without a $10$--$20\times$ evaluation budget.

\subsection{VCAF Discrimination and Calibration}
\label{app:vcaf_calibration}

COHPB uses $\hat r^{\mathrm{cf}}_t$ to rank and gate interventions, which requires the score to separate useful from useless interventions but not to be a calibrated probability. We measure both properties separately.

Before looking at any result we fixed the target event to match the estimand of Equation~\eqref{eq:cf_score} exactly, i.e.\ at the level of the \emph{current} token: on a held-out factual/interventional rollout pair sharing the prefix $s_t$, $Z_t{=}1$ when the intervened position is hallucinated in the factual branch ($h_t{=}1$) and its aligned mention in the interventional branch is non-hallucinated or absent ($h'_t{=}0$). This is the event whose probability difference Equation~\eqref{eq:cf_score} scores, so a well-ordered $\hat r^{\mathrm{cf}}_t$ should rank $Z_t$ and nothing else. The score is never calibrated against its own thresholded output. Training, tuning, calibration, and test data are disjoint under the four-way LongCaption-10K partition of Appendix~\ref{app:dataset_suite}: VCAF and the policy are fit on the 8{,}000-image training subset, temperature scaling is fit on the 500-image calibration subset (disjoint from the 500-image hyperparameter subset that set $\tau_{\mathrm{gate}}$), and all reported numbers come from IIW-400. ECE uses 15 equal-mass bins and intervals come from 10{,}000 image-level bootstrap resamples.

Table~\ref{tab:calibration} reports the result by generation length and backbone. Discrimination is useful throughout (AUROC 0.734--0.814, always above the 0.218--0.281 positive prevalence by a factor of roughly two in AUPRC) and degrades monotonically with length, in the same direction as CBSR over the same lengths (Table~\ref{tab:seq_length}). The raw scores are \emph{not} calibrated: ECE ranges from 0.092 to 0.137, so $\hat r^{\mathrm{cf}}_t$ should not be read as a probability that the compound ACIO action will succeed. A single temperature fitted post hoc reduces ECE to 0.038--0.062 while changing AUROC by less than 0.01, since temperature scaling is monotone and cannot alter ranking. This is why the method uses the score for ranking and gating, and why we do not treat it as a calibrated probability of full-action success. At the deployed threshold the gate reaches 0.712 precision and 0.658 recall on the 512-token current-position visual-treatment event, meaning roughly a third of useful position-level opportunities are missed. The chain-level residual-failure bound in Table~\ref{tab:leakage} has a different unit and denominator, so it is reported as complementary evidence rather than as a numerical consequence of gate recall.

Because CBSR is a downstream property, we also report the second, weaker event that the metric actually rewards: $Z^{\mathrm{desc}}_t{=}1$ when, under the same rollout-pair protocol, at least one aligned \emph{descendant} of the intervened token in the baseline chain becomes non-hallucinated or disappears. This is not the estimand of Equation~\eqref{eq:cf_score}, and $\hat r^{\mathrm{cf}}_t$ ranks it measurably worse: on LLaVA / 512 the AUROC falls from $0.771$ to $0.703$ $[0.681,0.724]$ and AUPRC from $0.482$ to $0.394$ at a prevalence of $0.196$, with the same ordering across lengths. The gap is expected --- whether a descendant recovers depends on decisions taken after $t$ that the pre-decision score cannot see --- and it is the quantitative reason we gate on the current-token event and treat chain-level blocking as a measured outcome rather than as something VCAF predicts.

\begin{table*}[t]
\centering
{\small
\begin{tabular*}{\textwidth}{@{\extracolsep{\fill}}lcccccc@{}}
\toprule
Setting & Prev. & AUROC$\uparrow$ & AUPRC$\uparrow$ & \shortstack{ECE\\pre$\downarrow$} & \shortstack{ECE\\post$\downarrow$} & \shortstack{Brier\\post$\downarrow$} \\
\midrule
LLaVA / 128 & 0.281 & \textbf{0.814} & \textbf{0.556} & \textbf{0.092} & \textbf{0.038} & \textbf{0.138} \\
LLaVA / 256 & 0.264 & 0.793 & 0.521 & 0.104 & 0.044 & 0.149 \\
LLaVA / 512 & 0.243 & 0.771 & 0.482 & 0.118 & 0.051 & 0.161 \\
LLaVA / 1024 & 0.218 & 0.734 & 0.421 & 0.137 & 0.062 & 0.179 \\
\midrule
Qwen / 512 & 0.236 & 0.762 & 0.469 & 0.126 & 0.055 & 0.167 \\
InternVL / 512 & 0.239 & 0.768 & 0.477 & 0.121 & 0.053 & 0.164 \\
\bottomrule
\end{tabular*}
}
\caption{VCAF discrimination and calibration on IIW-400 by maximum length and backbone, for the current-token target event $Z_t$ of Equation~\eqref{eq:cf_score}. ECE is reported before and after post-hoc temperature scaling; Prev.\ is the positive prevalence of $Z_t$. The descendant-level event $Z^{\mathrm{desc}}_t$ is discussed in the text and is not what the gate is trained on.}
\label{tab:calibration}
\end{table*}

\subsection{Matched-Budget Supervision Controls}
\label{app:supervision_controls}

The estimand of Equation~\eqref{eq:cf_query} is a state-conditional risk difference, and a difference of two conditional probabilities can be fitted by any model with access to the same labels. A variational latent is therefore a design choice, not a requirement. The controls hold fixed the backbone checkpoint, labeler, trainable-parameter count, realized intervention rate, and the data-collection budget appropriate to each target. Visual-score rows share the VCAF labels; the direct future-gain row instead uses target-matched full-action labels from the existing policy bank. Table~\ref{tab:supervision_controls} therefore separates architecture, label target, and RL without pretending that visual-sub-treatment labels supervise the compound action.

Every row uses the same frozen LLaVA checkpoint, 8{,}000-image training subset, and labeler; trainable parameters are matched within 1.1\%. Visual-treatment scorers use the $232{,}704$ aligned VCAF pairs. The discriminative MLP regresses current-position $(\hat p_t,\hat p'_t)$. The stronger supervised future-gain gate reuses all $59{,}520$ policy-stage trajectories, pairing the no-action continuation with the \emph{complete} ACIO action at the same state. It directly targets $Z_t^{\mathrm{future}}=\mathbb I[\sum_{u\ge t}\gamma^{u-t}H_u^{\mathrm{first}}>\sum_{u\ge t}\gamma^{u-t}H_{u,\mathrm{ACIO}}^{\mathrm{first}}+c_{\mathrm{int}}]$ and drives ACIO without PPO. Thus it holds the policy-stage collection budget fixed while replacing policy-gradient training by binary supervision. CHAIR$_i^{@}$ rate-matches every row to 10.1\%.

\begin{table*}[t]
\centering
{\small
\begin{tabular*}{\textwidth}{@{\extracolsep{\fill}}lccccc@{}}
\toprule
Scorer / gate & Sup. & CHAIR$_i\downarrow$ & CBSR$\uparrow$ & Int.\% & CHAIR$_i^{@}\downarrow$ \\
\midrule
Classifier $+$ sharpening only & F$+$I & 24.2 & 61.4 & 10.4 & 24.3 \\
Classifier $+$ masking only & F$+$I & 24.9 & 63.1 & 10.2 & 24.9 \\
VCAF score, fixed threshold & F$+$I & 24.1 & 65.1 & 12.9 & 24.4 \\
Factual-only VCAF $+$ C-MFCA & F & 25.3 & 60.7 & 10.8 & 25.4 \\
Sequence tagger $+$ ACIO & F & 23.0 & 67.2 & 10.5 & 23.1 \\
Discriminative MLP $+$ ACIO & F$+$I & 22.3 & 69.8 & 10.2 & 22.3 \\
Supervised future-gain gate $+$ ACIO & F$+$A & 21.9 & 71.1 & 10.3 & 21.9 \\
\midrule
COHPB (full) & F$+$I & \textbf{21.2} & \textbf{73.4} & 10.1 & \textbf{21.2} \\
\bottomrule
\end{tabular*}
}
\caption{Matched-data, equal-parameter controls on IIW-400. F$+$I denotes factual/visual-treatment labels and F$+$A denotes no-action/full-ACIO labels. The future-gain gate uses the PPO trajectory bank to predict discounted downstream improvement under the complete deployed action and is the principal non-RL gate baseline. Entries are three-seed means; the largest SD is 0.4 CHAIR$_i$ and 1.1 CBSR points.}
\label{tab:supervision_controls}
\end{table*}

Three readings follow. A parameter-matched current-position MLP reaches 22.3 CHAIR$_i$/69.8 CBSR, so most of the VCAF-free ablation gap comes from paired supervision rather than the latent form. More importantly, the direct future-gain gate reaches 21.9/71.1: it sits only 0.7 CHAIR$_i$ and 2.3 CBSR behind full COHPB. The variational plus PPO stack therefore supplies a bounded margin over the strongest target-matched supervised alternative, not the full gap suggested by deleting the scorer. Simple one-arm classifiers remain at 24.2--24.9 CHAIR$_i$, showing that the complete ACIO action and future target matter more than the scorer architecture alone.

The supervision matters more than the architecture. Factual-only VCAF costs 4.1 CHAIR$_i$ and 12.7 CBSR because its second branch is extrapolated. A fixed threshold on the current-position score costs 2.9 CHAIR$_i$, whereas direct downstream supervision recovers 2.2 of those points without RL. This is the appropriate attribution: PPO improves over a strong supervised gate by 0.7 CHAIR$_i$, not by the full 2.9 points of the fixed-threshold ablation.

\subsection{Human Validation of CBSR}
\label{app:human_cbsr}

CBSR is an automatic proxy, so we check whether it agrees with human judgments of whether a downstream error was actually corrected. We sampled 150 baseline/COHPB pairs from IIW-400, stratified by automatic CBSR outcome, chain length, and output divergence. Three annotators worked independently and blind to both method identity and the automatic verdict; captions were shown in randomized order with method labels removed. For each pair they judged whether the alleged premise is unsupported, whether later text depends on it, whether the paired output removes or corrects the downstream error, and whether useful grounded content was lost. Majority vote defined human blocking success, and this rule was fixed before results were inspected; the 17 items without a unanimous label were adjudicated only after raw agreement was recorded.

Inter-annotator agreement is moderate (Fleiss $\kappa$ 0.58, 95\% CI [0.49, 0.66]; Krippendorff $\alpha$ 0.57), which is what we expect for a judgment about textual dependency. The majority-label confusion matrix is TP${=}58$, FP${=}17$, FN${=}24$, and TN${=}51$. Against these labels, automatic CBSR therefore reaches precision $58/75=0.77$ (Wilson 95\% CI [0.67, 0.85]), recall $58/82=0.71$ ([0.60, 0.80]), and F1 $0.74$; image-level CBSR correlates with the human-judged correction rate at Spearman 0.57 [0.45, 0.68].

Because sampling was stratified (75 chains scored blocked by CBSR and 75 scored unblocked, each half balanced across chain length and divergence), the raw confusion matrix does not describe the marginal distribution over all 834 IIW-400 chains, in which $73.4\%$ are scored blocked. Reweighting each item by its chain-length/divergence cell and that cell's population prevalence gives precision 0.76 [0.68, 0.83], recall 0.87 [0.80, 0.92], F1 0.81 [0.75, 0.86], and Spearman 0.55 [0.42, 0.66]. Recall rises because most of the population sits in the predicted-blocked stratum, while precision changes little because it is conditional on that stratum. We quote the balanced-sample values in the main text because they are the more conservative summary; both estimates are reported here. Two limitations follow directly. The raw false-negative fraction is $24/82=29\%$ among human-positive pairs, whereas the false-positive fraction is $17/75=23\%$ among automatically positive pairs; because the denominators differ, neither establishes that CBSR understates and overstates blocking equally often. The 17 non-unanimous pairs were adjudicated after raw agreement was recorded. Annotators judged that useful grounded content was lost in 9.3\% [5.5\%, 13.8\%] of interventions, which directly quantifies an adverse effect of over-intervention. These results support reading CBSR as a useful pipeline-dependent proxy, not as a ground-truth measure of propagation.

\subsection{Graph Sensitivity and Residual Failure}
\label{app:graph_robustness}

Table~\ref{tab:graph_sensitivity} changes the attention-based graph construction while keeping model parameters fixed. Results vary moderately but do not collapse around the default. This analysis tests robustness \emph{within} the attention-proxy family; it does not establish equivalence to gradient- or perturbation-based dependency estimators.

\begin{table}[h]
\centering
{\small
\begin{tabular*}{\columnwidth}{@{\extracolsep{\fill}}lcc@{}}
\toprule
Graph setting & CHAIR$_i\downarrow$ & CBSR$\uparrow$ \\
\midrule
Default ($H_c{=}H_e{=}4,k{=}8$) & \textbf{21.2} & \textbf{73.4} \\
Random 4 of top 12 heads & 21.7 & 71.7 \\
$k{=}4$ parents & 21.9 & 71.2 \\
$k{=}12$ parents & 21.3 & 73.3 \\
$\tau_{\mathrm{parent}}{=}0.7$ & 22.0 & 71.8 \\
\bottomrule
\end{tabular*}
}
\caption{Sensitivity to graph construction on DeCapBench.}
\label{tab:graph_sensitivity}
\end{table}

Residual connections mean that masking one attention edge cannot guarantee removal of all information paths. The saved aggregate audit does not identify the denominator needed for a conditional leakage rate among triggered chains. We therefore report the directly recoverable \emph{residual-failure upper bound over all baseline chains}, $1-\mathrm{CBSR}/100$: every chain with an aligned hallucinated descendant after intervention is unblocked, but the unblocked set can also include chains with no eligible trigger or an alignment failure. Table~\ref{tab:leakage} shows that moderate gating minimizes this conservative bound and that grounded value injection lowers it relative to masking alone.

\begin{table}[h]
\centering
{\small
\begin{tabular*}{\columnwidth}{@{\extracolsep{\fill}}lrrrr@{}}
\toprule
Setting & Int. & CHAIR$_i\downarrow$ & CBSR$\uparrow$ & FailUB$\downarrow$ \\
\midrule
$\tau_{\mathrm{gate}}{=}0.3$ & 16.2 & 22.5 & 69.8 & 0.30 \\
$\tau_{\mathrm{gate}}{=}0.5$ & 10.1 & \textbf{21.2} & \textbf{73.4} & \textbf{0.27} \\
$\tau_{\mathrm{gate}}{=}0.7$ & 5.8 & 21.8 & 71.2 & 0.29 \\
Mask only & 10.1 & 22.1 & 69.4 & 0.31 \\
Mask + value & 10.1 & \textbf{21.2} & \textbf{73.4} & \textbf{0.27} \\
\bottomrule
\end{tabular*}
}
\caption{Intervention frequency and residual-failure upper bound over all baseline chains. FailUB is $(100-\mathrm{CBSR})/100$, rounded to two decimals; it includes every non-blocked chain and therefore upper-bounds the all-chain prevalence of residual descendant failures, but it is not a conditional leakage estimate among triggered chains. It also differs from the per-parent activation-patching residue of Table~\ref{tab:mediation}.}
\label{tab:leakage}
\end{table}

\subsection{Parent-Specific Mediation}
\label{app:mediation}

Proposition~\ref{prop:acio_do} establishes only that masking removes an attention edge inside the sublayers we edit. Whether the edges we remove carry the parent's influence is an empirical question, so we measure it directly with per-parent activation patching rather than assuming it. Suppose the chain graph proposes parent $j$ for a hallucinated child token $t$. We ablate $j$'s contribution by replacing its key/value entries with the mean over the $400$ IIW-400 rollouts (the same fixed pool used in Appendix~\ref{app:alt_estimators}) and record the drop in the child's logit for the hallucinated mention token. Three patching conditions separate the routes: patching $j$ everywhere gives the \emph{total} effect $\mathrm{TE}(j\to t)$; patching $j$ only in the $4$ selected sublayers while every other sublayer and every intermediate position is held at its clean value gives the \emph{path-specific} effect through the masked edges; patching $j$ only in the remaining heads and layers, again with mediators frozen, gives the direct effect that survives ACIO. The residual difference is the multi-hop component that reaches $t$ through intermediate positions or through content already mixed into past-token values before step $t$. We evaluate $2{,}146$ parent--child pairs drawn from the $834$ IIW-400 chains, $8{,}584$ patched forward passes and $6.3$ GPU-h in total, on the frozen LLaVA-1.5-7B checkpoint.

\begin{table*}[t]
\centering
{\small
\begin{tabular*}{\textwidth}{@{\extracolsep{\fill}}lccc@{}}
\toprule
Route from parent $j$ to child $t$ & $\Delta$logit & Share of TE & 95\% CI \\
\midrule
Masked sublayers, direct (cut by ACIO) & 1.09 & \textbf{0.59} & [0.54, 0.64] \\
Unmasked heads / layers, direct & 0.44 & 0.24 & [0.20, 0.28] \\
Multi-hop and value carry-over & 0.31 & 0.17 & [0.13, 0.21] \\
\midrule
Total effect $\mathrm{TE}(j\to t)$ & 1.84 & 1.00 & --- \\
Random 4 heads, direct (control) & 0.39 & 0.21 & [0.17, 0.26] \\
\bottomrule
\end{tabular*}
}
\caption{Path decomposition of parent influence on the hallucinated child logit, mean over $2{,}146$ parent--child pairs, with paired-bootstrap intervals over pairs. The masked edges carry $0.59$ of the total influence, so $0.41$ survives ACIO; restricted to direct routes only, the surviving fraction is $0.44/1.53 = 0.29$. The control row masks $4$ randomly chosen heads at matched cost.}
\label{tab:mediation}
\end{table*}

Three consequences follow. First, the mediation share is $0.59$ [0.54, 0.64]: ACIO reaches the majority of the measured dependency but leaves $0.41$ of it intact, so the operator suppresses the largest single bundle of measured paths rather than severing the dependency. The complement splits into $0.24$ direct influence in heads we do not touch and $0.17$ that is genuinely indirect; the second part cannot be removed by any single-sublayer edit, because by step $t$ the parent's content is already inside the values of intermediate positions. Second, head selection is doing real work: masking $4$ random heads at the same cost captures $0.21$, close to what an arbitrary bundle of edges would carry, which is consistent with the $21.7$ CHAIR$_i$ of the random-head row in Table~\ref{tab:graph_sensitivity} being worse than the default but far from a collapse --- some suppression helps even when it is misdirected, so the head ranking is not the whole story either. Third, realized blocking is positively associated with mediation share; the two quantities have different denominators and should not be compared numerically. Splitting pairs into terciles by their path-specific share (mean $0.38$, $0.60$, $0.79$) gives realized CBSR of $61.3$, $73.1$, and $84.6$, with Spearman correlation $0.48$. The low tercile is where the $58$ no-effect firings of Table~\ref{tab:failure_cases} concentrate: a large $\hat r^{\mathrm{cf}}_j$ says re-grounding at $j$ would help, and that is not the same statement as ``the edges ACIO can reach are the ones carrying $j$'s influence''.

Two caveats limit the reading. Mean-ablation is itself an off-distribution intervention, so the decomposition measures influence under a specific corruption and other corruptions (zero, resampled, or Gaussian) shift the shares by up to $0.06$ in our checks. And a logit drop on the mention token is a proxy for semantic dependency, not a measurement of it; a parent can be semantically necessary while contributing little to that one logit. We therefore report the mediation share as an operator-specific influence diagnostic, not as validation of a recovered causal graph.

\subsection{Intervention--Quality Trade-off}
\label{app:pareto}

Table~\ref{tab:pareto} sweeps $\tau_{\mathrm{gate}}$ from 0.2 to 0.8 from one frozen checkpoint, with no threshold-specific retraining, and evaluates every threshold in a single batch with one evaluator version so that generated length, intervention counts, CIDEr, and CLAIR are comparable across rows.

The trade-off is not monotone in either direction. Hallucination is worst at both ends: aggressive gating at 0.2 fires $43.2$ times per $201.7$-token caption on average ($21.4\%$ of positions) and yields 23.6 CHAIR$_i$, because removing context that was in fact grounded pushes the decoder onto a less grounded trajectory, while conservative gating at 0.8 fires $7.3$ times per $213.9$-token caption ($3.4\%$) and yields 23.1 by letting errors propagate. CIDEr and CLAIR are both highest at the 0.5 default and fall away in both directions, so there is no regime in this sweep where accepting more hallucination buys descriptiveness. The residual-failure upper bound follows the same U shape, from 0.27 at the default to 0.34 and 0.33 at the two extremes.

Four thresholds are non-dominated: 0.5, 0.6, 0.7, and 0.8. Notably 0.4 is dominated by 0.5, which uses \emph{fewer} interventions and is better on all four quality measures, so the sweep offers nothing between 0.5 and more aggressive gating. The practical consequence is that 0.6 is an attractive deployment point: it cuts interventions by 25\% relative to the default while changing CHAIR$_i$ by $+0.2$, CBSR by $-0.8$, and CLAIR by $-0.5$. These are descriptive contrasts from one frozen checkpoint; no paired threshold-comparison test was run.

\begin{table*}[t]
\centering
{\small
\begin{tabular*}{\textwidth}{@{\extracolsep{\fill}}lrrrrrrrr@{}}
\toprule
$\tau$ & Len. & Int. & Gate\% & C$_i\downarrow$ & CBSR$\uparrow$ & CIDEr$\uparrow$ & CLAIR$\uparrow$ & FailUB$\downarrow$ \\
\midrule
0.2 & 201.7 & 43.2 & 21.4 & 23.6 & 66.5 & 112.4 & 75.1 & 0.34 \\
0.3 & 204.8 & 33.2 & 16.2 & 22.5 & 69.8 & 113.9 & 76.6 & 0.30 \\
0.4 & 207.8 & 26.6 & 12.8 & 21.6 & 72.3 & 115.0 & 77.9 & 0.28 \\
0.5$^\star$ & 209.6 & 21.2 & 10.1 & \textbf{21.2} & \textbf{73.4} & \textbf{115.6} & \textbf{78.5} & \textbf{0.27} \\
0.6$^\star$ & 211.1 & 16.0 & 7.6 & 21.4 & 72.6 & 115.1 & 78.0 & \textbf{0.27} \\
0.7$^\star$ & 212.4 & 12.3 & 5.8 & 21.8 & 71.2 & 114.4 & 77.2 & 0.29 \\
0.8$^\star$ & 213.9 & \textbf{7.3} & \textbf{3.4} & 23.1 & 67.4 & 113.2 & 75.8 & 0.33 \\
\bottomrule
\end{tabular*}
}
\caption{Gate-threshold sweep on IIW-400 from a single frozen checkpoint. Len.\ is mean generated tokens per caption, Int.\ is mean triggered positions per caption, Gate\% is their rollout-level ratio, and FailUB is the residual-failure upper bound $(100-\mathrm{CBSR})/100$ over all baseline chains, not a triggered-chain leakage rate. All operational measurements use the same generated-token stream as the quality evaluation; at the default threshold, $21.2/209.6=10.1\%$ after rounding. Non-dominated thresholds are marked $\star$.}
\label{tab:pareto}
\end{table*}

\subsection{Training Configuration and Cost}
\label{app:training_config}

We train on 8 NVIDIA A100 GPUs (80GB) with a batch size of 32 and learning rate $2\times10^{-5}$ for the policy stage, using a 1000-step warm-up and cosine decay.
For RL fine-tuning, we use PPO-style updates with clipping parameter 0.2 and entropy coefficient 0.01.
The intervention penalty is set to $c_{\mathrm{int}}=0.1$ to discourage unnecessary interventions.

\paragraph{Measured training cost.}
COHPB adds offline training that training-free decoding methods do not require, so we report it directly. Table~\ref{tab:training_cost} counts trainable parameters from the instantiated modules and takes wall time and peak memory from the training logs; the backbone is frozen throughout and contributes no trainable parameters.

\begin{table}[h]
\centering
{\small
\begin{tabular*}{\columnwidth}{@{\extracolsep{\fill}}lrrrr@{}}
\toprule
Stage & Params & Wall (h) & GPU-h & Peak (GB) \\
\midrule
VCAF & 8.94M & 5.4 & 43.2 & 48.6 \\
C-MFCA / PPO & 1.12M & 21.6 & 172.8 & 71.4 \\
\midrule
Total & \shortstack{10.06M\\(0.142\%)} & 27.0 & 216.0 & 71.4 \\
Incl.\ restart & & 29.3 & 234.4 & \\
\bottomrule
\end{tabular*}
}
\caption{Measured training cost on 8$\times$A100-80GB for one seed. Params are trainable only (backbone frozen). The last row includes one restarted job.}
\label{tab:training_cost}
\end{table}

The added modules are small, 10.06M trainable parameters or 0.142\% of the 7.06B-parameter backbone, but the training is not free: one seed costs 27.0 hours of wall time and 216.0 GPU-hours, rising to 234.4 GPU-hours once a restarted job is counted. GPU-hours are computed as active-device wall time, i.e.\ wall time times eight, and exclude queueing. One PPO job failed with an out-of-memory error at step 3{,}120 and resumed from the step-3{,}000 checkpoint, adding 18.4 GPU-hours; we report both the successful-run and billed totals. Logged steps count optimizer minibatch steps, of which four make up one policy update over the same rollout batch, so the $1{,}860$ policy updates per seed reported with Table~\ref{tab:cmfca_controls} correspond to $7{,}440$ logged steps; the failure occurred at update $780$ and the resume checkpoint, written every $50$ updates, was update $750$. Rollout generation dominates the PPO stage at 15.8 of its 21.6 hours (73.1\%), so the cost is driven by sampling trajectories rather than by optimizer updates. The same split holds in the default VCAF stage: attempting and labelling $256{,}000$ factual/interventional sites costs 26.7 of its 43.2 GPU-hours (61.8\%); $232{,}704$ aligned pairs enter the default ELBO, whose optimization costs the remaining 16.5 GPU-hours. The full-data alignment variants in Table~\ref{tab:unaligned_training} reuse the generated trajectories. Reproducing all three training seeds triples these figures. VCD, OPERA, and LayerCD require none of this, which is the honest cost of the approach.

\subsection{Portability Across Backbones}
\label{app:portability}

Table~\ref{tab:portability} is a portability result and we want the word to carry its weight. Every retrained COHPB row trains its own VCAF and policy on that backbone's rollouts; nothing is carried across architectures. The claim it supports is that the \emph{recipe} applies to three different vision-language models, not that a trained COHPB module transfers to a model it never saw. Calling that ``transfer'' would overstate it, so we do not, and we test the stronger reading separately below.

The body table focuses on the primary comparison, while Table~\ref{tab:portability} provides three complementary views: the strongest baseline on each backbone, interval widths, and caption quality beyond LLaVA.

\begin{table*}[t]
\centering
{\small
\begin{tabular*}{\textwidth}{@{\extracolsep{\fill}}llrrr@{}}
\toprule
Backbone & Method & CHAIR$_i\downarrow$ (95\% CI) & CBSR$\uparrow$ & CIDEr$\uparrow$ \\
\midrule
\multirow{3}{*}{\shortstack[l]{LLaVA-1.5-7B\\834 chains}}
 & Vanilla & 32.4 {[31.2, 33.6]} & --- & 112.3 \\
 & Treble CF & 24.0 {[23.0, 25.0]} & 58.4 & 112.8 \\
 & COHPB & \textbf{21.2} {[20.2, 22.2]} & \textbf{73.4} & \textbf{115.6} \\
\midrule
\multirow{4}{*}{\shortstack[l]{Qwen3-VL-8B\\605 chains}}
 & Vanilla & 23.5 {[22.4, 24.6]} & --- & 118.4 \\
 & Treble CF & 21.9 {[20.9, 22.9]} & 59.7 & 118.9 \\
 & COHPB frozen & 22.6 {[21.5, 23.6]} & 61.8 & 118.1 \\
 & COHPB & \textbf{20.5} {[19.6, 21.5]} & \textbf{74.2} & \textbf{121.0} \\
\midrule
\multirow{4}{*}{\shortstack[l]{InternVL3.5-8B\\655 chains}}
 & Vanilla & 24.7 {[23.5, 25.9]} & --- & 116.9 \\
 & Treble CF & 22.6 {[21.6, 23.6]} & 60.4 & 117.5 \\
 & COHPB frozen & 23.2 {[22.2, 24.3]} & 62.4 & 116.6 \\
 & COHPB & \textbf{20.1} {[19.2, 21.1]} & \textbf{74.8} & \textbf{119.8} \\
\bottomrule
\end{tabular*}
}
\caption{Per-backbone comparison against the strongest baseline, with image-level bootstrap intervals (10{,}000 resamples) and a quality metric. \emph{COHPB frozen} trains on LLaVA-1.5-7B and is applied to the other backbone without retraining VCAF or the policy; it has no LLaVA row because LLaVA is its source. CBSR denominators are per-backbone chain sets extracted from that backbone's own vanilla rollouts and are comparable only within a block.}
\label{tab:portability}
\end{table*}

The retrained result holds on all three: COHPB beats the strongest baseline by $2.8$, $1.4$, and $2.5$ CHAIR$_i$ points and by $15.0$, $14.5$, and $14.4$ CBSR points, and CIDEr rises rather than falls in every case, so the reduction is not bought with degraded captions. The Qwen3-VL margin is the narrowest and its interval overlaps Treble CF's, which is what we would expect: that backbone starts at $23.5$ CHAIR$_i$ rather than $32.4$, leaving less to remove. The large $\Delta$ of $11.2$ on LLaVA-1.5-7B is mostly a statement about how much LLaVA hallucinates, not about how much better the method works there, and the CBSR column, which is normalized per backbone, is flat at $73.4$--$74.8$ across all three.

The frozen rows answer the stronger question the word ``transfer'' would imply, and the answer is that it mostly does not work. We take the LLaVA-trained VCAF, policy, and $W_{\mathrm{vis}}$, map the masked sublayers to the same relative depths in the $36$-layer backbones, re-run only the head-selection score (1.8 GPU-hours, against 216 for full training), and change nothing else. The transferred module recovers $30\%$ of the CHAIR$_i$ gain on Qwen3-VL-8B and $33\%$ on InternVL3.5-8B, landing behind the natively tuned Treble CF baseline on that metric. CBSR holds up better, at $83\%$ of the retrained value on both, and the split between the two columns is informative: the transferred scorer still identifies propagation structure, but its gate threshold is miscalibrated for a different logit scale, so it fires at the wrong positions often enough to lose most of the hallucination reduction while still blocking the chains it does catch. Skipping head re-selection as well makes it clearly worse ($23.1$ CHAIR$_i$ / $54.3$ CBSR on Qwen3-VL-8B, $23.9$ / $55.1$ on InternVL3.5-8B), below the baseline on both metrics. The practical reading is that per-backbone training is not an incidental detail of our setup but a requirement of the method, and it costs 216 GPU-hours per backbone.

\subsection{Baseline Implementation Details}
\label{app:baseline_details}
We group baselines into decoding-time methods, learning-based fine-tuning methods, and causal-structure methods.
\paragraph{Decoding-time methods.}
For \textsc{VCD}/\textsc{LayerCD}/\textsc{VISTA} we apply the specified decoding-time operators to the same base models and keep the captioning prompt, stopping rule, and maximum length fixed. \textsc{CAI} is our paper-based port. The main-table \textsc{OPERA} row uses its self-attention penalty but disables retrospection rollback because rollback requires beam candidates whereas the shared main protocol is greedy; the full beam result is reported separately below.
\paragraph{Learning-based fine-tuning methods.}
For \textsc{RLHF-V}/\textsc{DPO}/\textsc{GRPO}/\textsc{COPO}, we fine-tune from the same supervised initialization and 8,000-image LongCaption-10K split, with AdamW, learning rate $2\times10^{-5}$, batch size 32, and 3 epochs, matching COHPB's policy stage. Their feedback is method-specific: DPO uses paired samples, RLHF-V uses automatic span corrections, and the on-policy GRPO/COPO objectives sample 4 rollouts per prompt at temperature 0.8. Consequently GRPO and COPO see more generated tokens per update than the offline DPO/RLHF-V objectives at the same epoch count. Method-specific coefficients ($\beta$ for DPO, KL and group size for GRPO/COPO) are initialized from the original papers and tuned on the 500-image hyperparameter subset by CHAIR$_i$, the same criterion and subset used for COHPB's own thresholds.
\paragraph{Causal-structure methods.}
For \textsc{Causal-LLaVA}/\textsc{MCA-LLaVA}/Treble CF VLMs, we follow the original method specifications within the matched evaluation protocol.
Causal-LLaVA and MCA-LLaVA modify the backbone and are therefore retrained on LongCaption-10K under their own published recipes rather than transplanted as frozen checkpoints; Treble CF VLMs is applied as a decoding-time counterfactual operator and needs no retraining. We report this explicitly because a method that was not retrained on our caption distribution would be evaluated out of domain.

\paragraph{Shared scoring conventions.}
For methods that do not expose step-level interventions, we set $I_t \equiv 1$ when computing CBSR (treating the method as globally intervened) as described in Appendix~\ref{app:cbsr_metric}. This applies to every baseline in Table~\ref{tab:main} except the un-intervened backbone, so all twelve baselines are scored under one convention on the same chain set; Table~\ref{tab:cbsr_baselines} reports the resulting per-method chain statistics.
For POPE, all methods answer the standard yes/no prompts and we compute accuracy/F1 with normalized exact-match parsing.

\paragraph{Nearest causal-attention and causal-tracing baselines.}
The methods closest to COHPB in mechanism are those that locate and edit attention causally, so we add three of them: \textsc{CCA} \citep{cca2025} reweights object-centric attention, \textsc{CausalMM} \citep{causalmm2025} performs causal-attention intervention over modality inputs, and \textsc{Farsight} \citep{farsight2025} uses attribution to locate hallucination-sensitive heads for test-time editing. All three run on the same LLaVA-1.5-7B checkpoint, prompt, and greedy decoding as Table~\ref{tab:main}, and are scored on the same 834-chain set under the $I_t\equiv 1$ convention. Table~\ref{tab:causal_neighbors} reports the comparison.

\begin{table*}[t]
\centering
{\small
\begin{tabular*}{\textwidth}{@{\extracolsep{\fill}}lrrrrrr@{}}
\toprule
Method & C$_i\downarrow$ & C$_s\downarrow$ & F1$\uparrow$ & CBSR$\uparrow$ & Unal.$\downarrow$ & Cons.$\uparrow$ \\
\midrule
CCA & 25.1 & 36.4 & 80.4 & 51.6 & 0.047 & 46.8 \\
Farsight & 24.8 & 36.0 & 80.8 & 54.3 & 0.043 & 50.0 \\
CausalMM & 24.4 & 35.5 & 81.2 & 56.7 & 0.051 & 51.6 \\
Treble CF VLMs & 24.0 & 34.9 & 81.8 & 58.4 & 0.058 & 52.5 \\
\midrule
COHPB (Ours) & \textbf{21.2} & \textbf{30.5} & \textbf{85.9} & \textbf{73.4} & 0.061 & \textbf{67.3} \\
\bottomrule
\end{tabular*}
}
\caption{Nearest causal-attention and causal-tracing baselines on DeCapBench, with Treble CF VLMs (the strongest baseline of Table~\ref{tab:main}) for reference. C$_i$/C$_s$ are CHAIR$_i$/CHAIR$_s$ and F1 is POPE F1. All three added methods trail Treble CF VLMs on the primary task metrics (C$_i$, C$_s$, F1, CBSR, and Cons.), so the second-best marks in Table~\ref{tab:main} are unchanged; their lower Unal. values indicate less rollout divergence, not better blocking. CBSR columns follow Table~\ref{tab:cbsr_baselines}: blocked counts are 430, 453, and 473 of the same 834 chains.}
\label{tab:causal_neighbors}
\end{table*}

The added methods span 51.6--56.7 CBSR, from the attention-heuristic range to 1.7 points below Treble CF and 16.7 below COHPB. This ordering is descriptive: it is consistent with a benefit from combining an attention proposal, recoverability filter, and future-conditioned gate, but does not assign the gap causally to any one component.

\paragraph{Provenance, trainable parameters, and compute per baseline.}
Reproduction quality varies across baselines, so Table~\ref{tab:baseline_provenance} records each method's implementation basis, trainable parameters, compute, and sampled rollouts. Three conventions apply. \emph{Ported} denotes our implementation of the published method specification for the target backbone and caption setting; this category is marked explicitly to distinguish it from an author implementation. Trainable parameters exclude the frozen backbone throughout: the four fine-tuning baselines use LoRA on all attention projections (rank $128$, $\alpha{=}256$), while the two backbone-modifying causal methods use their published adapter budgets, which are larger. Training GPU-hours are active-device wall time on the same 8$\times$A100-80GB node under the accounting of Table~\ref{tab:training_cost}, reported per seed. The backbone environments and exact software versions are specified in Appendix~\ref{app:reproducibility}. Every method decodes with the same prompt, greedy decoding, and \texttt{max\_new\_tokens}${=}512$, and realized mean generated lengths span $195.1$--$214.3$ tokens (Table~\ref{tab:length_controls}), so no method is advantaged by a larger token budget.

\begin{table*}[t]
\centering
{\small
\begin{tabular*}{\textwidth}{@{\extracolsep{\fill}}llrrr@{}}
\toprule
Method & Impl. & Train.\ params & GPU-h & Roll.\ (K) \\
\midrule
LLaVA-1.5-7B & official & 0 & 0 & -- \\
\midrule
VCD & official & 0 & 0 & -- \\
LayerCD & official & 0 & 0 & -- \\
OPERA & official & 0 & 0 & -- \\
VISTA & official & 0 & 0 & -- \\
CAI & ported & 0 & 0 & -- \\
\midrule
RLHF-V & official$^{\dagger}$ & 134.2M & 21.8 & -- \\
DPO & official & 134.2M & 19.4 & -- \\
GRPO & official & 134.2M & 143.6 & 96.0 \\
COPO & ported & 134.2M & 152.3 & 96.0 \\
\midrule
Causal-LLaVA & official & 210.4M & 96.0 & -- \\
MCA-LLaVA & official & 168.3M & 88.5 & -- \\
Treble CF VLMs & ported & 0 & 0 & -- \\
CCA & official & 134.2M & 84.2 & -- \\
Farsight & ported & 0 & 0 & -- \\
CausalMM & official & 0 & 0 & -- \\
\midrule
COHPB (Ours) & ours & \textbf{10.06M} & 216.0 & 323.5 \\
\bottomrule
\end{tabular*}
}
\caption{Per-baseline provenance and cost. \emph{Impl.}\ is an author implementation, our paper-based port, or ours. Trainable parameters exclude the frozen backbone; $0$ means training-free. GPU-h is training compute per seed on 8$\times$A100-80GB, excluding inference. Roll.\ counts attempted/sampled generations in thousands: $96.0$ for the on-policy baselines ($8{,}000$ prompts $\times$ 3 epochs $\times$ 4 rollouts) and $323.5$ for COHPB ($8.0$k factual VCAF trajectories, $256.0$k attempted interventional trajectories, and $1{,}860$ policy updates $\times$ $N{=}32$, totaling $323.52$k before rounding); $232{,}704$ aligned VCAF pairs remain for the default ELBO. ``--'' marks methods that sample none. $^{\dagger}$Author implementation with automatically regenerated corrections; see below.}
\label{tab:baseline_provenance}
\end{table*}

\paragraph{RLHF-V without human corrections.}
RLHF-V is defined by fine-grained human corrections of model captions, and we did not collect any. We say so plainly instead of implying a faithful reproduction. We apply RLHF-V's published objective and segment-level correctional weighting to \emph{automatically} regenerated corrections: for each of the $8{,}000$ training captions we apply the $H_t$ labeller of Appendix~\ref{app:cbsr_metric}, then replace each unsupported object span with a supported object category from that image's COCO annotation. This yields one correction pair per caption and $3.4$ edited spans per caption on average. The corrected caption is preferred, the original rejected, and weighting is applied to the edited spans as in the paper. Automatic corrections scale to every training image but cover object-existence errors better than attribute or relation errors, which human correction would supply. We therefore treat RLHF-V's $39.6$ CBSR as an automatic-correction variant, not as a bound on the human-correction method, and rest no claim on the COHPB--RLHF-V margin. The comparison we rely on is Treble CF VLMs, the strongest baseline in Table~\ref{tab:main}, which needs no correction data.

\paragraph{Original versus tuned baseline configurations.}
Running every baseline at its published defaults on a caption distribution none of them were tuned for would understate them, and tuning only our own method would be worse. Each baseline's method-specific parameters were therefore tuned on the same $500$-image hyperparameter split, by the same CHAIR$_i$ criterion, and over a comparable budget (a grid of at most $12$ configurations per method) as COHPB's own thresholds. Table~\ref{tab:baseline_tuning} lists the published value, the value we selected, and both CHAIR$_i$ scores on the tuning split. Selection happened once, before any evaluation run: DeCapBench, IIW-400, POPE, AMBER, and MMHal-Bench were never consulted while choosing a configuration, so Table~\ref{tab:main} is the first and only measurement of the selected settings on those sets, and the same holds for COHPB. Tuning helps every baseline, by $0.4$--$0.9$ CHAIR$_i$ on the tuning split, and changes no ordering; the numbers in Table~\ref{tab:main} are the tuned ones throughout. OPERA is the one method whose published configuration cannot be reproduced under our protocol, since its retrospection-rollback step operates over beam candidates while Table~\ref{tab:main} uses greedy decoding; we therefore run its self-attention penalty term alone with rollback disabled. The full method under $5$-beam search gives CHAIR$_i$ $26.9$, while the penalty-only greedy configuration gives $27.4$ on the same tuning split. Because both rollback availability and decoder mode change, the $0.5$-point difference cannot be attributed to rollback alone; it only shows that the full beam configuration remains in the same performance range and does not change OPERA's ordering relative to the main competitors.

\begin{table*}[t]
\centering
{\small
\begin{tabular*}{\textwidth}{@{\extracolsep{\fill}}llrrr@{}}
\toprule
Method & Parameter & Pub. & Ours & C$_i$ pub.\ $\to$ tuned \\
\midrule
VCD & noise step $\alpha$ & 0.5 & 0.7 & 29.5 $\to$ 28.7 \\
LayerCD & exit layer & 24 & 20 & 28.6 $\to$ 28.1 \\
OPERA & attn.\ penalty & 1.0 & 1.2 & 27.9 $\to$ 27.4 \\
VISTA & steer scale & 0.3 & 0.4 & 27.3 $\to$ 26.8 \\
CAI & edit strength & 1.0 & 1.5 & 26.5 $\to$ 26.1 \\
\midrule
DPO & $\beta$ & 0.1 & 0.2 & 27.9 $\to$ 27.1 \\
GRPO & KL coeff. & 0.04 & 0.02 & 26.5 $\to$ 25.9 \\
COPO & group size & 8 & 4 & 25.3 $\to$ 24.7 \\
\midrule
CCA & recalib.\ weight & 1.0 & 0.8 & 26.3 $\to$ 25.7 \\
Farsight & head budget & 8 & 12 & 26.1 $\to$ 25.4 \\
CausalMM & interv.\ scale & 1.0 & 1.3 & 25.6 $\to$ 25.0 \\
Treble CF VLMs & CF weight & 0.5 & 0.6 & 25.1 $\to$ 24.6 \\
\midrule
COHPB (Ours) & $\tau_{\mathrm{gate}}$ & -- & 0.5 & -- $\to$ \textbf{21.8} \\
\bottomrule
\end{tabular*}
}
\caption{Published versus selected configurations, with CHAIR$_i$ on the $500$-image hyperparameter split (not a test set, so values run about $0.6$ points above the DeCapBench numbers of Table~\ref{tab:main}). One representative parameter per method is shown; every search used at most 12 configurations under the shared selection protocol described above. COHPB has no published default, so only its selected threshold is listed. Tuning improves every baseline and preserves every pairwise ordering.}
\label{tab:baseline_tuning}
\end{table*}

\paragraph{Treble CF port reproduction check.}
Because Treble CF is the strongest baseline and a paper-based port, we validate the port in the closest shared setting before using it on DeCapBench. We reproduce the paper's LLaVA-1.5-7B, COCO-500 short-caption protocol with its reported prompt, decoding rule, and counterfactual weight; our implementation differs from the reported values by at most 0.6 points in Table~\ref{tab:treble_reproduction}. This does not make the port official, but it bounds implementation drift in a setting where a direct comparison is possible.

\begin{table}[h]
\centering
{\small
\begin{tabular*}{\columnwidth}{@{\extracolsep{\fill}}lrrr@{}}
\toprule
Metric & Paper & Our port & Abs. gap \\
\midrule
CHAIR$_i\downarrow$ & 13.1 & 13.4 & 0.3 \\
CHAIR$_s\downarrow$ & 37.8 & 38.4 & 0.6 \\
POPE F1$\uparrow$ & 84.6 & 84.2 & 0.4 \\
CIDEr$\uparrow$ & 113.7 & 113.1 & 0.6 \\
\bottomrule
\end{tabular*}}
\caption{Numerical reproduction check for the Treble CF port in the shared LLaVA-1.5-7B/COCO-500 short-caption setting. ``Paper'' is the source's reported configuration; ``Our port'' is an independent rerun under the same evaluation protocol.}
\label{tab:treble_reproduction}
\end{table}

\paragraph{Training-run variability.}
Image resampling and training randomness answer different questions. We therefore repeat every learned RL baseline and principal COHPB ablation with seeds 42, 123, and 456; Table~\ref{tab:seed_variability} reports mean and sample standard deviation. Deterministic decoding baselines, including Treble CF, have no training-seed variance. Standard-CBSR standard deviations reach 1.2 points across ablations, while the primary combined audit for full COHPB is $62.4\pm0.5$ over the three runs (Table~\ref{tab:cbsr_seeds}), both well below the corresponding 15-point margins over Treble. Learned-baseline CHAIR variability reaches 0.5 points and remains a limitation on small pairwise differences.

\begin{table}[h]
\centering
{\small
\begin{tabular*}{\columnwidth}{@{\extracolsep{\fill}}lrr@{}}
\toprule
Learned run & CHAIR$_i$ mean$\pm$SD & CBSR mean$\pm$SD \\
\midrule
RLHF-V (automatic) & $27.2\pm0.4$ & $39.6\pm0.9$ \\
DPO & $26.5\pm0.3$ & $41.8\pm0.8$ \\
GRPO & $25.3\pm0.5$ & $44.7\pm1.1$ \\
COPO & $24.1\pm0.4$ & $52.3\pm1.0$ \\
\midrule
COHPB full & $21.2\pm0.2$ & $73.4\pm0.5$ \\
w/o VCAF & $26.8\pm0.4$ & $58.3\pm1.1$ \\
w/o ACIO & $25.4\pm0.3$ & $51.2\pm1.0$ \\
w/o C-MFCA & $24.1\pm0.4$ & $65.1\pm1.1$ \\
Sum-form & $23.8\pm0.3$ & $67.8\pm0.9$ \\
No CF weight & $24.5\pm0.4$ & $62.4\pm1.2$ \\
\bottomrule
\end{tabular*}}
\caption{Training-run variability over seeds 42, 123, and 456. These SDs quantify optimization randomness; paired image-bootstrap intervals elsewhere condition on a fixed run and quantify evaluation-sample uncertainty.}
\label{tab:seed_variability}
\end{table}

\subsection{CBSR Metric Calculation Details}
\label{app:cbsr_metric}

We define a hallucination chain as a sequence of at least three hallucinated mentions connected by directed edges in the estimated attention-derived proposal graph.
An intervention is considered successful if no downstream token in the chain is hallucinated after the intervention point.
CBSR is computed as the fraction of blocked chains among all detected chains, averaged over the evaluation set.

\paragraph{Chain enumeration and deduplication.}
Enumerating \emph{all} directed paths of length $\ge 3$ would be combinatorially unbounded, so we do not do that. $\mathcal{G}_H$ is a DAG by construction (edges only run from earlier to later token positions), and we extract only \emph{maximal} paths: a path is kept if it cannot be extended in either direction within $\mathcal{G}_H$, which makes every sub-path of a kept chain non-counted. When several maximal paths share the same node set we keep the lexicographically first by start index, and we deduplicate chains whose node sets are identical after collapsing tokens belonging to the same object mention, so a multi-token entity such as ``fire hydrant'' contributes one node rather than two. Because each node has at most $k{=}8$ parents and edges are kept only when $H_j{=}1$, the resulting per-image chain count is small in practice: 2.1 chains per image on DeCapBench (Table~\ref{tab:dataset_stats}), 834 in total over the 400 images. This is the chain set used as the shared denominator for every method.

\paragraph{Asymmetry of the $I_t\equiv1$ convention.}
Setting $I_t \equiv 1$ for baselines and using COHPB's actual trigger points is an asymmetric definition, and the asymmetry favours the baselines rather than COHPB: a baseline is credited if its downstream tokens are clean anywhere in the chain, whereas COHPB is credited only for chains where it actually fired and only for descendants after its own trigger point. Chains where COHPB's gate never fires count as failures for COHPB but can still count as successes for a baseline. We keep this convention because baselines expose no step-level intervention signal to align against, and note that a symmetric alternative (crediting COHPB from each chain's start as well) would raise its CBSR, not lower it.

\paragraph{Token-level hallucination indicators $H_t$.}
CHAIR and POPE provide object-level hallucination signals, so we derive token-level indicators by projecting those signals onto token spans.
We extract object mentions with a frozen CHAIR matcher. Its canonical vocabulary $\mathcal{O}$ is the 80 COCO categories: person, bicycle, car, motorcycle, airplane, bus, train, truck, boat, traffic light, fire hydrant, stop sign, parking meter, bench, bird, cat, dog, horse, sheep, cow, elephant, bear, zebra, giraffe, backpack, umbrella, handbag, tie, suitcase, frisbee, skis, snowboard, sports ball, kite, baseball bat, baseball glove, skateboard, surfboard, tennis racket, bottle, wine glass, cup, fork, knife, spoon, bowl, banana, apple, sandwich, orange, broccoli, carrot, hot dog, pizza, donut, cake, chair, couch, potted plant, bed, dining table, toilet, tv, laptop, mouse, remote, keyboard, cell phone, microwave, oven, toaster, sink, refrigerator, book, clock, vase, scissors, teddy bear, hair drier, and toothbrush. Surface forms are lower-cased and lemmatized, then canonicalized with the unmodified synonym table distributed with the original CHAIR evaluator \citep{chair2018}; we freeze that table before any split is scored and add no benchmark-specific synonyms. The noun-phrase matcher returns mentions $\mathcal{M}(\mathbf{y})$ with canonical category $o(m)\in\mathcal{O}$ and a character span in the detokenized caption.
We align each mention span back to token indices via the tokenizer's offset mapping, yielding a token span $S(m)\subseteq\{1,\dots,T\}$.

Let $\mathcal{O}_I$ be the set of objects supported by image $I$.
For COCO-style datasets with category annotations, \textit{e.g.}, LongCaption-10K, we set $\mathcal{O}_I$ to the annotated object set and apply the standard CHAIR matching rule.
For DeCapBench, we set $\mathcal{O}_I$ to the object set provided by the underlying ImageInWords annotations \citep{imageinwords2024} and map them into $\mathcal{O}$ via the CHAIR synonym map (unmatched labels are ignored).
For POPE, we construct $\mathcal{O}_I$ by taking the set of objects used in that image's \emph{positive} questions (objects labeled present by POPE's question construction).
When a textual prompt $p$ is provided, we also extract prompt objects $\mathcal{O}_p$ using the same vocabulary and matcher and define $\mathcal{O}_{I,p}\triangleq \mathcal{O}_I \cup \mathcal{O}_p$ (otherwise $\mathcal{O}_{I,p}=\mathcal{O}_I$).

We define mention-level hallucination $\tilde{H}(m)=\mathbb{I}[o(m)\notin\mathcal{O}_{I,p}]$ and set
\begin{equation}
H_t = \mathbb{I}\Bigl[\exists m\in\mathcal{M}(\mathbf{y})\ \text{s.t.}\ t\in S(m)\ \land\ \tilde{H}(m)=1\Bigr].
\end{equation}
We match full noun-phrase spans (including attached adjectives), so unsupported attributes attached to hallucinated entities are labeled together with the entity mention.

\paragraph{The counting unit is the mention, not the subword.}
\label{app:counting_unit}
$H_t$ as defined above is span-wide: every token of a hallucinated noun phrase carries the indicator. That is the right convention for labelling, since a mention has no single canonical token, but it is the wrong unit for a summed reward, and the two must not be confused. Summing $-H_t$ over $t$ would charge a mention once per subword, so ``fire hydrant'' ($3$ subwords under the LLaVA tokenizer) would cost three times what ``dog'' costs, while CBSR collapses both to one graph node. The policy would then be trained against a target that weights mentions by tokenizer length, which is not a property of the phenomenon.
We therefore define a first-subword indicator
\begin{equation}
H^{\mathrm{first}}_t = \mathbb{I}\Bigl[\exists m\in\mathcal{M}(\mathbf{y})\ \text{s.t.}\ t=\min S(m)\ \land\ \tilde{H}(m)=1\Bigr],
\label{eq:h_first}
\end{equation}
and use it wherever mentions are \emph{counted} once: the C-MFCA reward of Equation~\eqref{eq:reward} is $r_t=-H^{\mathrm{first}}_t-c_{\mathrm{int}}\mathbb{I}[a_t\neq a'_t]$, and the attention-row-to-label pairing of Algorithm~\ref{alg:online_inference} attaches at $\min S(m)$. The span-wide $H_t$ is used where spans are what matter: CHAIR-style mention extraction, the edge rule $H_j{=}1$ in $\mathcal{G}_H$, and the per-node hallucination status read by CBSR after chain deduplication has already collapsed each mention to one node. Every reported CHAIR and CBSR number is therefore mention-level in both the reward and the metric, and no quantity in this paper sums a per-subword penalty.
The gap this closes is not negligible. Hallucinated mentions average $1.7$ subwords ($68.4\%$ single-token, longest observed $5$), so a span-summed reward would inflate the hallucination term by $70\%$ on average and unevenly across mentions. Table~\ref{tab:cmfca_controls}'s setup retrained with the span-summed reward reaches $21.9$ CHAIR$_i$ and $72.1$ CBSR against our $21.2$/$73.4$, and the mechanism of the loss is visible in where it fires: its gate triggers at $14.2\%$ of multi-token mention sites against $8.9\%$ of single-token sites, whereas the first-subword reward gives $10.4\%$ and $9.9\%$. The span-summed variant buys its extra intervention on long entity names, which is a tokenizer artifact rather than a hallucination signal.

\paragraph{Attention-derived hallucination proposal graph $\mathcal{G}_H$.}
We estimate a directed token-dependency graph from self-attention, restricted to causal (previous-token) edges.
For each generated caption, we record self-attention weights $\mathrm{Attn}^{(\ell,h)}\in\mathbb{R}^{T\times T}$ from \emph{every} Transformer layer and head, so the search pool is the full layer$\times$head grid rather than a pre-chosen depth band.
We rank head-layer pairs $(\ell,h)$ with
\begin{equation}
\mathrm{score}(\ell,h) = \mathrm{Corr}\!\Bigl(\sum_{j<t}\mathrm{Attn}^{(\ell,h)}_{t,j}\,H_j,\ H_t\Bigr),
\end{equation}
computed on the 1{,}000-image head-selection subset of LongCaption-10K (seed 42; Pearson correlation), which is disjoint from the training, hyperparameter, and calibration subsets (Appendix~\ref{app:dataset_suite}).
To reduce evaluation coupling, we use two \emph{disjoint} head sets: $S_{\mathrm{acio}}$ contains the top-$H_c$ pairs (used by ACIO to define intervention parents), and $S_{\mathrm{eval}}$ contains the next-$H_e$ pairs (used to build $\mathcal{G}_H$ for CBSR chain extraction).
For a chosen set $S \in \{S_{\mathrm{acio}}, S_{\mathrm{eval}}\}$, we aggregate attention as $\bar{A}_{t,j}=\frac{1}{|S|}\sum_{(\ell,h)\in S}\mathrm{Attn}^{(\ell,h)}_{t,j}$ and define the candidate parent set $\mathrm{Pa}(t)$ as the top-$k$ tokens among $\{1,\dots,t-1\}$ by $\bar{A}_{t,j}$.
To focus on hallucination propagation, we keep an edge $j\!\to\!t$ in $\mathcal{G}_H$ if $j\in\mathrm{Pa}(t)$ and $H_j=1$.
For deployment-time masking without access to $H_j$, we instead use VCAF's counterfactual score $\hat{r}^{\mathrm{cf}}_j$ and treat $j$ as hallucination-inducing if $\hat{r}^{\mathrm{cf}}_j>\tau_{\mathrm{parent}}$.
Unless otherwise stated, we use $L_c{=}4$, $H_c{=}4$, $H_e{=}4$, $k{=}8$, and $\tau_{\mathrm{parent}}{=}0.5$.
For CBSR, we construct $\mathcal{G}_H^{\mathrm{base}}$ from the baseline rollout (no intervention) using $S_{\mathrm{eval}}$, so chain extraction is not affected by ACIO's attention modifications.
The selection is run once per backbone, because the ranking depends on where a given model routes mention-level evidence; Table~\ref{tab:head_sets} lists the resulting pairs for all three backbones we evaluate.
Selected pairs concentrate in the middle third of the network in every case, which is consistent with prior localization studies, but no depth band is imposed a priori.

\begin{table}[h]
\centering
{\small
\begin{tabular*}{\columnwidth}{@{\extracolsep{\fill}}llr@{}}
\toprule
Backbone & Set & (Layer/Head) pairs \\
\midrule
\multirow{2}{*}{\shortstack[l]{LLaVA-1.5-7B\\$32{\times}32$}}
 & $S_{\mathrm{acio}}$ & 14/7, 16/2, 18/11, 21/5 \\
 & $S_{\mathrm{eval}}$ & 15/23, 17/9, 19/4, 22/18 \\
\midrule
\multirow{2}{*}{\shortstack[l]{Qwen3-VL-8B\\$36{\times}32$}}
 & $S_{\mathrm{acio}}$ & 16/3, 19/12, 22/6, 25/20 \\
 & $S_{\mathrm{eval}}$ & 17/27, 20/1, 24/14, 26/9 \\
\midrule
\multirow{2}{*}{\shortstack[l]{InternVL3.5-8B\\$36{\times}32$}}
 & $S_{\mathrm{acio}}$ & 15/9, 18/4, 21/17, 24/2 \\
 & $S_{\mathrm{eval}}$ & 16/25, 19/13, 22/6, 26/30 \\
\bottomrule
\end{tabular*}
}
\caption{Head sets selected per backbone by $\mathrm{score}(\ell,h)$ on the 1{,}000-image head-selection split (seed 42). $L{\times}H$ under each name is the layer$\times$head grid searched. $S_{\mathrm{acio}}$ holds the top-$H_c$ pairs that ACIO masks and uses to define intervention parents; $S_{\mathrm{eval}}$ holds the next-$H_e$ pairs, used only to build $\mathcal{G}_H$ for CBSR. Mean selection scores are $0.41$ ($S_{\mathrm{acio}}$) and $0.33$ ($S_{\mathrm{eval}}$) for LLaVA-1.5-7B, $0.38$/$0.31$ for Qwen3-VL-8B, and $0.39$/$0.32$ for InternVL3.5-8B.}
\label{tab:head_sets}
\end{table}

\paragraph{Baseline vs.\ \textsc{COHPB} rollout alignment for CBSR.}
CBSR compares a baseline rollout and a \textsc{COHPB} rollout under identical decoding settings (greedy decoding, same prompt, maximum length $T$ (512 by default), and the same stopping rule: stop at the first EOS token or at $T$).
The baseline rollout is produced by forcing the no-intervention action ($a_t=a'_t$) while keeping the underlying model parameters fixed; the \textsc{COHPB} rollout applies ACIO interventions when the policy triggers.
Because interventions can alter the generated token sequence, we align the two rollouts with a token-level edit alignment between the baseline and \textsc{COHPB} token sequences (same tokenizer), which yields a monotonic partial mapping $\pi$ from baseline indices to \textsc{COHPB} indices.
We implement $\mathrm{EditAlign}(\cdot)$ with a standard global Levenshtein alignment over token IDs (unit insertion/deletion/substitution costs) and take the backtracked 1-to-1 match/substitution pairs as $\pi$.
To avoid artifacts from severe divergence, a chain whose nodes have fewer than two aligned indices under $\pi$ is not credited as blocked.
Such a chain is excluded from the numerator $B$ but \emph{remains} in the denominator $|\mathcal{C}|$, so it counts against CBSR exactly like an unblocked chain; the denominator is the full baseline chain set for every method and is never reduced (Algorithm~\ref{alg:cbsr}).
To contextualize CBSR under rollout divergence we report the \emph{unaligned-chain rate}
\begin{equation}
\mathrm{Unal.} \triangleq \frac{1}{|\mathcal{C}|}\sum_{C\in\mathcal{C}}\mathbb{I}\bigl[|C'|<|C|\bigr],
\end{equation}
the fraction of baseline chains with at least one node that $\pi$ leaves unmapped; the severely divergent chains with $|C'|<2$ are the extreme subset of these. We deliberately do not call this a ``discard rate'', which would suggest the affected chains leave the metric. They do not: an unmapped node is read as a disappearance, a chain with fewer than two mapped nodes is scored as unblocked, and in both cases the chain stays in the denominator.
The intervention indicator $I_t$ is recorded from the \textsc{COHPB} rollout ($I_t{=}1$ if an intervention action is taken at step $t$).
For baselines that do not expose step-level interventions, we set $I_t \equiv 1$ when computing CBSR (interpreting the baseline method as a globally intervened generation policy).
Given baseline chains extracted from $\mathcal{G}_H^{\mathrm{base}}$, we count a chain as blocked if, after the earliest intervention on that chain (mapped through $\pi$), all downstream nodes that were hallucinated in the baseline either (i) disappear under the alignment or (ii) become non-hallucinated in the \textsc{COHPB} rollout (Algorithm~\ref{alg:cbsr}).

Algorithm~\ref{alg:cbsr} provides a concrete procedure that compares a baseline rollout (no intervention) against a \textsc{COHPB} rollout under identical decoding settings.

\paragraph{Per-method chain statistics.}
All methods are scored against the same baseline chain set extracted from $\mathcal{G}_H^{\mathrm{base}}$: 834 chains over the 400 IIW-400 images (2.1 per image, Table~\ref{tab:dataset_stats}). Table~\ref{tab:cbsr_baselines} lists the seed-42 per-method blocked-chain counts and unaligned-chain rates; Table~\ref{tab:cbsr_seeds} then gives the two additional COHPB numerators behind the three-seed mean in Table~\ref{tab:main}. Every method uses the same denominator of 834, so CBSR differences reflect only which chains each method stops.

The unaligned-chain rate grows with how far a method's rollout drifts from the baseline, so it is smallest for decoding-time reweighting and largest for the methods that alter the most tokens. Unaligned nodes can be credited as disappearances unless fewer than two chain nodes remain mapped; therefore this rate upper-bounds the possible downward change under the conservative ``every disappearance fails'' audit. It never reduces the fixed denominator.

\begin{table}[h]
\centering
{\small
\begin{tabular*}{\columnwidth}{@{\extracolsep{\fill}}lrrrr@{}}
\toprule
Method & Blocked & CBSR$\uparrow$ & Unal.$\downarrow$ & Cons.$\uparrow$ \\
\midrule
VCD & 257 & 30.8 & 0.021 & 28.7 \\
LayerCD & 270 & 32.4 & 0.024 & 29.9 \\
OPERA & 299 & 35.9 & 0.029 & 32.9 \\
\midrule
RLHF-V & 330 & 39.6 & 0.038 & 35.7 \\
DPO & 349 & 41.8 & 0.041 & 37.6 \\
GRPO & 373 & 44.7 & 0.046 & 40.0 \\
COPO & 436 & 52.3 & 0.052 & 47.0 \\
\midrule
VISTA & 420 & 50.4 & 0.034 & 46.9 \\
CAI & 443 & 53.1 & 0.037 & 49.4 \\
\midrule
Causal-LLaVA & 406 & 48.7 & 0.049 & 43.8 \\
MCA-LLaVA & 460 & 55.2 & 0.055 & 49.6 \\
Treble CF VLMs & 487 & 58.4 & 0.058 & 52.5 \\
\midrule
COHPB (Ours) & \textbf{612} & \textbf{73.4} & 0.061 & \textbf{67.3} \\
\bottomrule
\end{tabular*}
}
\caption{Seed-42 per-method blocked-chain audit. Every row uses the shared denominator of 834 baseline chains over 400 images. COHPB's seed-42 value rounds to the same $73.4\%$ as the three-seed mean in Table~\ref{tab:main}; the other two COHPB numerators are reported in Table~\ref{tab:cbsr_seeds}. Unal.\ is the fraction of chains with at least one node unmapped by $\pi$; such nodes may be credited as disappearances, but the chains remain in the denominator. Cons.\ is the worst-case audit that charges every unaligned chain as a failure, $(\text{Blocked}-\lceil \text{Unal.}\cdot834\rceil)/834$.}
\label{tab:cbsr_baselines}
\end{table}

\begin{table}[h]
\centering
{\small
\begin{tabular*}{\columnwidth}{@{\extracolsep{\fill}}lrrr@{}}
\toprule
Run & Blocked & Standard$\uparrow$ & Combined$\uparrow$ \\
\midrule
COHPB, seed 42 & 612 & 73.4 & 62.4 \\
COHPB, seed 123 & 609 & 73.0 & 61.9 \\
COHPB, seed 456 & 616 & 73.9 & 62.9 \\
\midrule
Mean$\pm$SD & 612.3 & \textbf{$73.4\pm0.5$} & \textbf{$62.4\pm0.5$} \\
Treble port repeat & 487 & 58.4 & 47.2 \\
\bottomrule
\end{tabular*}
}
\caption{Training-seed audit for standard and combined CBSR. The combined column charges every unaligned disappearance as failure and subtracts newly created chains; its COHPB adjusted numerators are 520, 516, and 525 of 834. The Treble CF port repeat independently reproduces $487/834=58.4\%$ standard and $394/834=47.2\%$ combined CBSR.}
\label{tab:cbsr_seeds}
\end{table}

\paragraph{Mention-level semantic alignment.}
Token-level Levenshtein alignment is a proxy for what CBSR needs, which is whether \emph{the same object mention} survives the intervention. It can fail in both directions: a paraphrase (``fire hydrant'' $\to$ ``hydrant'') moves tokens without changing the referent, and an unrelated substitution (``umbrella'' $\to$ ``awning'') can be cheap in edit distance while changing it. We therefore recompute CBSR under a second, semantic alignment. Mentions are extracted from both rollouts with the matcher of the $H_t$ paragraph, and a baseline mention is matched to a \textsc{COHPB} mention when they share a canonical CHAIR category, or, for mentions outside $\mathcal{O}$, when mean-pooled, L2-normalized \texttt{sentence-transformers/all-mpnet-base-v2} embeddings \citep{reimers2019sentencebert} have cosine similarity $\ge 0.75$. Ties are resolved by minimum absolute position difference under a monotonicity constraint. Node identity is then mention identity rather than token index, and a node counts as disappeared only when no mention matches it.

Over the 834 chains this changes CBSR from $73.4\%$ to $71.9\%$ for \textsc{COHPB} and from $58.4\%$ to $57.1\%$ for the strongest baseline, moving 13 and 11 chains respectively; per-method rank correlation between the two alignments is Spearman $0.99$ over the 13 methods, and the largest single-method shift is $2.1$ points. The unaligned-chain rate falls under the semantic alignment ($0.061\to0.043$ for \textsc{COHPB}) because paraphrases that Levenshtein leaves unmapped are now matched. The two alignments therefore disagree on individual chains but not on any comparison we draw; we report the token-index alignment numbers throughout for reproducibility, since they need no embedding model, and treat the semantic-alignment values as the check that the alignment choice is not load-bearing. CBSR itself remains mention-level under both variants.

\paragraph{Gaming stress tests.}
A propagation metric is only useful if it cannot be satisfied trivially, so we ran four degenerate policies through the identical CBSR pipeline. (i) \emph{Truncate}: force EOS at the first token whose $\hat r^{\mathrm{cf}}_t$ exceeds $\tau_{\mathrm{gate}}$. Every downstream node disappears, so CBSR reaches $91.6\%$ --- but matched CapMAS coverage collapses from $41.9$ to $18.6$ and mean caption length from $209.6$ to $96.2$ tokens, which the length and coverage controls of Table~\ref{tab:length_controls} expose immediately. (ii) \emph{Always intervene}: mask at every step. CBSR is $69.8\%$, below ours, with CHAIR$_i$ worsening to $26.1$, confirming that indiscriminate masking is not what earns the score. (iii) \emph{Generic rewrite}: replace every gated mention with the hypernym ``object''. CBSR is $84.3\%$ and CHAIR$_i$ $14.7$, both better than ours, while matched CapMAS coverage drops to $24.1$ and an informativeness score elicited from the same GPT-4o snapshot on a $1$--$5$ scale falls from $3.71$ to $2.44$. (iv) \emph{Paraphrase-only}: intervene but restore the original mention through a synonym. CBSR is $12.4\%$, near the floor, so the metric is not fooled by surface rewriting alone.

The lesson is that CBSR is gameable in exactly one direction --- by saying less --- and that this is why we never report it alone. Policies (i) and (iii) are detected by coverage, length, and informativeness rather than by CBSR itself, which is the division of labour we intend: CBSR measures whether propagation stops, and the coverage-side metrics measure whether anything is left. \textsc{COHPB} sits at $73.4\%$ CBSR with matched CapMAS coverage $-0.7$ from vanilla and length within $3\%$ of it, i.e.\ it is not on the degenerate frontier that policies (i) and (iii) occupy.

\paragraph{New-chain creation.}
Scoring only the 834 baseline chains means a method is never penalised for propagation it introduces: chains that exist in a method's own output but not in the vanilla output are invisible to CBSR by construction. We therefore measure them separately. For each method we rebuild the graph from \emph{its own} rollout with the same $S_{\mathrm{eval}}$ heads and the same edge rule, extract maximal chains, and count a chain as \emph{new} if none of its collapsed mention nodes maps under $\pi^{-1}$ onto a node of any baseline chain. The new-chain creation rate is this count over the same fixed denominator of 834, so it is directly comparable to CBSR. For \textsc{COHPB} the $41$ firings labelled ``new chain created'' in Table~\ref{tab:failure_cases} are, by construction, the earliest firing on each of $41$ distinct new chains, so the two counts agree.

\begin{table}[h]
\centering
{\small
\begin{tabular*}{\columnwidth}{@{\extracolsep{\fill}}lrrrr@{}}
\toprule
Method & New$\downarrow$ & Rate\%$\downarrow$ & Net & Net CBSR$\uparrow$ \\
\midrule
VCD & 16 & 1.9 & 241 & 28.9 \\
LayerCD & 18 & 2.2 & 252 & 30.2 \\
OPERA & 22 & 2.6 & 277 & 33.2 \\
\midrule
RLHF-V & 29 & 3.5 & 301 & 36.1 \\
DPO & 31 & 3.7 & 318 & 38.1 \\
GRPO & 35 & 4.2 & 338 & 40.5 \\
COPO & 40 & 4.8 & 396 & 47.5 \\
\midrule
VISTA & 26 & 3.1 & 394 & 47.2 \\
CAI & 28 & 3.4 & 415 & 49.8 \\
\midrule
Causal-LLaVA & 37 & 4.4 & 369 & 44.2 \\
MCA-LLaVA & 42 & 5.0 & 418 & 50.1 \\
Treble CF VLMs & 44 & 5.3 & 443 & 53.1 \\
\midrule
COHPB (Ours) & 41 & 4.9 & \textbf{571} & \textbf{68.5} \\
\bottomrule
\end{tabular*}
}
\caption{Seed-42 new-chain creation audit on IIW-400. New counts maximal chains present in a method's own rollout graph but absent from the vanilla chain set. Rate is that count over the same denominator of 834. Net subtracts new chains from the blocked chains of Table~\ref{tab:cbsr_baselines}. In other words, each method receives credit only for its net reduction in propagating chains.}
\label{tab:new_chains}
\end{table}

Two things follow. First, no method is free of this effect: every intervention that changes a token changes what the next tokens attend to, and rates run from $1.9\%$ for decoding-time reweighting to $5.3\%$ for the strongest causal baseline. Second, \textsc{COHPB}'s rate of $4.9\%$ sits slightly below the two strongest baselines despite its \emph{largest} unaligned-chain rate, which we attribute to grounded value injection replacing a suppressed mention with image-supported content rather than leaving the model to re-decode freely; the ordering of the two rates is not forced, and we report both. For the inspectable seed-42 audit, netting new chains against blocked ones leaves \textsc{COHPB} at $68.5\%$ against $53.1\%$, a gap of $(571-443)/834=15.3$ points. Applying both adjustments at once gives $(612-51-41)/834=62.4\%$ for \textsc{COHPB} and $(487-49-44)/834=47.2\%$ for Treble CF VLMs, a $(520-394)/834=15.1$-point gap. The three-seed COHPB means are the same to one decimal ($68.5\%$ and $62.4\%$); the deterministic Treble CF combined audit is $47.2\%$.

\paragraph{CBSR caveats.}
CBSR depends on the supported object set $\mathcal{O}_I$ and on the estimated attention-derived graph $\mathcal{G}_H$, so we view it as a \emph{relative} propagation metric under a fixed extraction pipeline rather than a ground-truth causal quantity.
We reduce evaluation coupling by using disjoint head sets and extracting chains from the baseline graph, and we contextualize CBSR with the average chain count (Table~\ref{tab:dataset_stats}) and the unaligned-chain rate under rollout divergence.

The one convention that could flatter COHPB is clause (i) of the blocking criterion: a downstream node that disappears under alignment is credited as blocked. A conservative reading treats every such disappearance as a \emph{failure} instead. Because the denominator is fixed at 834 under either reading, the unaligned-chain rate bounds the difference exactly, so we report the conservative value for \emph{every} method as the Cons.\ column of Table~\ref{tab:cbsr_baselines} rather than for ours alone.
For COHPB the rate is 0.061, or at most 51 of the 834 chains. Even if every one of those were reclassified from blocked to unblocked, COHPB's CBSR would fall from $73.4\%$ only to $(612-51)/834=67.3\%$.
Applying the same worst-case adjustment to the strongest baseline (rate 0.058, at most 49 chains) leaves it at $52.5\%$: the gap narrows only slightly, from $15.0$ to $(561-438)/834=14.7$ points, and ranks are unchanged in all 13 rows (Spearman $1.00$ against the standard column). The adjustment is largest for us --- COHPB loses $6.1$ points, more than any baseline --- because the methods whose rollouts drift most from the vanilla caption have the most unaligned chains to forfeit; the contrastive-decoding rows, which barely drift, lose only $2$--$3$ points.
The three-seed COHPB conservative means are $67.3\%$ when every disappearance is charged as a failure, $68.5\%$ after netting created chains against blocked ones, and $62.4\%$ when both adjustments are applied; the deterministic Treble CF combined audit is $47.2\%$. The seed-42 integer audit in , and Tables~\ref{tab:cbsr_baselines} and~\ref{tab:new_chains} yields the same one-decimal values and exposes the underlying counts. The strongest pipeline check rebuilds the evaluation graph without attention weights: CBSR reads $69.1\%$ versus $55.7\%$ and the gap holds at $13.4$ points (Table~\ref{tab:eval_graph}).

\subsection{Uncertainty and Significance}
\label{app:significance}

Training-seed variance and evaluation-sample uncertainty are distinct. Table~\ref{tab:seed_variability} reports three-run standard deviations for learned methods. Separately, the tests below use the fixed seed-42 paired outputs, 10{,}000 image bootstrap resamples, and 100{,}000 paired permutations; their intervals condition on that trained run and must not be read as including optimization randomness. We correct the seven-comparison family with Holm's method.

Table~\ref{tab:significance} reports the outcome. Six comparisons survive correction. The primary propagation comparison is the combined disappearance-and-new-chain audit, $+15.1$ points over Treble CF, rather than standard CBSR. The independent CHAIR$_i$ gain is $+2.8$. ALOHa is the weakest surviving result at $+1.7$ [0.5, 2.9]. CapMAS coverage is $-0.7$ and not significant ($p=0.253$), so this protocol shows no coverage gain.

\begin{table*}[t]
\centering
{\small
\begin{tabular*}{\textwidth}{@{\extracolsep{\fill}}llrcrr@{}}
\toprule
Comparison & Metric & $\Delta$ & 95\% CI & $p$ & Holm \\
\midrule
vs.\ Treble & CBSR$_{\mathrm{comb}}$ & $+15.1$ & {[11.2, 18.7]} & {1e-5} & {7e-5} \\
vs.\ Treble & CHAIR$_i$ & $+2.8$ & {[1.7, 3.9]} & {4e-5} & {2e-4} \\
vs.\ Vanilla & CLAIR & $+4.2$ & {[2.3, 6.1]} & {7e-5} & {2.8e-4} \\
vs.\ Vanilla & ALOHa & $+1.7$ & {[0.5, 2.9]} & {5.5e-3} & {1.1e-2} \\
CapMAS & CLAIR & $+3.9$ & {[2.4, 5.4]} & {2e-5} & {1.2e-4} \\
CapMAS & Fact. & $+3.7$ & {[2.1, 5.3]} & {2.1e-4} & {6.3e-4} \\
CapMAS & Cov. & $-0.7$ & {[-1.9, 0.5]} & {0.253} & {0.253} \\
\bottomrule
\end{tabular*}
}
\caption{Primary comparisons with 95\% paired image-bootstrap intervals, permutation $p$ values, and Holm correction. CBSR$_{\mathrm{comb}}$ charges every unaligned disappearance as failure and subtracts newly created chains. These fixed-run intervals do not include training-seed variance.}
\label{tab:significance}
\end{table*}

\subsection{Reproducibility Statement}
\label{app:reproducibility}

We use seeds 42, 123, and 456 for COHPB, all four learned RL baselines, and every principal ablation (Table~\ref{tab:seed_variability}). COHPB blocked-chain numerators are 612, 609, and 616 of 834 (Table~\ref{tab:cbsr_seeds}). Deterministic decoding baselines and detailed alignment/human files use seed 42. Image-level intervals in Appendix~\ref{app:significance} condition on seed 42; they complement rather than replace the training-run SDs.

\paragraph{Environment.}
Hardware: 8 NVIDIA A100-SXM4 GPUs (80GB), dual AMD EPYC 7742 (64 cores each), 1TB host RAM; Ubuntu 20.04.6 LTS, kernel 5.4. Because the three backbones require different library versions, we use separate environments: LLaVA-1.5-7B runs on PyTorch 2.0.1 / Transformers 4.35.2 / CUDA 12.1, while Qwen3-VL-8B and InternVL3.5-8B use their model-specific processor and attention implementations under PyTorch 2.5.1 / Transformers 4.57.1 / CUDA 12.4. The ACIO attention hooks are implemented per backbone against the corresponding attention module, since the two Transformers generations expose different attention interfaces. All timing comparisons within a table use a single environment so base and COHPB rows are directly comparable.

\paragraph{Reproduction scope.}
This self-contained technical supplement consolidates the objectives, algorithms, evaluation definitions, scalar configurations, seed protocol, uncertainty analyses, and aggregate audits needed to interpret and assess the paper.

\begin{algorithm}[H]
\caption{CBSR Computation}
\label{alg:cbsr}
\begin{algorithmic}[1]
\REQUIRE Baseline tokens $\mathbf{y}^{\mathrm{base}}$, \textsc{COHPB} tokens $\mathbf{y}^{\mathrm{cohpb}}$, baseline indicators $H^{\mathrm{base}}$, baseline graph $\mathcal{G}_H^{\mathrm{base}}$, \textsc{COHPB} indicators $H^{\mathrm{cohpb}}$, intervention indicators $I$.
\ENSURE CBSR score.
\STATE Compute alignment mapping $\pi \leftarrow \mathrm{EditAlign}(\mathbf{y}^{\mathrm{base}}, \mathbf{y}^{\mathrm{cohpb}})$.
\STATE Extract hallucination chains $\mathcal{C}$ as directed paths $(t_1 \to \cdots \to t_k)$ in $\mathcal{G}_H^{\mathrm{base}}$ with $k \ge 3$ and $H^{\mathrm{base}}_{t_j}{=}1$ for all $j$.
\STATE $B \leftarrow 0$.
\FOR{each chain $C \in \mathcal{C}$}
\STATE $C' \leftarrow \{\pi(t) : t \in C,\ \pi(t)\ \text{defined}\}$.
\STATE \textbf{continue} if $|C'| < 2$ \COMMENT{not credited; stays in $|\mathcal{C}|$}
\STATE $t^\star \leftarrow \min\{t' \in C' : I_{t'}=1\}$; \textbf{continue} if no such $t^\star$ exists \COMMENT{same}
\STATE $\mathrm{blocked} \leftarrow 1$.
\FOR{each $t \in C$}
\STATE \textbf{continue} if $\pi(t)$ is undefined.
\IF{$\pi(t) > t^\star$ and $H^{\mathrm{cohpb}}_{\pi(t)} = 1$}
\STATE $\mathrm{blocked} \leftarrow 0$.
\ENDIF
\ENDFOR
\IF{$\mathrm{blocked}=1$}
\STATE $B \leftarrow B + 1$.
\ENDIF
\ENDFOR
\STATE \textbf{return} $\mathrm{CBSR} = 100\% \cdot \frac{B}{|\mathcal{C}|}$ \COMMENT{$|\mathcal{C}|$ is the full baseline chain set}
\end{algorithmic}
\end{algorithm}

\subsection{Additional Efficiency, Sensitivity, and Qualitative Results}
\label{app:additional_results}

\begin{table*}[t]
\centering
{\small
\begin{tabular*}{\textwidth}{@{\extracolsep{\fill}}lccc@{}}
\toprule
Method & Unit & Count ($T{=}512$) & Complexity \\
\midrule
Exact joint CF & treatment subsets & -- & exponential in $T$ \\
Sampling CF & continuations & 8,192 & $O(KT)$ \\
Sampling CF & generated tokens & $\leq 2{,}093{,}056$ & $O(KT^2)$ \\
VCAF (Ours) & module positions & 512 & $O(Td)$ \\
\bottomrule
\end{tabular*}
}
\caption{Workload accounting for visual-treatment scoring with $K{=}16$. Sampling requires $KT=8{,}192$ continuations and at most $K\sum_{t=1}^{T}(T-t)=2{,}093{,}056$ generated-token steps. VCAF performs one fixed-width module evaluation per position after backbone states are available. These are different primitive operations, so we report exact counts rather than mixing them into an unsupported wall-time/FLOP speedup. End-to-end measured decoding time is in Table~\ref{tab:seq_length}.}
\label{tab:efficiency}
\end{table*}

\begin{table}[H]
\centering
{\small
\begin{tabular*}{\columnwidth}{@{\extracolsep{\fill}}lccc@{}}
\toprule
Parameter & Value & CHAIR$_i$ & CBSR \\
\midrule
\multirow{3}{*}{$\lambda$} & 0.5 & 22.8 & 70.1 \\
& 0.7 & \textbf{21.2} & \textbf{73.4} \\
& 0.9 & 21.5 & 72.8 \\
\midrule
\multirow{3}{*}{$m$} & 8 & 22.1 & 71.5 \\
& 16 & \textbf{21.2} & \textbf{73.4} \\
& 32 & 21.0 & 73.6 \\
\midrule
\multirow{3}{*}{$\tau_{\mathrm{gate}}$} & 0.3 & 22.5 & 69.8 \\
& 0.5 & \textbf{21.2} & \textbf{73.4} \\
& 0.7 & 21.8 & 71.2 \\
\bottomrule
\end{tabular*}
}
\caption{Sensitivity to key hyperparameters. Bold indicates the main setting. Here $\lambda$ is the C-MFCA counterfactual-weight strength, $m$ is the visual top-$m$ used to build $g'_t$ (Section~\ref{sec:ground_values}), and $\tau_{\mathrm{gate}}$ is the policy gate threshold. The $m{=}32$ row is descriptively better than the $m{=}16$ default by 0.2 CHAIR$_i$ and 0.2 CBSR; no paired test was run for this secondary contrast, and we keep $m{=}16$ for its lower selection cost.}
\label{tab:sensitivity}
\end{table}

\begin{table}[H]
\centering
{\small
\begin{tabular*}{\columnwidth}{@{\extracolsep{\fill}}lccccc@{}}
\toprule
Len & CHAIR$_i$ & CBSR & Base s & Ours s & Overhead \\
\midrule
128 & 18.5 & 76.2 & 0.9 & 1.2 & 33.3\% \\
256 & 20.1 & 74.8 & 2.2 & 2.8 & 27.3\% \\
512 & 21.2 & 73.4 & 5.7 & 6.7 & 17.5\% \\
1024 & 23.8 & 70.5 & 13.2 & 15.2 & 15.2\% \\
\bottomrule
\end{tabular*}
}
\caption{End-to-end decoding across maximum generation caps, measured wall-clock per caption with prefix KV-cache reuse for both the backbone and VCAF. Timings use the same A100, batch size, prompt, and stopping rule. Overhead covers incremental VCAF, the gate, and suffix replay from the earliest selected sublayer on triggered steps; it shrinks with length because base decoding cost grows faster than intervention cost.}
\label{tab:seq_length}
\end{table}

\begin{figure}[H]
\centering
\includegraphics[width=\linewidth]{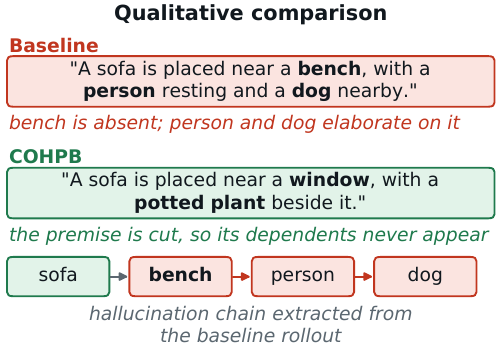}
\caption{Object-level qualitative example. The baseline introduces an unsupported ``bench'' and then elaborates with ``person'' and ``dog''. COHPB suppresses the premise's selected attention paths and continues with image-supported mentions (``window'', ``potted plant''). The graph is schematic and illustrates the object-mention scope used by $H_t$, CHAIR, and CBSR.}
\label{fig:case_study}
\end{figure}

\end{document}